\documentclass[10pt,logo,copyright]{nvidiatechreport}
\usepackage[authoryear,round]{natbib}

\usepackage[utf8]{inputenc} %
\usepackage[T1]{fontenc}    %

\usepackage{parskip}        %
\usepackage{url}            %
\usepackage{booktabs}       %
\usepackage{amsfonts}       %
\usepackage{nicefrac}       %
\usepackage{microtype}      %
\usepackage{xcolor}         %
\usepackage[dvipsnames]{xcolor} %
\usepackage{graphicx}
\usepackage{animate}        %
\usepackage{subcaption}
\usepackage{tabularx}
\usepackage{makecell}
\usepackage{adjustbox}
\usepackage{setspace}
\newcolumntype{M}[1]{>{\centering\arraybackslash}m{#1}}
\usepackage{float}
\usepackage{placeins}
\usepackage{tikz}
\usetikzlibrary{positioning,shapes,shapes.geometric,arrows, decorations.pathreplacing, backgrounds}
\usepackage{amsmath,amsfonts,bm, bbm,leftindex}
\usepackage{multirow}
\usepackage{comment}
\usepackage{gensymb}
\usepackage{lipsum}
\usetikzlibrary{arrows.meta, positioning, fit}
\usepackage[para]{threeparttable}
\usetikzlibrary{tikzmark}
\usepackage{tasks}

\usepackage[most]{tcolorbox}
\usepackage{fancyvrb}
\usepackage{fvextra}
\usepackage{dashrule}
\usepackage{nicematrix}

\usepackage{multicol}

\makeatletter
\renewcommand{\paragraph}{%
  \@startsection{paragraph}{4}{\z@}%
    {1\baselineskip \@plus .2\baselineskip}%
    {-0.4em}%
    {\normalfont\normalsize\bfseries}%
}
\makeatother

\usepackage{tikz}
\usetikzlibrary{arrows.meta,positioning}
\usepackage{pifont}
\usepackage{colortbl}
\usepackage{graphicx}

\usepackage[nameinlink]{cleveref}
\crefname{equation}{Eq.}{Eqs.}
\crefname{figure}{Fig.}{Figs.}
\crefname{section}{Sec.}{Secs.}
\Crefname{section}{Section}{Sections}
\crefname{appendix}{App.}{App.}
\crefname{table}{Tab.}{Tabs.}
\Crefname{table}{Table}{Tables}

\makeatletter
\DeclareRobustCommand\onedot{\futurelet\@let@token\@onedot}
\def\@onedot{\ifx\@let@token.\else.\null\fi\xspace}
\def\eg{\emph{e.g}\onedot} 
\def\ie{\emph{i.e}\onedot} 
 
 \def\vs{\emph{vs}\onedot}

\def\etal{\emph{et al}\onedot}
\newcommand{\teasercaption}{\def\@captype{figure}\caption}
\makeatother

\usepackage{placeins}
\usepackage{threeparttable}

\usepackage{multirow}
\usepackage{colortbl}
\newcommand{\method}{\textit{Cosmos-Latent-Policy}\xspace}
\definecolor{clpnavy}{HTML}{466C27}   %
\definecolor{clpblue}{HTML}{6A894F}
\definecolor{clplight}{HTML}{DCE6D2}
\definecolor{oursbg}{HTML}{EDF3E6}   %
\colorlet{groupbg}{black!8}
\newcommand{\tablestyle}[2]{\setlength{\tabcolsep}{#1}\renewcommand{\arraystretch}{#2}%
  \setlength{\aboverulesep}{0pt}\setlength{\belowrulesep}{0pt}\centering\footnotesize}
\newcommand{\oursrow}{\rowcolor{oursbg}}
\newcommand{\grouprow}[2]{\rowcolor{groupbg}\multicolumn{#1}{c}{\textit{#2}}\\}
\newcolumntype{O}{>{\columncolor{oursbg}}c}
\newcommand{\latbest}[1]{\makebox[0pt][c]{\setlength{\fboxsep}{0pt}\colorbox{oursbg}{\rule[-2.7pt]{0pt}{9pt}\makebox[26pt][c]{#1}}}}
\newcommand{\latkey}[1]{{\setlength{\fboxsep}{1.5pt}\colorbox{oursbg}{\hspace{2.1pt}#1\hspace{2.1pt}}}}
\newcommand{\best}[1]{\textbf{#1}}
\newcommand{\second}[1]{\underline{#1}}
\newcommand{\na}{--}
\usepackage{tikz}
\DeclareRobustCommand{\circled}[1]{\tikz[baseline={([yshift=-0.25em]c.center)}]\node[circle, draw, line width=0.45pt,
  inner sep=0pt, minimum size=8.8pt, font=\scriptsize] (c) {#1};}
\newcommand{\finding}[1]{{\setlength{\fboxsep}{1pt}\colorbox{gray!20}{#1)}}\nobreak}

\usepackage{fontawesome5}
\usetikzlibrary{patterns,shapes.geometric}
\definecolor{s2gray}{HTML}{647168}
\definecolor{s2panel}{HTML}{F3F6EE}
\definecolor{s2light}{HTML}{CED8C7}
\newcommand{\rttask}[1]{{\fontencoding{T1}\fontfamily{lmtt}\selectfont #1}}
\definecolor{clprobot}{HTML}{7C9865}
\definecolor{clpfrost}{HTML}{B4C7A3}
\definecolor{clpego}{HTML}{3E6B57}
\definecolor{clpweb}{HTML}{6A894F}
\newtcolorbox{promptpanel}[4][]{enhanced, colback=#2!11, colframe=#2, boxrule=0.5pt, arc=3pt, #1,
  left=21.5mm, right=2.5mm, top=2mm, bottom=2mm, before skip=0pt, after skip=0pt,
  fontupper=\small, colupper=clpnavy, before upper={\setlength{\parskip}{2.4pt}},
  overlay={%
    \begin{tcbclipinterior}\fill[#2!28] (interior.south west) rectangle ([xshift=19mm]interior.north west);\end{tcbclipinterior}
    \draw[#2!70, line width=0.5pt] ([xshift=19mm]interior.north west) -- ([xshift=19mm]interior.south west);
    \node[circle, fill=#2, draw=white, line width=0.8pt, minimum size=9mm, inner sep=0pt, text=white, font=\Large] (badge)
      at ([xshift=9.5mm, yshift=2.4mm]interior.west) {#3};
    \node[anchor=north, text=#2!80!black, font=\small\bfseries, inner sep=0pt] at ([yshift=-1.3mm]badge.south) {#4};}}
\newenvironment{promptlist}{\list{-}{\leftmargin=0.9em\labelwidth=0.5em\labelsep=0.4em\itemsep=0pt\parsep=0pt\topsep=0pt\partopsep=0pt}}{\endlist}

\definecolor{clperr}{HTML}{B8583F}
\newcommand{\caperr}[1]{\textcolor{clperr}{#1}}
\newtcolorbox{chatwindow}[4][]{enhanced, colback=#2!7, colframe=#2, boxrule=0.5pt, arc=3pt,
  title={#3\hspace{1.4mm}#4}, coltitle=white, colbacktitle=#2, fonttitle=\small\bfseries,
  toptitle=0.6mm, bottomtitle=0.6mm, left=1.6mm, right=1.6mm, top=1.1mm, bottom=1.2mm,
  before skip=0pt, after skip=0pt, fontupper=\small, colupper=clpnavy, #1}
\newcommand{\chatrequest}[3]{\par\noindent\hfill
  \tcbox[enhanced, nobeforeafter, colback=white, colframe=#1!60, boxrule=0.4pt, arc=2mm,
    left=0.9mm, right=0.9mm, top=0.9mm, bottom=0.5mm,
    overlay={\node[circle, fill=#1, minimum size=5.4mm, inner sep=0pt, text=white, font=\scriptsize]
      at ([xshift=3.9mm, yshift=-2.9mm]frame.north east) {\faUser};}]%
    {\begin{tabular}{@{}c@{}}\includegraphics[width=#2]{#3}\\[-0.4mm]
     {\footnotesize\color{clpnavy!80}prompt (\cref{fig:supp_prompts}) + 16 frames}\end{tabular}}%
  \hspace*{6.6mm}\par}
\newtcolorbox{chatreply}[3][]{enhanced, colback=white, colframe=clpnavy!22, boxrule=0.4pt, arc=2mm,
  left skip=6.6mm, left=1.3mm, right=1.3mm, top=0.7mm, bottom=0.9mm, before skip=0.9mm, after skip=0pt,
  halign=flush left, fontupper=\small, colupper=clpnavy, before upper={{\footnotesize\bfseries #3}\par\vspace{0.3mm}},
  overlay={\node[circle, fill=clpnavy, minimum size=5.4mm, inner sep=0pt]
    at ([xshift=-3.9mm, yshift=-2.9mm]frame.north west) {\includegraphics[height=\csname clplogoh#2\endcsname]{figures/supp/logo_#2.pdf}};}, #1}

\tcbset{chatused/.style={colframe=#1, boxrule=0.6pt}}
\newcommand{\chatusedmark}[1]{\hspace{0.8mm}\textcolor{#1}{\faCheckCircle}}

\newlength{\qualw}
\newlength{\qualh}
\newlength{\qualgw}
\newlength{\qualpw}

\newcommand{\qualtime}[1]{\makebox[7pt]{\rotatebox{90}{\makebox[\qualh]{\scriptsize #1}}}\hspace{2pt}}
\newcommand{\qualframes}[2]{\qualtime{#2}%
  \includegraphics[width=\qualw]{figures/supp/qual/c#1_gt.jpg}\hspace{1.5pt}%
  \includegraphics[width=\qualw]{figures/supp/qual/c#1_ours.jpg}\hspace{1.5pt}%
  \includegraphics[width=\qualw]{figures/supp/qual/c#1_cosmos.jpg}}
\newcommand{\qualheader}{\par\makebox[\qualpw]{}\hspace{6pt}\begin{minipage}{\qualgw}\hspace*{9pt}%
  \makebox[\qualw]{Ground truth}\hspace{1.5pt}\makebox[\qualw]{Ours}\hspace{1.5pt}\makebox[\qualw]{Cosmos3-Nano}\end{minipage}\par\vspace{1pt}}
\newcommand{\qualcase}[6]{\par
  \begin{minipage}[c]{\qualpw}\raggedright\scriptsize
    \textcolor{#2!85!black}{\textbf{#3}}\par\vspace{1pt}\textcolor{clpnavy}{``#4''}
  \end{minipage}\hspace{6pt}%
  \begin{minipage}[c]{\qualgw}
    \qualframes{#1_t1}{#5}\\[1pt]
    \qualframes{#1_t2}{#6}
  \end{minipage}\par\vspace{3pt}}

\title{Cosmos-Latent-Policy: Video Foundation Model is Action Policy Learner in Latent Space}
\author[1,2,*]{Ziyu Shan}
\author[2]{Xiao Ma}
\author[2]{Gaoyuan Wu}
\author[1]{Dikai Liu}
\author[1]{Yatian Pang}
\author[1]{Lu Shi}
\author[3]{Daquan Zhou}
\author[1]{Ruihua Zhang}
\author[1,$\dagger$]{Duomin Wang}
\author[1]{Ming-Yu Liu}
\author[2]{Ziwei Wang}
\affil[1]{NVIDIA}
\affil[2]{Nanyang Technological University}
\newsavebox{\projectpagebox}
\newcommand{\projectpagelink}{\hspace{1.5em}\usebox{\projectpagebox}}
\affil[3]{Peking University\protect\\\textsuperscript{*}This work was conducted during an internship at NVIDIA, \textsuperscript{$\dagger$}Project lead\protect\projectpagelink}

\begin{abstract}
World-action models (WAMs) couple future forecasting with robotic control, but their reliance on large video generators makes training costly and slows inference with iterative future synthesis. Our key insight is that the latent states that condition the generator of a video world model carry the motion priors it needs from the prompt, so a policy can exploit these states without generating videos. We therefore present \method, an efficient two-stage framework that trains a lightweight latent gateway through the generator of the world model and learns to act through it, saving training resources while remaining competitive with WAMs. First, learnable queries with only about 1M parameters form the sole conditioning interface between the frozen vision-language reasoner and video generator of Cosmos3-Nano. Trained with the generator's native denoising objective on curated web, egocentric, and robot videos, this gateway matches the original model in video quality and caption following. Second, a lightweight action expert reads task semantics from the query states and spatial details from the visual states without attending to the text, and is midtrained across embodiments with action supervision alone. As a result, \method is the most robust to perturbed robot initial states on LIBERO-Plus (88.1\%), surpasses all compared WAMs on SimplerEnv, and is on par with the best on LIBERO (99.1\%) and RoboTwin~2.0 (90.8\%). It  also outperforms its 16B base WAM with 9B parameters, 2.7$\times$/1.9$\times$ fewer post-training FLOPs/GPU-hours at matched SimplerEnv success, and up to 5$\times$ lower action-chunk latency. On five real-world tasks, it reaches 81.0\% average success versus 54.5\% for the best baseline.
\end{abstract}

\makeatletter
\patchcmd{\maketitle}{\vskip11pt}{\vskip7pt}{}{\typeout{TEASERSPACE: maketitle patch failed}}
\patchcmd{\maketitle}{\vskip20pt}{\vskip8pt}{}{\typeout{TEASERSPACE: maketitle patch failed}}
\makeatother
\hypersetup{pdftitle={Cosmos-Latent-Policy: Video Foundation Model is Action Policy Learner in Latent Space},
  pdfauthor={Ziyu Shan, Xiao Ma, Gaoyuan Wu, Dikai Liu, Yatian Pang, Lu Shi, Daquan Zhou, Ruihua Zhang, Duomin Wang, Ming-Yu Liu, Ziwei Wang}}
\begin{document}
\sbox{\projectpagebox}{\fontsize{9}{10}\selectfont\href{https://zyshan0929.github.io/Cosmos-Latent-Policy/}{\raisebox{-0.15em}{\includegraphics[height=1em]{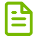}}\hspace{0.35em}\textbf{Project Page}}}
\maketitle
\abscontent

\par\vspace{1mm}
\noindent\begin{minipage}{\linewidth}\captionsetup{skip=3pt}
\centering
\includegraphics[width=\linewidth]{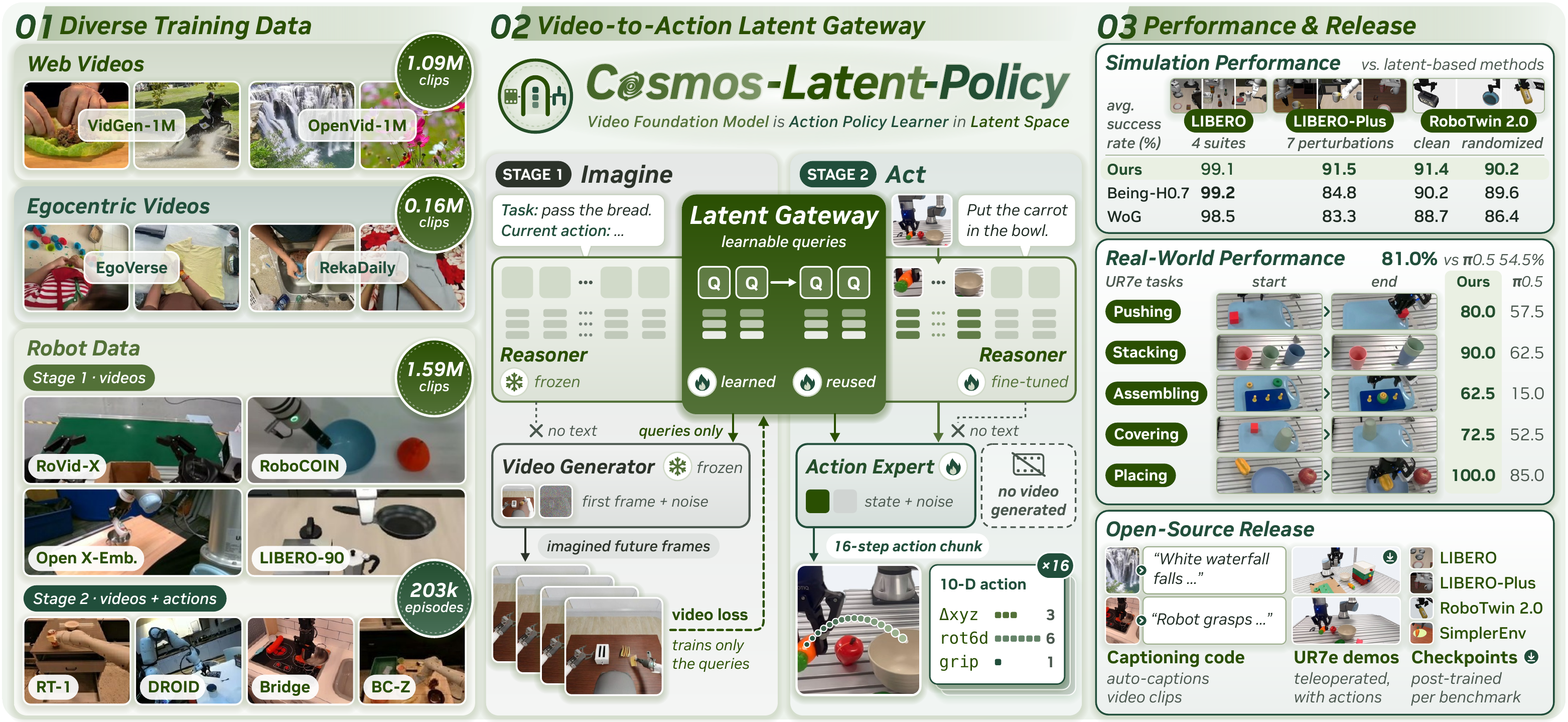}\par
\teasercaption{\textbf{\method learns a latent gateway into a video world model and reuses it to act.}
    \emph{Left:} diverse videos train Stage~1, and robot data train Stage~2.
    \emph{Middle:} learnable queries are the sole interface between the frozen reasoner and generator
    (Stage~1, Imagine); an action expert acts through them without generating video (Stage~2, Act).
    \emph{Right:} average success (\%) of \method \vs latent-based WAMs in simulation (bold: best; all baselines in Supp.~F),
    and \vs $\pi_{0.5}$ on five real-world tasks (\cref{tab:real}).}
\label{fig:teaser}
\end{minipage}

\newpage
\section{Introduction}
\label{sec:intro}

World-action models (WAMs) have emerged as a promising paradigm that unifies future prediction and action generation within a single generative model~\citep{wang2026world}.
Existing WAMs either explicitly synthesize future observations to guide action generation or decode actions from the intermediate representations of a video generation model~\citep{kim2026cosmos,bi2025motus,liao2025genie,li2026causal,ye2026world}.
Although this design exploits the rich physical priors learned by large-scale pretrained video generators, it incurs a high computational cost.
Specifically, the policy must retain a video generator with billions of parameters, and adapting this generator to robot data makes training computationally intensive.
Moreover, most WAMs iteratively denoise future frames at each step, which causes slow inference~\citep{yuan2026fast,zhao2026faster}.

To improve efficiency, Fast-WAM~\citep{yuan2026fast} skips future synthesis at test time, but it still requires video co-training and finds that this co-training contributes more than the imagined futures. Meanwhile, latent WAMs~\citep{su2026world,luo2026beingh07} instead predict future observations in a compact latent space (\eg, that of DINOv2~\citep{oquab2024dinov2}) rather than in pixel space.
However, these methods still retain either a video generator inside the policy or a future-prediction objective in policy training. Consequently, their policy training still fits future observations alongside the actions, which keeps it computationally heavy. This cost raises a natural research question: \textbf{\textit{Can a robot policy exploit the motion priors} of a video world model without training a video generator?}

Our key insight is that the latent conditioning interface of a video world model carries motion priors that can be reused for control.
In the Cosmos3 world models~\citep{agarwal2026cosmos}, a vision-language reasoner encodes the prompt into conditioning states, and a video generator predicts the future frames from these states.
To turn these states into a physically plausible future, the generator requires them to carry the motion priors it needs from the prompt.
Moreover, these states are computed before any frame is synthesized, so a policy can read them without running the generator.
However, the original generator reads the states of every prompt token, and no dedicated interface isolates this knowledge.
To address this issue, we introduce a \emph{latent gateway}: a small set of learnable queries that forms the sole conditioning interface between the reasoner and the generator.
We keep both models frozen and train only these queries with the native denoising objective of the generator, which forces the queries to carry everything the generator needs from the prompt to predict the future.
In this way, the gateway compresses these motion priors into its conditioning space, and a policy initialized from it can exploit them without training a video generator.

Based on this insight, we propose \method (\cref{fig:teaser}), an efficient two-stage framework that learns this latent gateway through the pretrained video foundation model (\ie, Cosmos3) and uses it for robotic control.
Specifically, Stage~1 (\emph{Imagine}) learns to imagine in latent space: we curate and annotate a large-scale corpus of web, egocentric, and robot videos and append a small set of learnable queries to the input of the frozen vision-language reasoner.
Through an attention mask, these queries become the sole conditioning interface of the frozen video generator, and we train only the lightweight queries with the native denoising objective of the generator.
Notably, the frozen generator conditioned only through this lightweight gateway matches the original model in video quality and caption following (\cref{sec:gateway}).
Subsequently, Stage~2 (\emph{Act}) learns to act without generating video: we discard the generator and attach a lightweight action expert to the reasoner.
In every layer, the expert reads task semantics from the query states and spatial details from the visual states without attending to the text tokens.
Finally, we fine-tune the model on robot demonstrations from many datasets and embodiments with action supervision alone.

In experiments on four simulation benchmarks and a real UR7e robot, \method reaches 99.1\% average success on LIBERO~\citep{liu2023libero}, which is 0.1 points below the latent-based approach Being-H0.7~\citep{luo2026beingh07} and above all other compared methods.
On LIBERO-Plus~\citep{liberoplus2025}, it reaches 91.5\% and is the most robust to perturbed robot initial states.
On SimplerEnv~\citep{li2024simplerenv}, it outperforms all compared WAMs in the three settings with 79.9\% on WidowX and 83.7\% in Google Robot visual matching, and it ties for first in Google Robot variant aggregation with 77.9\%.
On the bimanual RoboTwin~2.0~\citep{chen2025robotwin2}, its average success of 90.8\% is within 0.1 points of the best method.
In addition, with only 9B parameters and no video generation during policy training, \method outperforms its 16B base WAM Cosmos3-Nano on LIBERO, SimplerEnv, and RoboTwin~2.0 and matches it on LIBERO-Plus.
On SimplerEnv, it needs 2.7$\times$ less post-training compute than Cosmos3-Nano at matched success and predicts an action chunk 5$\times$ faster, as fast as the smaller Fast-WAM.
On five real UR7e tasks, it reaches 81.0\% success \vs 54.5\% for $\pi_{0.5}$~\citep{intelligence2025pi_}.

\noindent In summary, our main contributions are as follows:
\begin{itemize}
  \item We propose \method, a framework that learns a latent gateway using a frozen video world model and acts through it with a lightweight action expert without generating video in training or inference.
  \item We curate 2.84M web, egocentric, and robot clips with a deterministic cleaning pipeline and caption them with the current action or the visible motion. Trained on these captioned clips, the gateway matches the original model in video quality and caption following, and policy success rises steadily with more of this data.
  \item Experiments on four simulation benchmarks and a real-world UR7e robot platform show that  \method  is competitive with the best baselines and outperforms its 16B base WAM on LIBERO, LIBERO-Plus, RoboTwin~2.0, and SimplerEnv.
\end{itemize}

\begin{figure*}[t]
  \centering
  \includegraphics[width=\textwidth]{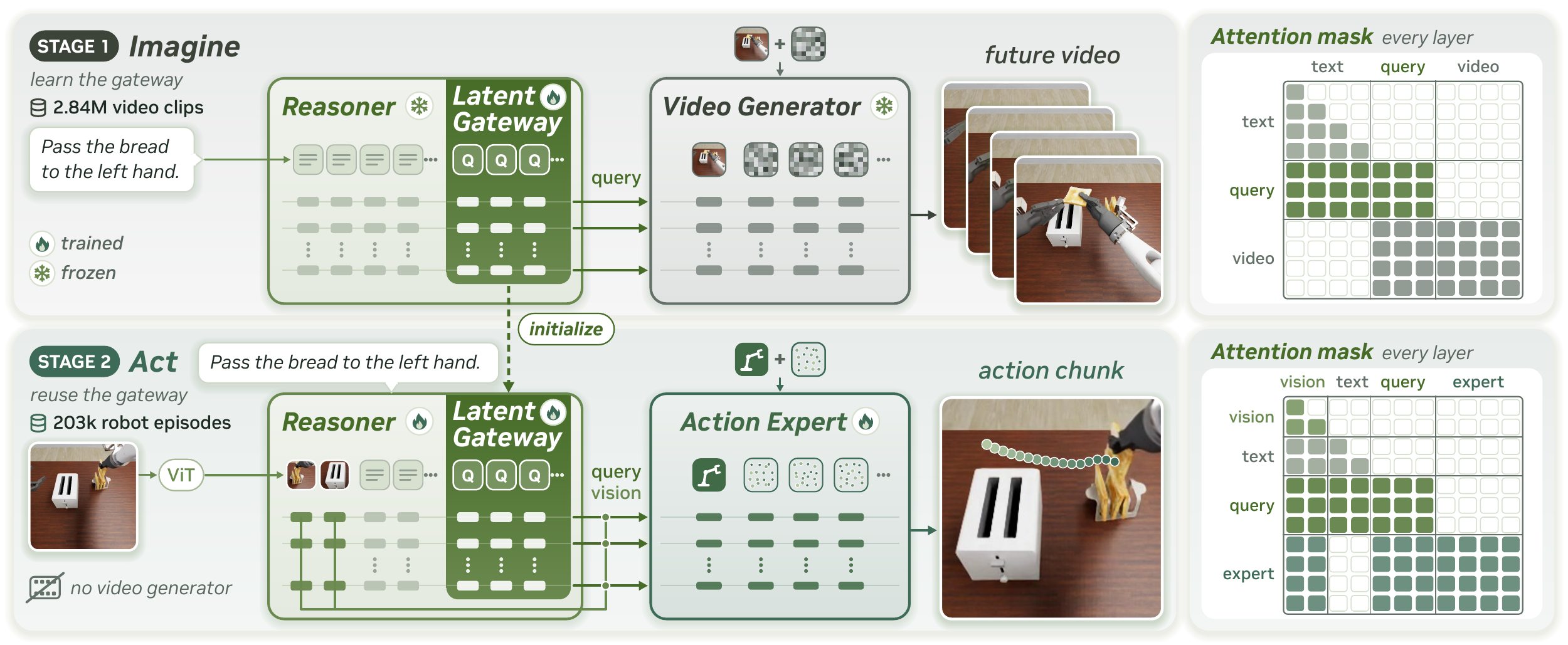}
  \caption{\textbf{Overview of \method.}
    \textbf{Stage~1 (Imagine):} learnable queries $Q_0$ appended to the caption form the \emph{latent gateway} between the
    frozen reasoner and generator, and only $Q_0$ is trained by the generator's flow-matching loss.
    \textbf{Stage~2 (Act):} without the generator, an action expert denoises actions from the robot state by reading only
    the visual and query states ($V_l$, $Q_l$) of every reasoner layer.
    Bars are layers and columns are tokens. \emph{Right:} attention masks (filled cell: row token attends to column token).}
  \label{fig:method}
  \vspace{-3mm}
\end{figure*}

\section{Related work}
\label{sec:related}

\noindent\textbf{World-action models.}
WAMs couple action prediction with forecasting the future~\citep{wang2026world,chen2026uniwam}.
Some generate future frames and infer actions from them~\citep{du2023learning,ko2024avdc,bharadhwaj2025gen2act,shan2026dvg,feng2025vidar}, whereas others denoise video and actions jointly or decode actions from the intermediate representations of the generator~\citep{guo2024prediction,zhu2025unified,li2025unified,liang2025video,bi2025motus,kim2026cosmos,liao2025genie,liang2026mm,li2026causal,ye2026world,shen2026videovla}.
To reduce inference cost, several WAMs read generator states after a single denoising step or through layer-wise adapters with learnable action tokens~\citep{hu2025video,wen2024vidman,pai2025mimic,ma2026dit4dit}, condition on predicted futures more cheaply~\citep{zhao2026faster}, or skip future prediction at test time~\citep{li2025unified,yuan2026fast,ye2026gigaworld}.
However, all of them still train a video generator on robot data inside the policy.
Latent WAMs~\citep{su2026world,luo2026beingh07,zheng2025flare,sun2026vla,zhang2025dreamvla} instead couple the policy with future prediction in a compact latent space such as that of DINOv2~\citep{oquab2024dinov2} and mostly learn both jointly.
LaWAM~\citep{chen2026lawam} instead first learns a latent world model in a frozen DINOv3 space~\citep{simeoni2025dinov3} and then trains its policy to regress the latent actions of this model.
Our gateway is one such latent space: it conditions the frozen generator of a pretrained world model and is learned with the generator's native denoising objective before policy training, like queries for image generators~\citep{dong2024dreamllm,pan2025metaqueries,chen2025blip3o}. More related works, including the latent-based approaches, are discussed in the supplementary material Supp.~H.

\noindent\textbf{Vision-language-action models.}
Vision-language-action (VLA) models build robot policies on vision-language backbones~\citep{zitkovich2023rt,kim2025openvla,black2024pi_0,intelligence2025pi_,bjorck2025gr00t,starvla2026,li2026sla}.
Like earlier generalist policies~\citep{brohan2022rt,team2024octo}, they emit actions as discrete tokens~\citep{brohan2022rt,zitkovich2023rt,kim2025openvla}, through regression heads~\citep{kim2025fine}, or through diffusion or flow-matching heads and experts~\citep{team2024octo,cogact2024,black2024pi_0,intelligence2025pi_,bjorck2025gr00t,xvla2025}.
Several condition the action module on the backbone layer by layer through shared attention~\citep{black2024pi_0} or through attention to the vision-language states and to appended learnable action queries~\citep{vlaadapter2025}.
Our action expert also reads the backbone layer by layer, but it never attends to the text states and receives the instruction only through the latent gateway.
Other VLAs pretrain on action-free videos to predict future frames~\citep{wu2024unleashing,cheang2024gr} or latent actions~\citep{ye2025lapa}.
InternVLA-A1.5~\citep{internvla2026a15} adds latent foresight to a VLA by back-propagating the loss of a frozen video generator during policy training and discards the generator at inference.
In contrast, \method learns its gateway inside the world model without action labels, so its policy training involves no video generator.

\section{Method}
\label{sec:method}

Given camera observations and a language instruction, \method predicts robot actions through the latent conditioning interface of a pretrained video world model.
As illustrated in \cref{fig:method}, Stage~1 (\emph{Imagine}) first learns a latent gateway between the reasoner and the generator.
Subsequently, we train an action expert that acts through this gateway without generating video in Stage~2 (\emph{Act}).

\subsection{Preliminaries}
\label{sec:prelim}

\noindent\textbf{Problem formulation.}
We study language-conditioned robot manipulation, where a policy $\pi$ receives the camera views $\mathbf{o}_t$, the robot state $\mathbf{s}_t$, and an instruction $\ell$ at time step $t$ and predicts a chunk of $H$ future actions $A=[\mathbf{a}_t,\dots,\mathbf{a}_{t+H-1}]\sim\pi(\cdot\mid\mathbf{o}_t,\mathbf{s}_t,\ell)$.

\noindent\textbf{Video world model.}
We build on the video world model Cosmos3-Nano~\citep{agarwal2026cosmos}, which consists of two transformer streams with $L$ layers each.
Specifically, the \emph{reasoner} $\mathcal{R}$ is a vision-language model that encodes the prompt into conditioning states at every layer.
The \emph{generator} $\mathcal{G}$ then denoises the latent frames $\mathbf{z}=[\mathbf{z}^0,\mathbf{z}^{1:T}]$ of a video VAE, where $\mathbf{z}^0$ encodes the first frame and $\mathbf{z}^{1:T}$ encode the subsequent frames.
In every layer, the generator tokens attend to the states of the reasoner, through which the prompt conditions the generated video.
For both videos and actions, we adopt flow matching~\citep{lipman2022flow} in its rectified-flow form~\citep{liu2023rectifiedflow}.
Given a clean sample $\mathbf{x}$, Gaussian noise $\boldsymbol{\epsilon}$, and a noise level $\tau\in[0,1]$, a network receives the noisy sample $\mathbf{x}_\tau=(1-\tau)\,\mathbf{x}+\tau\,\boldsymbol{\epsilon}$ and predicts the velocity $\boldsymbol{\epsilon}-\mathbf{x}$, along which the denoising is performed.

\subsection{Learning to Imagine in Latent Space}
\label{sec:stage1}

The goal of Stage~1 is to learn to imagine in latent space. Specifically, this stage is trained to compress the motion priors that the frozen generator needs from the prompt into latent states and transfer them to policy learning in subsequent stages.
Thus, we make learnable queries the sole conditioning interface between the frozen reasoner and generator and train only them on captioned video clips.

\noindent\textbf{Learnable queries.}
Specifically, we append $N$ learnable query embeddings $Q_0\in\mathbb{R}^{N\times d}$ to the input sequence of the reasoner after the prompt, where $d$ is the hidden size of the reasoner.
Without any additional encoder, the reasoner processes the queries in the same way as the prompt tokens and produces their states $Q_l$ at every layer $l\in\{1,\dots,L\}$.

\noindent\textbf{Gateway attention.}
To make these queries the sole conditioning interface, we modify only the attention mask of the world model and apply the same mask in every layer (\cref{fig:method}, right).
Let $\mathcal{P}$, $\mathcal{Q}$, and $\mathcal{X}$ denote the prompt, query, and generator tokens, respectively, and let the attention set $\mathcal{N}(i)$ contain the tokens whose keys and values a token $i$ attends to.
Our mask defines these attention sets as
\begin{equation}
  \mathcal{N}(p)=\{p'\!\in\!\mathcal{P}:p'\le p\},\;\;
  \mathcal{N}(q)=\mathcal{P}\cup\mathcal{Q},\;\;
  \mathcal{N}(x)=\mathcal{Q}\cup\mathcal{X},
  \label{eq:mask}
\end{equation}
for $p\in\mathcal{P}$, $q\in\mathcal{Q}$, and $x\in\mathcal{X}$, where $p'\le p$ means that the prompts come before $p$ in the sequence.
Specifically, the prompt attends causally to itself, the queries to the prompt and themselves, and the generator only to the queries and itself.
Consequently, the queries form the sole conditioning interface between the reasoner and the generator, and we refer to them as the \emph{latent gateway}.
Moreover, the prompt states do not depend on the queries, which allows the frozen reasoner to encode the prompt only once.
In this way, training forces the latent gateway to compress everything that the frozen generator needs from the prompt to predict the future, which we term motion priors.

\noindent\textbf{Training objective via video loss.}
We train the gateway on image-to-video generation, where the reasoner encodes the caption $c$ of a clip in the prompt and the generator predicts the future latent frames $\mathbf{z}^{1:T}$ from the clean first latent frame $\mathbf{z}^0$ through the query states.
With the reasoner, the generator, and the VAE frozen, we optimize only $Q_0$ with the native denoising objective of the generator:
\begin{equation}
  \begin{aligned}
    \min_{Q_0}\;&\mathbb{E}\,\big\|\mathcal{G}\big(\mathbf{z}^{1:T}_{\tau},\tau;\,\mathbf{z}^{0},\{Q_l\}_{l=1}^{L}\big)-\big(\boldsymbol{\epsilon}-\mathbf{z}^{1:T}\big)\big\|_2^2,\\
    &\text{where } Q_l=\mathcal{R}_l(c;\,Q_0),
  \end{aligned}
  \label{eq:stage1}
\end{equation}
and the expectation is computed over clips, noise levels, and Gaussian noise.
As a result, the gateway learns to express what the caption implies about the future scene in the conditioning space of the generator.

\begin{figure*}[t]
  \centering
  \includegraphics[width=\textwidth]{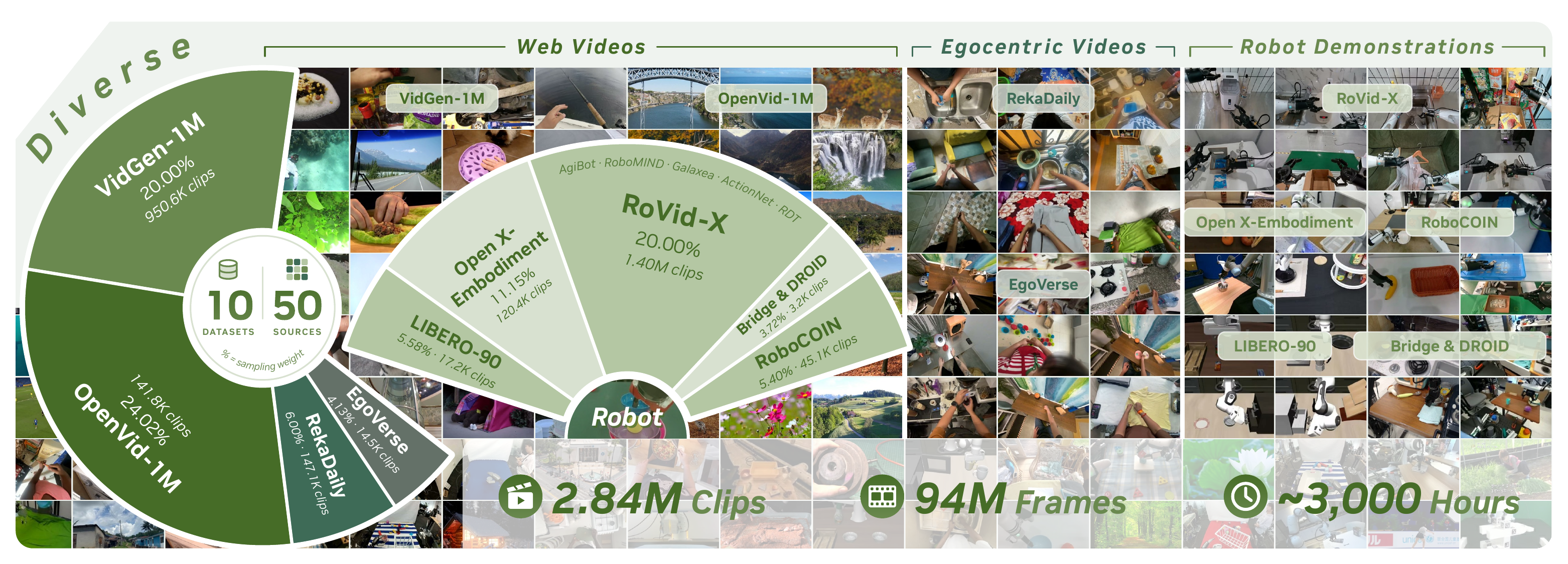}
  \caption{\textbf{Stage-1 training data.}
    2.84M video clips (94M frames, about 3,000 hours) from 10 datasets and 50 sources: web videos (VidGen-1M,
    OpenVid-1M), egocentric videos (EgoVerse, RekaDaily), and robot demonstrations (RoVid-X, Open X-Embodiment,
    LIBERO-90, BridgeData~V2, DROID, and RoboCOIN). The wheel gives each dataset's sampling weight and clip count; the
    mosaics show sample clips.}
  \label{fig:data}
  \vspace{-3mm}
\end{figure*}

\subsection{Learning to Act without Generating Video}
\label{sec:stage2}

The goal of Stage~2 is to learn to act without generating video, with the instruction reaching the policy only through the gateway.
To this end, we discard the generator and the VAE and train a lightweight action expert that acts through the gateway learned in Stage~1.

\noindent\textbf{Instruction-agnostic visual states.}
In this stage, the prompt of the reasoner consists of the camera views $\mathbf{o}_t$ followed by the instruction $\ell$, and the queries initialized from Stage~1 follow the prompt under the attention rules of \cref{eq:mask}.
Consequently, the causal mask keeps the visual states $V_l$ independent of the instruction that follows them.
Instead, the query states $Q_l$ attend to the views and the instruction, so the instruction leaves the reasoner only through the gateway.

\noindent\textbf{Lightweight action expert.}
To predict actions, we attach a lightweight action expert $\mathcal{E}$ to the reasoner, and the $l$-th layer of the expert reads the $l$-th layer of the reasoner.
Specifically, the expert takes a robot-state token and $H$ noisy action tokens, and in layer $l$ these tokens attend to each other and cross-attend to the context $C_l=[\,V_l\,;\,Q_l]$, 
which excludes the text states.
Moreover, the noise level conditions every layer through adaptive layer normalization~\citep{peebles2023scalable}.
In this way, the visual states $V_l$ give the expert direct access to the spatial details that compact future-conditioned representations convey poorly on spatially constrained tasks~\citep{su2026world}, while the task semantics reach it only through $Q_l$.

\noindent\textbf{Unified action space.}
To train a single expert across embodiments, we convert all robot data into a unified end-effector action space (Supp.~C.1).
Specifically, we represent each arm by the translation of its end effector in the robot base frame, its rotation relative to the current orientation in the 6D representation~\citep{zhou2019continuity}, and its commanded gripper opening.
We then concatenate the arms of each robot, zero-pad them to a fixed dimension $D$, and normalize the actions per dataset, which is similar to Cosmos3 \citep{agarwal2026cosmos}.

\noindent\textbf{Training objective via action loss.}
Let $A\in\mathbb{R}^{H\times D}$ denote a chunk of normalized actions and $M$ the mask of its valid dimensions.
Given the noisy chunk $A_\tau=(1-\tau)A+\tau\boldsymbol{\epsilon}$, we minimize the flow-matching loss
\begin{equation}
  \mathcal{L}_{\text{act}}=\mathbb{E}\,\big\|M\odot\big(\mathcal{E}(A_\tau,\tau,\mathbf{s}_t;\{C_l\}_{l=1}^{L})-(\boldsymbol{\epsilon}-A)\big)\big\|_2^2
  \label{eq:stage2}
\end{equation}
with respect to the expert, the queries, and the reasoner, which are trained jointly (Supp.~D.2).

\noindent\textbf{Inference.}
At inference, one reasoner pass produces the contexts $\{C_l\}_{l=1}^{L}$, and the expert integrates the flow from noise to an action chunk with a few Euler steps.

\begin{table*}[t]
  \caption{\textbf{Summary across benchmarks}: success rates (\%); ours: mean of three training seeds. LIBERO-Plus: mean over the seven perturbation dimensions; SimplerEnv: average of each setting over the coke, near, and drawer tasks for Google Robot (apple task: Supp.~F.3). Best in \textbf{bold}, second \underline{underlined}; \latkey{blue}: best among latent-based WAMs; --: not reported, or zero-shot on LIBERO-Plus (Supp.~F.2).}
  \label{tab:summary}
  \vspace{-2mm}
  \tablestyle{4.7pt}{0.95}
  \begin{adjustbox}{max width=\textwidth}%
  \begin{threeparttable}
  \begin{tabular}{l ccccc c cc ccc}
    \toprule
    & \multicolumn{5}{c}{LIBERO} & LIBERO-Plus & \multicolumn{2}{c}{RoboTwin~2.0} & \multicolumn{3}{c}{SimplerEnv} \\
    \cmidrule(lr){2-6}\cmidrule(lr){7-7}\cmidrule(lr){8-9}\cmidrule(lr){10-12}
    Method & Spatial & Object & Goal & Long & Avg. & Avg. & Clean & Random & WidowX VM & Google VM & Google VA \\
    \midrule
    \grouprow{12}{VLA-based methods}
    $\pi_0$~\citep{black2024pi_0} & 96.8$^\ddagger$ & 98.8$^\ddagger$ & 95.8$^\ddagger$ & 85.2$^\ddagger$ & 94.2$^\ddagger$ & \na & 65.9$^\ddagger$ & 58.4$^\ddagger$ & 69.2$^\ddagger$ & 79.6$^\ddagger$ & 66.1$^\ddagger$ \\
    $\pi_{0.5}$~\citep{intelligence2025pi_} & 98.8 & 98.2 & 98.0 & 92.4 & 96.9 & 87.9$^\ddagger$ & 82.7$^\ddagger$ & 76.8$^\ddagger$ & 46.9$^\ddagger$ & \na & \na \\
    OpenVLA-OFT~\citep{kim2025fine} & 97.6 & 98.4 & 97.9 & 94.5 & 97.1 & 80.7$^\ddagger$ & 15.6$^*$ & 14.7$^*$ & 41.8$^\ddagger$ & 63.0$^\ddagger$ & 45.5$^\ddagger$ \\
    StarVLA-$\alpha$~\citep{ye2026starvla} & 99.0 & \second{99.8} & 98.5 & 94.1 & 97.9 & \na & 88.2 & 88.3 & 64.6 & 79.7 & 73.8 \\
    X-VLA~\citep{xvla2025} & 98.2 & 98.6 & 97.8 & 97.6 & 98.1 & 82.2$^*$ & 84.2$^*$ & 82.6$^*$ & 74.3$^*$ & \second{88.3} & 75.7 \\
    Xiaomi-Robotics-0~\citep{xiaomirobotics2026} & 98.8 & \best{100.0} & \second{98.8} & 97.2 & 98.7 & 86.7$^*$ & 78.0$^*$ & 75.8$^*$ & 79.2 & \best{89.0} & \second{77.4} \\
    InternVLA-A1.5~\citep{internvla2026a15} & 98.6 & \second{99.8} & 98.6 & \second{98.4} & 98.9 & 85.8 & \best{91.4}$^*$ & \best{90.4}$^*$ & \best{80.8} & 58.1$^*$ & 49.1$^*$ \\
    \grouprow{12}{Video-based WAMs}
    Motus~\citep{bi2025motus} & 96.8 & \second{99.8} & 96.6 & 97.6 & 97.7 & 77.5$^*$ & 88.7 & 87.0 & 66.4$^*$ & 74.6$^*$ & 63.7$^*$ \\
    Fast-WAM~\citep{yuan2026fast} & 98.2 & \best{100.0} & 97.0 & 95.2 & 97.6 & 75.4$^*$ & 90.9$^*$ & \second{90.2}$^*$ & 67.6$^*$ & 75.1$^*$ & 64.4$^*$ \\
    LingBot-VA~\citep{li2026causal} & 98.5 & 99.6 & 97.2 & \best{98.5} & 98.5 & 72.1$^*$ & \second{91.1}$^*$ & \best{90.4}$^*$ & 65.5$^*$ & 74.0$^*$ & 63.0$^*$ \\
    Cosmos Policy~\citep{kim2026cosmos} & 98.1 & \best{100.0} & 98.2 & 97.6 & 98.5 & \na & 63.5$^*$ & 62.1$^*$ & 67.5$^*$ & 75.6$^*$ & 64.8$^*$ \\
    Cosmos3-Nano~\citep{agarwal2026cosmos} & 97.8$^*$ & 99.6$^*$ & 97.8$^*$ & 95.4$^*$ & 97.7$^*$ & \second{90.7}$^*$ & 86.3$^*$ & 85.5$^*$ & 72.3$^*$ & 82.1$^*$ & 74.6$^*$ \\
    \grouprow{12}{Latent-based WAMs}
    Being-H0.7~\citep{luo2026beingh07} & \na & \na & \na & \na & \latbest{\best{99.2}} & 84.8$^\ddagger$ & 90.2 & 89.6 & \na & \na & \na \\
    World Guidance~\citep{su2026world} & 99.0$^*$ & 99.2$^*$ & 98.2$^*$ & \latbest{97.6$^*$} & 98.5$^*$ & 83.3$^*$ & 88.7$^*$ & 86.4$^*$ & 63.5 & 78.0 & 60.7 \\
    LaWAM~\citep{chen2026lawam} & \latbest{\best{99.4}} & 99.6 & 98.4 & 97.0 & 98.6 & 87.6$^*$ & 90.8$^*$ & 88.7$^*$ & 69.2$^*$ & 76.9$^*$ & 66.0$^*$ \\
    \textbf{\method{}} & \second{99.2} & \latbest{\best{100.0}} & \latbest{\best{99.6}} & 97.4 & \second{99.1} & \latbest{\best{91.5}} & \latbest{\best{91.4}} & \latbest{\second{90.2}} & \latbest{\second{79.9}} & \latbest{83.7} & \latbest{\best{77.9}} \\
    \bottomrule
  \end{tabular}
  \begin{tablenotes}[para,flushleft]\footnotesize
    \item[$*$] Reproduced or re-evaluated by us; tuned or our SimplerEnv WAM recipes (Supp.~E.2--E.3).
    \item[$\ddagger$] Third-party compilation or checkpoint (Supp.~E.3).
  \end{tablenotes}
  \end{threeparttable}\end{adjustbox}
  \vspace{-3mm}
\end{table*}

\subsection{Training Data}
\label{sec:data}

\noindent\textbf{Stage-1 video data.}
To train the latent gateway, we curate 2.84M video clips (\cref{fig:data}) that cover web videos from VidGen-1M~\citep{vidgen1m2024} and OpenVid-1M~\citep{openvid2025}, egocentric videos from EgoVerse~\citep{egoverse2026} and RekaDaily~\citep{rekadaily2026}, and robot videos from RoVid-X~\citep{rovidx2026}, Open X-Embodiment~\citep{oxe2024}, RoboCOIN~\citep{robocoin2025}, LIBERO-90~\citep{liu2023libero}, BridgeData~V2~\citep{walke2023bridgedata}, and DROID~\citep{khazatsky2024droid}.
A deterministic pipeline (Supp.~B) first removes exact duplicates and frozen, blank, flickering, cut, blurry, and low-motion clips.
Subsequently, a vision-language model describes the current action in robot and egocentric clips and the visible motion in web clips, and robot and egocentric captions start with the annotated task.

\noindent\textbf{Robot data.}
In Stage~2, we first midtrain the policy on large-scale robot demonstrations from multiple datasets and embodiments, including LIBERO-90~\citep{liu2023libero} and Open X-Embodiment datasets~\citep{oxe2024} such as BridgeData~V2~\citep{walke2023bridgedata}, RT-1~\citep{brohan2022rt}, DROID~\citep{khazatsky2024droid}, and BC-Z~\citep{jang2022bcz}.
Subsequently, we post-train the midtrained model on the training demonstrations of each benchmark (Supp.~C).
To ensure a fair evaluation, no training episode starts from an evaluation initial state, and no checkpoint is selected on test states.

\section{Experiments}
\label{sec:experiments}

\subsection{Setup}
\label{sec:setup}

\noindent\textbf{Simulation benchmarks.}
LIBERO~\citep{liu2023libero} has four suites of 10 tasks with 50 initial states each.
LIBERO-Plus~\citep{liberoplus2025} perturbs LIBERO along seven dimensions in 10,030 tasks.
SimplerEnv~\citep{li2024simplerenv} evaluates WidowX visual matching and Google Robot visual matching (VM) and variant aggregation (VA).
RoboTwin~2.0~\citep{chen2025robotwin2} evaluates bimanual manipulation in clean and domain-randomized scenes.
Each benchmark has its own post-trained model; Supp.~E details the protocols.

\noindent\textbf{Baselines.}
We compare with multiple VLA models including OpenVLA~\citep{kim2025openvla} and $\pi_{0.5}$~\citep{intelligence2025pi_}, with WAMs including Motus~\citep{bi2025motus}, Fast-WAM~\citep{yuan2026fast}, LingBot-VA~\citep{li2026causal}, and our base WAM Cosmos3-Nano~\citep{agarwal2026cosmos}, and with latent-based WAMs including Being-H0.7~\citep{luo2026beingh07}, World Guidance~\citep{su2026world}, and LaWAM~\citep{chen2026lawam}.
Supp.~E.3 lists all their sources.

\noindent\textbf{Implementation details.}
The reasoner follows the Qwen3-VL-8B architecture~\citep{bai2025qwen3}, and we use $N{=}256$ queries with 1.05M parameters in total.
The action expert (hidden size 1024, 1.3B parameters) predicts chunks of $H{=}16$ actions.
Stage~1 trains the queries for 62.5k steps of 384 clips, using the offline latents that the frozen VAE encodes once in advance.
Stage~2 midtrains on $\sim$200k episodes (16.9M frames) from 22 datasets and 9 embodiments, with the reasoner initialized from Cosmos3-Nano, the queries from Stage~1, and the action expert from scratch.
At inference, the expert takes 10 Euler steps, and the policy has 9B parameters (4B on Cosmos3-Edge; Supp.~F.7) against 16B for Cosmos3-Nano.
Supp.~D details the training.

\subsection{Main Results}
\label{sec:results}

\noindent\textbf{Performance across Four Benchmarks.}
\Cref{tab:summary} compares representative methods on the four simulation benchmarks, where \method is within 1 point of the best method in six of the seven settings.
\finding{1} On LIBERO, it reaches 99.1\% average success within 0.1 points of Being-H0.7~\citep{luo2026beingh07}, with the best Goal (99.6\%) and Object (100.0\%) results.
\finding{2} On LIBERO-Plus, it averages 91.5\% over the seven perturbation dimensions (zero-shot from its LIBERO policy: 84.1\% on average, please see Supp.~F.2), 0.8 points above its base WAM.
Moreover, \method is the most robust method to perturbed robot initial states (88.1\%, 10.7 points above the next method), although its training data contain no such perturbations.
\finding{3} On SimplerEnv, it ties for first in Google Robot variant aggregation (77.9\% \vs 77.4\%) and second on WidowX (79.9\%), while two VLAs lead Google VM by 5.3 and 4.6 points (Supp.~F.3).
Moreover, it outperforms all compared WAMs in the three settings, whose reproductions in \cref{tab:summary} are tuned on SimplerEnv or share our recipe (Supp.~E.3).
\finding{4} On the bimanual RoboTwin~2.0, it averages 90.8\% within 0.2 points of the best method under both simulator releases (Supp.~E.2) and 4.9 points above its base WAM.
Trained on clean scenes only, it is best in clean scenes (82.9\%), whereas Motus and $\pi_{0.5}$ transfer better to randomized ones (49.5\% and 46.0\% \vs 40.6\%; Supp.~F.4).

\noindent\textbf{RoboDojo.} On this bimanual benchmark~\citep{chen2026robodojo}, \method is comparable to the top WAM \mbox{X-WAM}~\citep{guo2026unified} at near-floor success (3.72\% \vs 3.83\%; Supp.~F.5).

\noindent\textbf{Comparison with the Base WAM.}
\method outperforms Cosmos3-Nano on LIBERO (+1.4 points), RoboTwin~2.0 (+4.9), and SimplerEnv (+1.6 to +7.6) and matches it on LIBERO-Plus (+0.8), where it leads only under perturbed robot initial states (+21.3).
With our midtraining, Cosmos3-Nano still trails everywhere except on LIBERO-Plus, where the gap is within seed variation (Supp.~F.8).

\noindent\textbf{Based on a Smaller Base Model.}
On the smaller Cosmos3-Edge with 64 queries, our 4B policy is comparable to the 16B Cosmos3-Nano in Google VM and VA and close on WidowX (71.1\% \vs 72.3\%) but worse on LIBERO, LIBERO-Plus, and RoboTwin~2.0 (Supp.~F.7).

\begin{figure}[t]
  \centering
  \includegraphics[width=0.62\textwidth]{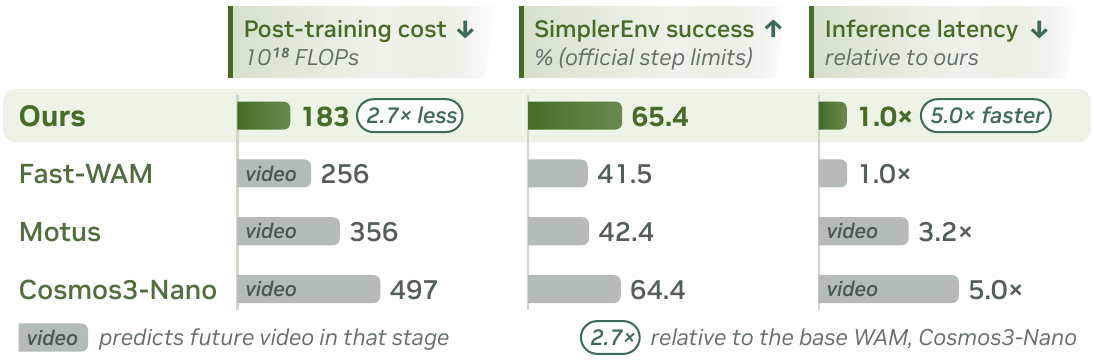}
  \caption{\textbf{Efficiency on SimplerEnv}: post-training compute, success under the official step limits, and latency per action chunk relative to ours on the same GPU. Only ours and Cosmos3-Nano use our midtraining. Motus and Cosmos3-Nano are 3--5$\times$ slower.}
  \label{fig:efficiency}
  \vspace{-3mm}
\end{figure}

\noindent\textbf{Training and Inference Efficiency.}
\cref{fig:efficiency} compares \method with Fast-WAM, Motus, and Cosmos3-Nano on SimplerEnv. We retrain them with their own recipes on the same GPUs and report A800-equivalent GPU-hours (Supp.~F.6).
For fairness, our policy shares a unified recipe with a midtrained Cosmos3-Nano, so both score lower than in \cref{tab:summary}. In this setting, the checkpoints of \cref{tab:summary} keep their margins.

We have the following findings on efficiency:
\finding{1} At similar success in \cref{fig:efficiency} (65.4\% vs. 64.4\%), it needs 2.7$\times$ fewer post-training FLOPs and 1.9$\times$ fewer GPU-hours than the midtrained Cosmos3-Nano, which shares the same midtraining set with ours. In addition, at the higher success of Table 1, our model still needs 2.1$\times$ fewer FLOPs and 1.4$\times$ fewer GPU-hours than Cosmos3-Nano (Supp.~F.6).
\finding{2} On SimplerEnv, our single policy for both embodiments is post-trained with $1.8{\times}10^{20}$ FLOPs in 1,210 GPU-hours, whereas each WAM trains two per-embodiment policies with $2.6$ to $5.0{\times}10^{20}$ FLOPs in 1,250 to 3,780 GPU-hours. Stage~1 and midtraining are one-time costs shared by all benchmarks, about 17,500 GPU-hours in total against 28,800 for midtraining Cosmos3-Nano alone (Supp.~F.6). 
\finding{3} Moreover, our model's 400-GPU-hour checkpoint surpasses the final Fast-WAM and Motus in all three settings, or its 810-GPU-hour one when they use their best executed actions per query.
\finding{4} At inference on the same GPU, it predicts an action chunk on par with Fast-WAM and 3.2$\times$ and 5.0$\times$ faster than Motus and Cosmos3-Nano, which denoise future video at every call ({240}\,ms on one A800 GPU; Supp.~F.6).

\subsection{Does the Gateway Capture Motion Priors?}
\label{sec:gateway}

\begin{table}[t]
  \caption{\textbf{Future prediction, caption alignment, and motion probing} on 120 held-out cases by Cosmos3-Nano (Text) and ours. Alignment: VLM score (1--5); GT: real clips. $R^2$: linear motion probe on 2,000 other held-out clips (Supp.~B.8).}
  \label{tab:gateway}
  \vspace{-2mm}
  \tablestyle{1.7pt}{1.1}
  \begin{tabular}{lcOcOcOcOccO}
    \toprule
    & \multicolumn{2}{c}{PSNR$\uparrow$} & \multicolumn{2}{c}{SSIM$\uparrow$} & \multicolumn{2}{c}{FVD$\downarrow$} & \multicolumn{3}{c}{Alignment$\uparrow$} & \multicolumn{2}{c}{$R^2\uparrow$} \\
    \cmidrule(lr){2-3}\cmidrule(lr){4-5}\cmidrule(lr){6-7}\cmidrule(lr){8-10}\cmidrule(l){11-12}
    & Text & Ours & Text & Ours & Text & Ours & Text & Ours & GT & Text & Ours \\
    \midrule
    Web & \best{14.33} & 14.05 & \best{0.296} & 0.269 & \best{1124} & 1137 & \best{4.55} & 4.45 & 4.80 & & \\
    Ego. & 17.88 & \best{17.91} & 0.521 & \best{0.530} & 1417 & \best{1285} & 3.64 & \best{3.71} & 4.97 & & \\
    Robot & 15.98 & \best{16.26} & 0.666 & \best{0.671} & 1390 & \best{1133} & 3.88 & \best{4.11} & 5.00 & \multirow{-3}{*}{0.44} & \multirow{-3}{*}{\best{0.58}} \\
    \bottomrule
  \end{tabular}
  \vspace{-3mm}
\end{table}

\begin{figure}[t]
  \centering
  \includegraphics[width=0.56\textwidth]{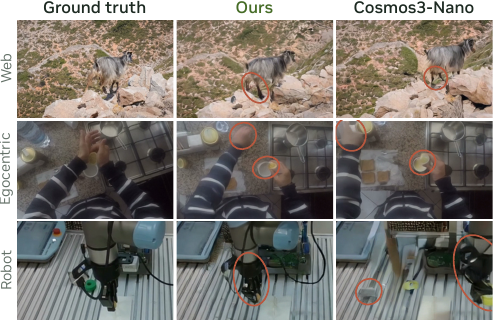}
  \caption{\textbf{Qualitative future prediction} on three held-out test cases. Red ellipses mark where Cosmos3-Nano distorts regions that the gateway renders plausibly. More cases in Supp.~B.6.}
  \label{fig:qual}
  \vspace{-3mm}
\end{figure}

\begin{figure*}[t]
  \centering
  \includegraphics[width=\textwidth]{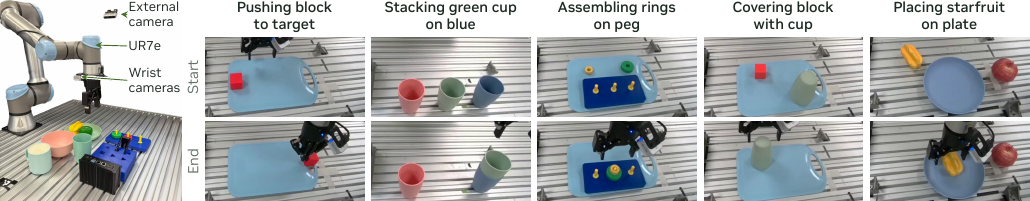}  %
  \caption{\textbf{Real-world setup and tasks.} \emph{Left:} the UR7e arm with an external camera and two wrist cameras. \emph{Right:} the start (top) and end (bottom) external-camera frames of one demonstration for each task of \cref{tab:real}.}
  \label{fig:realworld}
  \vspace{-0.3cm}
\end{figure*}

\noindent\textbf{Video Quality and Alignment.}
If the gateway captures the motion priors that the generator needs from the reasoner, the generator should predict the future well through it alone.
We test this on 120 image-to-video cases from web, egocentric, and robot videos (40 each) with ground-truth futures, all held out from the Stage-1 data (Supp.~B.5).
We compare the gateway with the original Cosmos3-Nano under our training-style prompt, where the generator reads all text states of the reasoner.
We measure PSNR, SSIM~\citep{wang2004ssim}, and FVD~\citep{unterthiner2018fvd} against the ground truth, and since every caption describes the motion of its clip, the test measures how faithfully each interface conveys a described future.

The results in \cref{tab:gateway} show that:
\finding{1} With only about 1M added parameters, the gateway matches or improves all four metrics on egocentric and robot videos, most in robot FVD (1133 \vs 1390), while the original model stays slightly better on web videos (\cref{tab:gateway,fig:qual}; Supp.~B.5--B.6).
\finding{2} A blind VLM judge rates both on par in caption following (4.09 \vs 4.02 of 5; Supp.~B.7). The queries see only the prompt and form the sole interface, so this parity indicates that they carry these priors, as can an adapted text pathway (Supp.~B.5).
\finding{3} On the smaller Cosmos3-Edge, 64 queries stay within 0.93\,dB PSNR and 0.031 SSIM of the Nano gateway in every domain (Supp.~F.7).

\noindent\textbf{Probing for Motion Priors.}
\finding{1} We test whether states computed from the caption alone encode the described motion. For 10,000 clips held out from the Stage-1 data, RAFT optical flow~\citep{teed2020raft} over all video frames gives the direction and log speed of the mean motion of each clip. A linear probe predicts them from the last-layer states of the reasoner, averaged over the queries or the text tokens. Trained on 8,000 clips and tested on the other 2,000, it reaches an $R^2$ of 0.58 with the gateway, against 0.44 for the original model (\cref{tab:gateway}) and 0.31 with random queries. All of them read the same caption, so Stage~1 makes the implied motion linearly readable. After midtraining, the queries keep part of this advantage ($R^2$ 0.50) and still outperform the text states in robot FVD (1296 \vs 1390; Supp.~B.8).
\finding{2} {On the query states of the policy, a linear probe predicting the end-effector displacement and the optical flow of the futures that the frozen generator renders from them also favor our Stage~1 (Supp.~B.8,9).}

\subsection{Real-World Experiments}
\label{sec:real}

\begin{table}[t]
  \caption{\textbf{Real-world} success rates (\%) on five tasks with a UR7e arm. DP: Diffusion Policy. Best in \textbf{bold}.}
  \label{tab:real}
  \vspace{-2mm}
  \tablestyle{3pt}{0.92}
  \begin{tabular}{lccccO}
    \toprule
    Task & DP & DiT4DiT & $\pi_{0.5}$ & Fast-WAM & \textbf{Ours} \\
    \midrule
    Pushing block to target & 32.5 & 50.0 & 57.5 & 62.5 & \best{80.0} \\
    Stacking green cup on blue & 12.5 & 32.5 & 62.5 & 40.0 & \best{90.0} \\
    Assembling rings on peg & 0.0 & 5.0 & 15.0 & 10.0 & \best{62.5} \\
    Covering block with cup & 40.0 & 42.5 & 52.5 & 57.5 & \best{72.5} \\
    Placing starfruit on plate & 32.5 & 40.0 & 85.0 & 72.5 & \best{100.0} \\
    \midrule
    Average & 23.5 & 34.0 & 54.5 & 48.5 & \best{81.0} \\
    \bottomrule
  \end{tabular}
  \vspace{-3mm}
\end{table}

\noindent\textbf{Setup, Baselines, and Evaluation.}
We evaluate a UR7e arm with an external and two wrist cameras on five tasks that cover grasping, pushing, stacking, and assembling (\cref{fig:realworld} and Supp.~G). All methods including the baselines $\pi_{0.5}$~\citep{intelligence2025pi_}, Diffusion Policy (DP)~\citep{chi2025diffusion}, DiT4DiT~\citep{ma2026dit4dit}, and Fast-WAM~\citep{yuan2026fast} are trained on 50 demonstrations and evaluated on 40 trials per task.
Each task is evaluated with 4 training seeds and 10 random initial states (\eg, layout, object positions) per seed, and success is averaged over all trials. Per-seed results are in Supp.~G.3.

\noindent\textbf{Results.}
\finding{1} \method is best on all five tasks and reaches 81.0\% on average, 26.5 points above $\pi_{0.5}$ in \cref{tab:real}.
It also more than doubles the average success of DiT4DiT (34.0\%), whose action module reads the internal states of a video generator.
\finding{2} The largest gain is on assembling rings on the peg, which requires precise placement for the small rings: it succeeds in 62.5\% of the trials, while no baseline exceeds 15.0\% on this task.

\subsection{Ablations}
\label{sec:ablation}

\begin{table}[t]
  \caption{\textbf{Ablations}: success rates (\%), each the mean over three training seeds; RoboTwin: mean of clean and randomized scenes. Ours (\circled{1}): visual and query states, 256 queries from Stage~1 on all Stage-1 data, and a fine-tuned reasoner. More controls and std: Supp.~D.4--D.6; \circled{6}: WoG condition targets (Supp.~D.3).}
  \label{tab:ablation}
  \vspace{-2mm}
  \tablestyle{1.2pt}{0.95}
  \begin{threeparttable}
  \begin{tabular}{clccc}
    \toprule
    & Variant & LIBERO & LIBERO-Plus & RoboTwin \\
    \midrule
    \oursrow \circled{1} & \textbf{Ours} & \textbf{99.1} & \textbf{91.5} & \textbf{90.8} \\
    \grouprow{5}{Action expert context}
    \circled{2} & visual + query + text & 98.7 & 90.1 & 90.2 \\
    \circled{3} & query only & 56.2 & 36.8 & 45.3 \\
    \circled{4} & visual only & 23.6 & 16.4 & 71.2 \\
    \circled{5} & visual + text\tnote{$\dagger$} & 94.7 & 82.8 & 85.5 \\
    \grouprow{5}{Latent query settings}
    \circled{6} & future alignment & 96.2 & 89.3 & 86.9 \\
    \circled{7} & 16/128/512 queries & 92.6/98.7/98.9 & 71.0/90.7/91.2 & 82.3/90.3/90.5 \\
    \grouprow{5}{Stage~1}
    \circled{8} & 0/20/50\% data & 94.5/95.5/98.0 & 82.6/86.7/89.9 & 85.9/88.0/88.7 \\
    \circled{9} & web + egocentric only & 97.4 & 87.5 & 86.6 \\
    \circled{10} & robot only\tnote{$\ddagger$} & 97.8 & 88.9 & 87.7 \\
    \grouprow{5}{Stage~2}
    \circled{11} & frozen reasoner & 87.3 & 61.0 & 62.5 \\
    \circled{12} & no midtraining & 97.9 & 89.8 & 87.9 \\
    \grouprow{5}{Alternatives to Stage~1}
    \circled{13} & LoRA text pathway & 96.6 & 85.6 & 87.2 \\
    \circled{14} & co-training & 97.8 & 87.1 & 88.0 \\
    \circled{15} & no Stage~1, 3$\times$ steps & 97.6 & 84.3 & 87.0 \\
    \bottomrule
  \end{tabular}
  \begin{tablenotes}[para,flushleft]\footnotesize
    \item[$\dagger$] Cosmos3-Nano reasoner without queries.
    \item[$\ddagger$] Without LIBERO-90.
  \end{tablenotes}
  \end{threeparttable}
  \vspace{-3mm}
\end{table}

\Cref{tab:ablation} ablates our design choices on LIBERO, LIBERO-Plus, and RoboTwin~2.0 (Supp.~D.3). Each row changes one design choice, so its drop from ours (\circled{1}) measures what this choice contributes.
\finding{1} The visual and query states are complementary.
Adding the text states to both brings no gain (\circled{2}), whereas success drops to 56.2\% and 36.8\% without visual states (\circled{3}) and to 23.6\% and 16.4\% without query states (\circled{4}), which carry the instruction. The visual states thus show the scene, whereas the queries carry the task and its motion, and neither suffices alone.
Text states of the original reasoner (\circled{5}) or stock Qwen3-VL-8B (Supp.~D.6) cannot replace the queries. With the same visual states, the text states of \circled{5} reach only 82.8\% on LIBERO-Plus, so the gain stems from the gateway, not from the instruction.
\finding{2} Neither future alignment nor too few queries match the gateway.
Queries aligned with future frames like WoG~\citep{su2026world} (\circled{6}) trail even our queries trained on half of the Stage-1 data, and 16 queries are too few, whereas 128 to 512 perform similarly (\circled{7}). Row~\circled{6} matches features of future frames instead of rendering them, and its gap to \circled{1} (89.3\% \vs 91.5\% on LIBERO-Plus) shows that conditioning the generator teaches the queries more than predicting future features.
\finding{3} More and more diverse Stage-1 data help.
Without Stage~1 (\circled{8}, 0\%), success drops to 94.5\% and 82.6\%, and LIBERO-Plus success rises steadily to 86.7\%, 89.9\%, and 91.5\% with 20\%, 50\%, and all of the data.
Stage~1 on only web and egocentric clips (\circled{9}) or only robot clips (\circled{10}) also helps, but neither matches all Stage-1 data. Human and robot videos thus contribute complementary priors.
\finding{4} Both reasoner fine-tuning and midtraining help.
A frozen reasoner (\circled{11}) yields 87.3\% and 61.0\%, likely due to the video--action domain gap (Supp.~F.8), and skipping midtraining (\circled{12}) costs 1.2 and 1.7 points.
\finding{5} Training the queries through the generator beats the alternatives.
LoRA adaptation of the text pathway (\circled{13}) and co-training with the generator's loss (\circled{14}) recover only part of the gain, and static or shuffled-frame targets or a generator without pretraining keep at most 37\% of it (Supp.~D.5). The gain therefore needs a separate Stage~1 that renders coherent motion through the pretrained generator. Over a tuned policy without Stage~1 that reaches 97.6\% on LIBERO (\circled{15}), Stage~1 still adds 4.2 points on the LIBERO-Plus dimensions other than Robot and 6.5 to 7.0 points on SimplerEnv, so it does not stem from an undertrained baseline.

\section{Conclusion}
\label{sec:conclusion}

We present \method, a two-stage framework that learns to imagine and act within a latent space through a gateway. In Stage~1, learnable queries are trained through the frozen generator of a Cosmos3 world model with its own video loss. They form the sole interface between the frozen reasoner and generator. We also curated a large-scale video dataset of 2.84M clips to train the queries.
In Stage~2, a lightweight action expert acts from the query and visual states without generating video.
The 9B policy reaches 99.1\% on LIBERO and 91.5\% on LIBERO-Plus, leads all compared WAMs on SimplerEnv, beats its 16B base WAM, and reaches 81.0\% on five real-world tasks. Code, captions, and checkpoints will be made publicly available soon.

\clearpage
\begingroup
\raggedright
\sloppy
\makeatletter
\renewcommand{\bibsection}{%
  \par\noindent{\headingfont\refname}\par\vspace{5pt}%
}
\setlength{\bibhang}{0pt}
\renewcommand\@bibsetup[1]{%
  \setlength{\leftmargin}{0pt}%
  \setlength{\itemindent}{0pt}%
  \setlength{\labelwidth}{0pt}%
  \setlength{\labelsep}{0pt}%
  \setlength{\listparindent}{0pt}%
  \setlength{\itemsep}{\bibsep}%
  \setlength{\parsep}{\z@}%
}
\makeatother
\setlength{\emergencystretch}{3em}
\Urlmuskip=0mu plus 1mu\relax
\bibliographystyle{plainnat}
\bibliography{main}
\endgroup

\clearpage
\pdfbookmark[0]{Supplementary Material}{supplementary}
\section*{Supplementary Material}
\suppressfloats[t]
\appendix
\setcounter{figure}{0}
\setcounter{table}{0}
\renewcommand{\thetable}{S\arabic{table}}
\renewcommand{\thefigure}{S\arabic{figure}}
\raggedbottom

\begin{figure*}[t]
  \centering
  \includegraphics[width=0.833\textwidth]{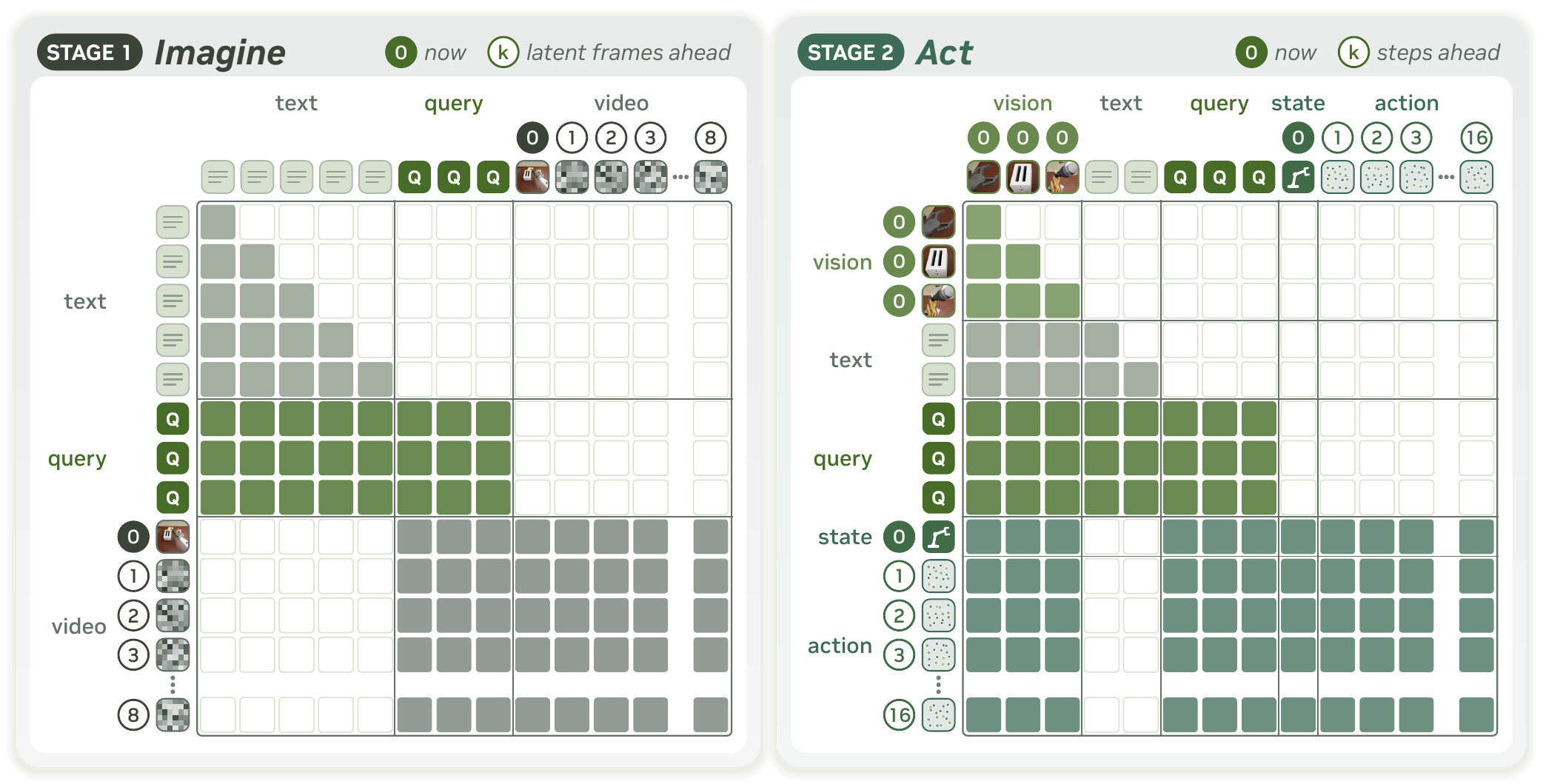}
  \caption{\textbf{Token-level attention masks}, the same in every layer. A filled cell means that the row token attends
    to the column token. Filled circles mark tokens observed at the current step, and outlined circles mark noised latent
    frames $k$ steps ahead (Stage~1) or the $k$-th action $\mathbf{a}_{t+k-1}$ of the chunk (Stage~2). Each vision or video token stands for all patch tokens of one
    frame, and a few tokens of each kind are drawn.}
  \label{fig:supp_mask}
\end{figure*}

\begin{figure*}[tp]
  \centering
  \begin{adjustbox}{max width=\textwidth}\begin{tikzpicture}[x=1in, y=1in, >=stealth,
      s2title/.style={anchor=north west, inner sep=0pt, text=clpnavy, font=\large\bfseries},
      s2sub/.style={anchor=north west, inner sep=0pt, text=s2gray, font=\small, align=left},
      s2item/.style={anchor=north west, inner sep=0pt, text=clpnavy, font=\normalsize\bfseries},
      s2count/.style={anchor=north west, inner sep=0pt, text=s2gray, font=\small},
      s2icon/.style={inner sep=0pt, text=clpblue, font=\large},
      s2lab/.style={anchor=north, inner sep=0pt, text=s2gray, font=\small},
      s2clip/.style={draw=clpblue, line width=0.6pt, fill=clplight!45},
      s2band/.style={fill=clpnavy, rounded corners=2pt, text=white, font=\large\bfseries, minimum width=6.875in, minimum height=0.27in, inner sep=0pt},
      s2box/.style={draw=clpblue, line width=0.6pt, rounded corners=2pt, fill=white, text=clpnavy, font=\normalsize\bfseries, minimum height=0.30in, inner sep=3pt},
      s2cap/.style={draw=clpblue!60, line width=0.6pt, rounded corners=2pt, fill=white, text=clpnavy, font=\small, text width=1.80in, align=left, inner sep=5pt},
      s2chip/.style={draw=clpblue!60, line width=0.6pt, rounded corners=2pt, fill=white, text=clpnavy, font=\small\bfseries, inner sep=3pt},
      s2arrow/.style={->, draw=clpnavy, line width=0.7pt},
      s2lgd/.style={draw=clpblue, line width=0.6pt}]
    \fill[s2panel, rounded corners=3pt] (0,0.000) rectangle (6.875,-1.020);
    \node[s2title] at (0.15,-0.100) {Sources};
    \node[s2sub] at (0.150,-0.420) {10 datasets $\cdot$ 50 sources\\any resolution and frame rate};
    \node[s2icon] at (2.170,-0.210) {\faGlobeAmericas};
    \node[s2item] at (2.320,-0.120) {Web videos};
    \node[s2count] at (2.320,-0.320) {6 sources};
    \node[s2sub] at (2.320,-0.500) {VidGen-1M,\\OpenVid-1M};
    \node[s2icon] at (3.440,-0.210) {\faHandPaper};
    \node[s2item] at (3.590,-0.120) {Egocentric videos};
    \node[s2count] at (3.590,-0.320) {3 sources};
    \node[s2sub] at (3.590,-0.500) {EgoVerse, RekaDaily};
    \node[s2icon] at (4.960,-0.210) {\faRobot};
    \node[s2item] at (5.110,-0.120) {Robot demonstrations};
    \node[s2count] at (5.110,-0.320) {41 sources};
    \node[s2sub] at (5.110,-0.500) {RoVid-X, Open X-Embodiment,\\LIBERO-90, BridgeData~V2,\\DROID, RoboCOIN};
    \node[s2band, fill=clpnavy] at (3.4375,-1.195) {\faAngleDoubleDown\quad Normalize\quad\faAngleDoubleDown};
    \fill[s2panel, rounded corners=3pt] (0,-1.370) rectangle (6.875,-2.470);
    \node[s2title] at (0.15,-1.470) {(a) Fixed-size clips};
    \node[s2sub] at (0.150,-1.790) {nearest of 5 canvases\\(width:height)};
    \draw[s2clip] (2.100,-2.170) rectangle (2.520,-1.750);
    \node[s2lab] at (2.310,-2.220) {1:1};
    \draw[s2clip] (2.670,-2.170) rectangle (3.195,-1.750);
    \node[s2lab] at (2.932,-2.220) {5:4};
    \draw[s2clip] (3.345,-2.170) rectangle (3.870,-1.855);
    \node[s2lab] at (3.607,-2.220) {5:3};
    \draw[s2clip] (4.020,-2.170) rectangle (4.440,-1.645);
    \node[s2lab] at (4.230,-2.220) {4:5};
    \draw[s2clip] (4.590,-2.170) rectangle (4.905,-1.645);
    \node[s2lab] at (4.747,-2.220) {3:5};
    \draw[s2clip, fill=white] (5.320,-1.940) rectangle (6.170,-1.500);
    \draw[s2clip, fill=white] (5.260,-1.985) rectangle (6.110,-1.545);
    \draw[s2clip, fill=white] (5.200,-2.030) rectangle (6.050,-1.590);
    \node[s2item, anchor=center] at (5.625,-1.810) {33 frames};
    \node[s2sub] at (5.150,-2.110) {bicubic $\cdot$ 16-px aligned\\frames and fps verified};
    \node[s2band, fill=clpblue] at (3.4375,-2.645) {\faAngleDoubleDown\quad Clean\quad\faAngleDoubleDown};
    \fill[s2panel, rounded corners=3pt] (0,-2.820) rectangle (6.875,-3.840);
    \node[s2title] at (0.15,-2.920) {(b) Filtered pool};
    \draw[s2clip, fill=white] (0.150,-3.240) rectangle (0.340,-3.430);
    \draw[s2clip, pattern=north east lines, pattern color=clpblue] (0.400,-3.240) rectangle (0.590,-3.430);
    \draw[s2clip, fill=white] (0.650,-3.240) rectangle (0.840,-3.430);
    \draw[s2clip, pattern=north east lines, pattern color=clpblue] (0.900,-3.240) rectangle (1.090,-3.430);
    \draw[s2clip, pattern=north east lines, pattern color=clpblue] (1.150,-3.240) rectangle (1.340,-3.430);
    \draw[s2clip, fill=white] (1.400,-3.240) rectangle (1.590,-3.430);
    \node[s2sub] at (0.150,-3.500) {black $\cdot$ frozen $\cdot$ flicker\\scene cut $\cdot$ duplicate};
    \node[s2icon] at (2.190,-3.180) {\faFilter};
    \node[s2item] at (2.390,-3.080) {Per-frame rules};
    \node[s2sub] at (2.390,-3.300) {no model $\cdot$ no captions};
    \node[s2icon] at (3.758,-3.180) {\faUserCheck};
    \node[s2item] at (3.958,-3.080) {Human approval};
    \node[s2sub] at (3.958,-3.300) {every removal pass};
    \node[s2icon] at (5.327,-3.180) {\faArchive};
    \node[s2item] at (5.527,-3.080) {Quarantine};
    \node[s2sub] at (5.527,-3.300) {rename only $\cdot$ restorable};
    \node[s2band, fill=clpego] at (3.4375,-4.015) {\faAngleDoubleDown\quad Recaption\quad\faAngleDoubleDown};
    \fill[s2panel, rounded corners=3pt] (0,-4.190) rectangle (6.875,-5.310);
    \node[s2title] at (0.15,-4.290) {(c) New captions};
    \node[s2sub] at (0.150,-4.610) {a vision-language model\\describes each window};
    \fill[clpnavy] (2.100,-4.430) rectangle (2.132,-4.570);
    \fill[s2light] (2.145,-4.430) rectangle (2.177,-4.570);
    \fill[clpnavy] (2.190,-4.430) rectangle (2.222,-4.570);
    \fill[s2light] (2.235,-4.430) rectangle (2.267,-4.570);
    \fill[clpnavy] (2.280,-4.430) rectangle (2.312,-4.570);
    \fill[s2light] (2.325,-4.430) rectangle (2.357,-4.570);
    \fill[clpnavy] (2.370,-4.430) rectangle (2.402,-4.570);
    \fill[s2light] (2.415,-4.430) rectangle (2.447,-4.570);
    \fill[s2light] (2.460,-4.430) rectangle (2.492,-4.570);
    \fill[clpnavy] (2.505,-4.430) rectangle (2.537,-4.570);
    \fill[s2light] (2.550,-4.430) rectangle (2.582,-4.570);
    \fill[clpnavy] (2.595,-4.430) rectangle (2.627,-4.570);
    \fill[s2light] (2.640,-4.430) rectangle (2.672,-4.570);
    \fill[clpnavy] (2.685,-4.430) rectangle (2.717,-4.570);
    \fill[s2light] (2.730,-4.430) rectangle (2.762,-4.570);
    \fill[clpnavy] (2.775,-4.430) rectangle (2.807,-4.570);
    \fill[s2light] (2.820,-4.430) rectangle (2.852,-4.570);
    \fill[clpnavy] (2.865,-4.430) rectangle (2.897,-4.570);
    \fill[s2light] (2.910,-4.430) rectangle (2.942,-4.570);
    \fill[clpnavy] (2.955,-4.430) rectangle (2.987,-4.570);
    \fill[s2light] (3.000,-4.430) rectangle (3.032,-4.570);
    \fill[clpnavy] (3.045,-4.430) rectangle (3.077,-4.570);
    \fill[s2light] (3.090,-4.430) rectangle (3.122,-4.570);
    \fill[clpnavy] (3.135,-4.430) rectangle (3.167,-4.570);
    \fill[s2light] (3.180,-4.430) rectangle (3.212,-4.570);
    \fill[s2light] (3.225,-4.430) rectangle (3.257,-4.570);
    \fill[clpnavy] (3.270,-4.430) rectangle (3.302,-4.570);
    \fill[s2light] (3.315,-4.430) rectangle (3.347,-4.570);
    \fill[clpnavy] (3.360,-4.430) rectangle (3.392,-4.570);
    \fill[s2light] (3.405,-4.430) rectangle (3.437,-4.570);
    \fill[clpnavy] (3.450,-4.430) rectangle (3.482,-4.570);
    \fill[s2light] (3.495,-4.430) rectangle (3.527,-4.570);
    \fill[clpnavy] (3.540,-4.430) rectangle (3.572,-4.570);
    \node[s2sub, anchor=north] at (2.836,-4.610) {16 of 33 frames};
    \node[s2box, minimum width=0.85in] (vlm) at (4.232,-4.500) {\faBrain\enspace VLM};
    \draw[s2arrow] (3.632,-4.500) -- (vlm.west);
    \node[s2cap, anchor=west] (cap) at (4.822,-4.500) {\textbf{Task:} Pick up the trash.\\\textbf{Current action:} The robot lifts a crumpled paper cup.};
    \draw[s2arrow] (vlm.east) -- (cap.west);
    \node[s2sub, anchor=west] (pl) at (2.100,-5.030) {Prompts:};
    \node[s2chip, anchor=west] (c1) at ([xshift=0.07in]pl.east) {\faRobot\,Robot};
    \node[s2chip, anchor=west] (c2) at ([xshift=0.07in]c1.east) {\faHandPaper\,Egocentric};
    \node[s2chip, anchor=west] (c3) at ([xshift=0.07in]c2.east) {\faGlobeAmericas\,Web};
    \node[s2sub] at (4.822,-4.910) {rewritten in place $\cdot$ backup\\byte-exact rollback};
    \node[s2band, fill=clprobot] at (3.4375,-5.485) {\faAngleDoubleDown\quad Validate\quad\faAngleDoubleDown};
    \fill[s2panel, rounded corners=3pt] (0,-5.660) rectangle (6.875,-6.640);
    \node[s2title] at (0.15,-5.760) {(d) Ready pool};
    \node[s2sub] at (0.150,-6.080) {re-verified before\\the next training run};
    \node[s2icon] at (2.190,-5.910) {\faRedo};
    \node[s2item] at (2.390,-5.820) {Re-decode all clips\enspace{\mdseries\small\color{s2gray}frames $\cdot$ fps $\cdot$ size}};
    \node[s2icon] at (2.190,-6.160) {\faDatabase};
    \node[s2item] at (2.390,-6.070) {Re-encode cache\enspace{\mdseries\small\color{s2gray}bit-identical check}};
    \node[s2icon] at (2.190,-6.410) {\faRocket};
    \node[s2item] at (2.390,-6.320) {Fresh run\_id\enspace{\mdseries\small\color{s2gray}new data fingerprint}};
    \node[cylinder, shape border rotate=90, aspect=0.22, fill=clpnavy, draw=clpnavy, minimum width=1.25in, minimum height=0.70in, text=white, align=center, font=\normalsize\bfseries, inner sep=1pt] at (5.905,-6.160) {Clip pool\\[-1pt]{\small\mdseries 2.84M clips}};
    \draw[s2lgd, fill=clpnavy] (0.150,-6.740) rectangle (0.410,-6.880);
    \node[s2sub, anchor=west] at (0.480,-6.810) {processing stage};
    \draw[s2lgd, fill=s2panel, draw=clpblue!25] (1.950,-6.740) rectangle (2.210,-6.880);
    \node[s2sub, anchor=west] at (2.280,-6.810) {data artifact};
    \draw[s2lgd, fill=white] (3.550,-6.740) rectangle (3.810,-6.880);
    \node[s2sub, anchor=west] at (3.880,-6.810) {kept clip};
    \draw[s2lgd, pattern=north east lines, pattern color=clpblue] (4.950,-6.740) rectangle (5.210,-6.880);
    \node[s2sub, anchor=west] at (5.280,-6.810) {dropped $\rightarrow$ quarantine};
  \end{tikzpicture}\end{adjustbox}
  \caption{\textbf{Stage-1 data ingest pipeline.} Videos from the 50 sources of the 10 web, egocentric, and robot datasets of Fig.~3 of the main paper (\cref{tab:supp_groups}) are (a) cut into 33-frame clips on the nearest of five canvases, (b) filtered by deterministic per-frame rules, with every removal pass approved by a person and every removal reversible, (c) recaptioned by a vision-language model from 16 sampled frames, and (d) re-verified with rebuilt latent caches before the next run.}
  \label{fig:supp_pipeline}
\end{figure*}
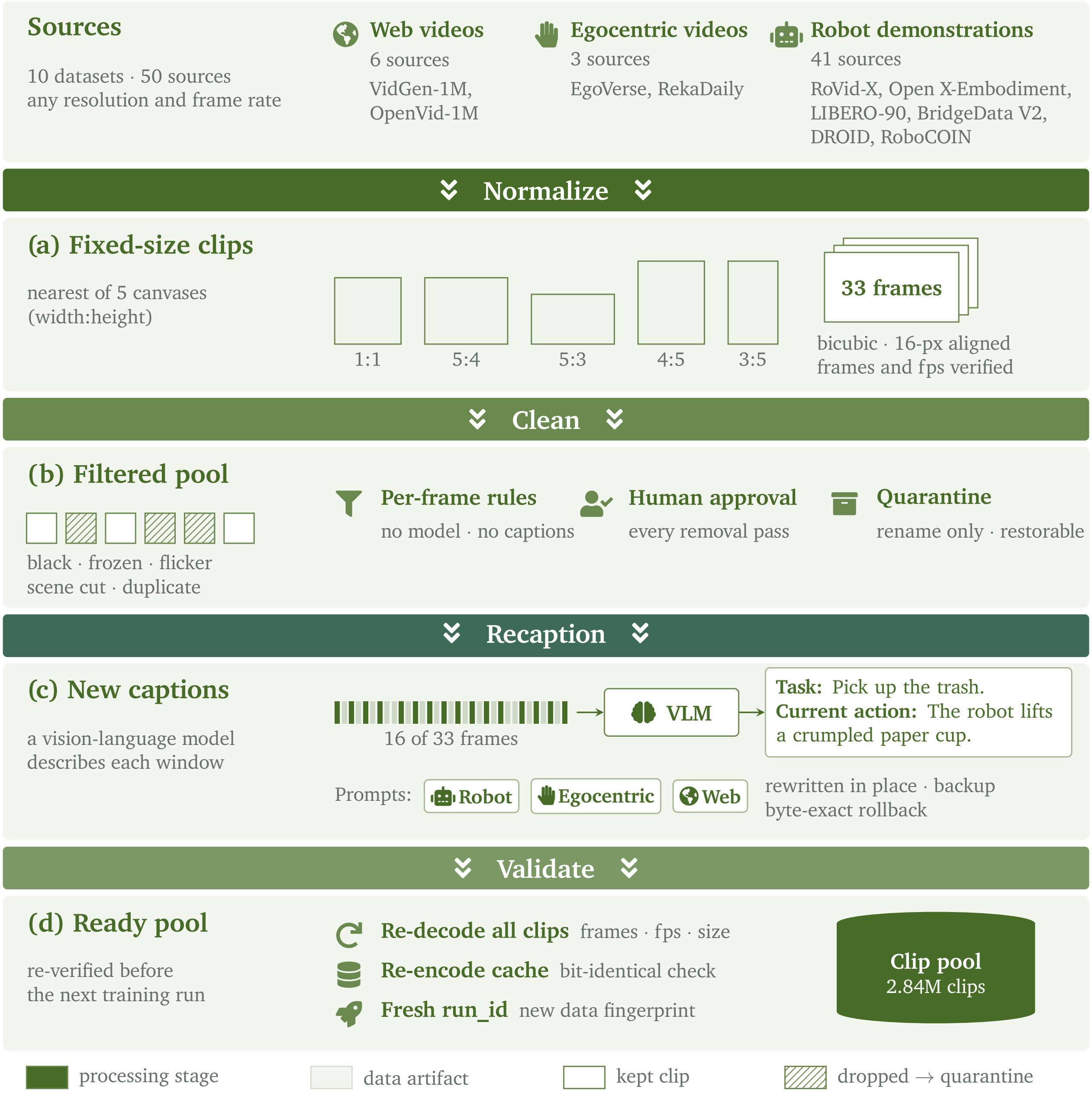

\section{Model Details}
\label{sec:supp_model}

\subsection{Attention Masks}
\label{sec:supp_mask}

\Cref{fig:supp_mask} draws the attention masks of both stages token by token, and \cref{tab:supp_attention} lists, for each token group, the tokens whose keys and values it reads in every layer.
Two properties follow.
First, the prompt never attends to the queries, so with a frozen reasoner the prompt prefix is computed once without gradients, exactly, and in Stage~1 only the query tokens are back-propagated through the reasoner.
Second, the camera views precede the instruction under a causal mask in Stage~2, so the visual states $V_l$ are independent of the instruction, and the expert, which reads only $V_l$ and $Q_l$, receives the instruction only through the queries.

\begin{table}[b]
  \caption{\textbf{Attention rules}, identical in every layer. Each entry lists the tokens whose keys and values the row's tokens read.}
  \label{tab:supp_attention}
  \centering
  \small
  \setlength{\tabcolsep}{4pt}
  \begin{tabular}{@{}lll@{}}
    \toprule
    Tokens & Stage~1 (Imagine) & Stage~2 (Act) \\
    \midrule
    Prompt & prompt up to itself & prompt up to itself \\
    Queries & prompt, queries & prompt, queries \\
    Generator & queries, generator & \emph{dropped} \\
    Action expert & \emph{absent} & expert; $V_l$, $Q_l$ (cross-attn.) \\
    \bottomrule
  \end{tabular}
  \vspace{2pt}

  \footnotesize The prompt is the caption with clip metadata (\cref{sec:supp_train_s1}) in Stage~1 and the camera views followed by the instruction in Stage~2.
\end{table}

\subsection{Action Expert}
\label{sec:supp_expert}

\Cref{tab:supp_expert} summarizes the architecture.
The state token carries the normalized robot state concatenated with its validity mask, so missing state dimensions are explicit.
Each layer applies self-attention over the expert's 17 tokens, cross-attention to $C_l=[V_l;Q_l]$ with the expert's own $4096{\to}1024$ key and value projections and RMSNorm~\citep{zhang2019rmsnorm} on the context, and a SwiGLU MLP~\citep{shazeer2020glu}, each modulated by AdaLN-Zero~\citep{peebles2023scalable} on the noise level.
The output head predicts the velocity of the 16-step chunk, and the loss covers only the valid action dimensions.

\begin{table}[t]
  \caption{\textbf{Action expert} architecture.}
  \label{tab:supp_expert}
  \centering
  \small
  \begin{adjustbox}{max width=\textwidth}%
  \begin{tabular}{@{}ll@{}}
    \toprule
    Layers & 36, aligned with the reasoner's layers \\
    Hidden size, heads & 1024, 16 \\
    MLP & SwiGLU, ratio 4 \\
    Tokens & 1 state token, 16 action tokens \\
    Context of layer $l$ & $[V_l;Q_l]$, by cross-attention \\
    Noise-level conditioning & AdaLN-Zero \\
    Precision & fp32 \\
    Parameters & about 1.3B \\
    \bottomrule
  \end{tabular}\end{adjustbox}
\end{table}

\subsection{Parameters}
\label{sec:supp_params}

The deployed policy has 9.48B parameters in total, which we round to 9B.
The reasoner follows the Qwen3-VL-8B architecture~\citep{bai2025qwen3} and contributes its vision encoder (0.58B), transformer layers (6.95B), and token embeddings (0.62B), while the queries add 1.05M parameters and the expert adds 1.33B.
The reasoner of every variant of \method starts from the reasoner of the official base checkpoint of Cosmos3-Nano~\citep{agarwal2026cosmos}, except in the Edge-based policy of \cref{sec:supp_edge}. This reasoner inherits the Qwen3-VL-8B architecture, but we do not assume that its weights equal the released Qwen3-VL-8B checkpoint. Stage~1 keeps these weights frozen, and Stage~2 fine-tunes them unless the reasoner is frozen (row~11 of Table~4 of the main paper). {Only the stock-backbone control of \cref{sec:supp_tuned_controls} starts its reasoner from the released Qwen3-VL-8B weights instead of the Cosmos3-Nano checkpoint.}

Stage~2 uses neither the generator of Cosmos3-Nano (about 7B parameters) nor the language-model head of the reasoner (0.62B), so the deployed policy omits both modules, about 7.6B parameters in total.

\subsection{Inference}
\label{sec:supp_inference}

At each policy call, the vision encoder and the reasoner run once, and the expert integrates the flow from $\tau{=}1$ to $\tau{=}0$ with 10 Euler steps (time shift 1) for post-trained models and 30 steps (shift 3) for the midtrained model.
On LIBERO and SimplerEnv, the client executes the first 12 of the 16 predicted actions before replanning, without action ensembling.

\section{Stage-1 Video Data}
\label{sec:supp_video}

\Cref{fig:supp_pipeline} outlines how the Stage-1 clips are built: the source videos are normalized to fixed-size clips (\cref{sec:supp_resolution}), cleaned (\cref{sec:supp_cleaning}), recaptioned (\cref{sec:supp_captioning}), and re-verified before the next training run.

\subsection{Composition}
\label{sec:supp_composition}

\Cref{tab:supp_groups} summarizes the Stage-1 clips by dataset, and \cref{tab:supp_sources} lists all 50 sources.
A source binds one canvas and one content resolution, so a dataset whose videos have several aspect ratios is split into several sources, and the two largest datasets are split into same-geometry blocks (190,118 clips each for VidGen-1M, at most 144,935 for RoVid-X).

Weights are per-sample draw probabilities that sum to one, with a total set per dataset.
VidGen-1M, RekaDaily, RoVid-X, and RoboCOIN split their total across sources in proportion to clip counts, Open X-Embodiment in proportion to its clip counts before cleaning (BC-Z is down-weighted), and BridgeData~V2 and DROID split their joint weight equally.
Cleaning (\cref{sec:supp_cleaning}) removed about half of the \texttt{oxe\_mvp} clips, so this source has about twice the weight per clip of most other Open X-Embodiment sources.

LIBERO contributes only LIBERO-90, so no clip of the four evaluated LIBERO suites is used in Stage~1.
The 2,841,458 clips contain 93.8M frames and last about 3,000 hours.
The weights give web videos and robot plus egocentric videos about half of the samples each (0.44 and 0.56), a mix that the Cosmos3 technical report finds effective~\citep{agarwal2026cosmos}.
In 24M training samples, a RoVid-X clip is drawn about 3.4 times on average.

\begin{table}[t]
  \caption{\textbf{Stage-1 data by dataset.} Src.: number of sources; weight: sampling probability; captioner: the recaptioning model.}
  \label{tab:supp_groups}
  \centering
  \footnotesize
  \setlength{\tabcolsep}{2.5pt}
  \begin{tabular}{@{}llrrrl@{}}
    \toprule
    Dataset & Domain & Src. & Clips & Weight & Captioner \\
    \midrule
    VidGen-1M & web & 5 & 950,590 & 0.200 & Qwen3.8-Flash-Next \\
    OpenVid-1M & web & 1 & 141,811 & 0.240 & GPT-5.6 Sol \\
    EgoVerse & ego. & 1 & 14,459 & 0.041 & GPT-6 Astra \\
    RekaDaily & ego. & 2 & 147,087 & 0.060 & GPT-6 Astra \\
    RoVid-X & robot & 10 & 1,401,569 & 0.200 & GPT-6.1 Sol \\
    Open X-Emb. & robot & 26 & 120,392 & 0.112 & GPT-6 Astra \\
    RoboCOIN & robot & 2 & 45,109 & 0.054 & GPT-6 Astra \\
    LIBERO-90 & robot & 1 & 17,207 & 0.056 & GPT-6 Astra \\
    Bridge, DROID & robot & 2 & 3,234 & 0.037 & GPT-6 Astra \\
    \midrule
    Total & & 50 & 2,841,458 & 1.000 & \\
    \bottomrule
  \end{tabular}
\end{table}

\begin{figure*}[p]
  \centering
  \begin{promptpanel}[colback=clpfrost!22]{clprobot}{\faRobot}{Robot}
    Describe what the robot arm does during this image sequence, which shows one short window from an episode. The frames are in chronological order.\par
    If multiple camera views are shown, use only the main fixed third-person view. For LIBERO, this is the LEFT panel; ignore the RIGHT wrist-camera panel. If only one view is provided, use it.\par
    Compare the beginning, middle, and end. Write one concise sentence describing the visible motion and any interaction with an object. Name the object by its visible type and color when identifiable.\par
    Describe only what happens within this window:
    \begin{promptlist}
    \item If the robot already holds an object, describe how it moves that object.
    \item Say it grasps, lifts, places, or releases an object only when that action is visible.
    \item Do not infer the episode goal or what happens before or after the window.
    \end{promptlist}
    Begin with ``The robot\ldots'' and use present tense. If the robot does not move, write ``The robot remains stationary.'' If the action cannot be determined, write ``The robot's action is unclear.''\par
    Return only the caption.
  \end{promptpanel}
  \par\vspace{1.8mm}
  \begin{promptpanel}{clpego}{\faHandPaper}{Egocentric}
    Describe what the person's hands do during this image sequence, which shows one short window from an egocentric recording. The frames are in chronological order.\par
    The camera is worn on the person's head and moves with them; describe the motion of the hands and objects relative to the scene, not the camera motion.\par
    Compare the beginning, middle, and end. Write one concise sentence describing the visible hand motion and any interaction with an object. Name the object by its visible type and color when identifiable.\par
    Describe only what happens within this window:
    \begin{promptlist}
    \item If a hand already holds an object, describe how it moves that object.
    \item Say the hands grasp, lift, place, or release an object only when that action is visible.
    \item Do not infer the task goal or what happens before or after the window.
    \end{promptlist}
    Begin with ``The hands\ldots'' (or ``The left hand\ldots'' / ``The right hand\ldots'' when only one hand acts) and use present tense. If the hands do not move, write ``The hands remain stationary.'' If the action cannot be determined, write ``The hands' action is unclear.''\par
    Return only the caption.
  \end{promptpanel}
  \par\vspace{1.8mm}
  \begin{promptpanel}{clpweb}{\faGlobeAmericas}{General}
    Describe what happens during this image sequence, which shows one short window from a video. The frames are in chronological order.\par
    Compare the beginning, middle, and end. Write one concise sentence describing the main subject and its visible motion, including any interaction with an object. If the camera itself moves (pans, tilts, zooms, travels), say so briefly; if the camera is fixed, do not mention it. Name subjects and objects by their visible type and color when identifiable.\par
    Describe only what happens within this window:
    \begin{promptlist}
    \item Describe motion and changes that are visible across the frames, not the appearance of a still image.
    \item If people are talking, describe their visible gestures and movements, not what they say or what the video is about.
    \item Do not describe mood or atmosphere, and do not add on-screen text unless it changes or moves.
    \item Do not infer what happens before or after the window.
    \end{promptlist}
    Begin with the main subject (for example ``A man\ldots'', ``The water\ldots'', ``The camera\ldots'') and use present tense. If nothing moves, write ``The scene is static.'' If the action cannot be determined, write ``The action is unclear.''\par
    Return only the caption.
  \end{promptpanel}
  \par\vspace{1.5mm}
  \caption{\textbf{Captioning prompts}, sent verbatim as the only text of each request, followed by 16 frames of the window.}
  \label{fig:supp_prompts}
\end{figure*}

\begin{figure*}[p]
  \centering
  \begin{minipage}[t]{0.493\textwidth}
  \begin{chatwindow}[colback=clpfrost!20, equal height group=capcmp1]{clprobot}{\faRobot}{Robot \textperiodcentered{} UCSD Pick-and-Place (Open X-Embodiment)}
    \chatrequest{clprobot}{0.66\linewidth}{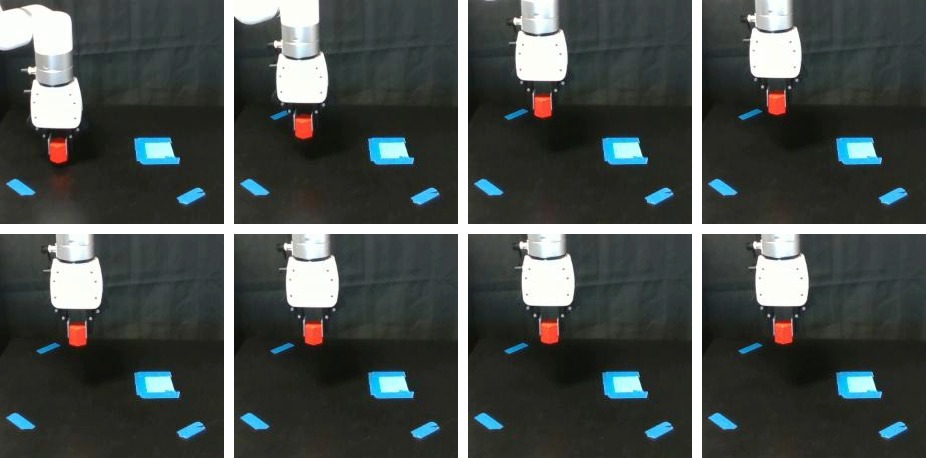}
    \begin{chatreply}[chatused=clprobot]{openai}{GPT-6 Astra\chatusedmark{clprobot}}
      The robot raises the red block held in its gripper upward and slightly to the right, then holds it steady above the table.
    \end{chatreply}
    \begin{chatreply}{openai}{GPT-5.6 Sol}
      The robot raises its gripper slightly and moves it to the right \caperr{without interacting with any object}.
    \end{chatreply}
    \begin{chatreply}{qwen}{Qwen3.8-Flash-Next}
      The robot lifts the red block from the table surface and moves it \caperr{to the left}, hovering above a blue strip.
    \end{chatreply}
    \begin{chatreply}{cosmos}{Cosmos3-Super}
      \caperr{The robot remains stationary.}
    \end{chatreply}
  \end{chatwindow}
  \end{minipage}\hfill
  \begin{minipage}[t]{0.493\textwidth}
  \begin{chatwindow}[colback=clpfrost!20, equal height group=capcmp1]{clprobot}{\faRobot}{Robot \textperiodcentered{} RoVid-X (Galaxea)}
    \chatrequest{clprobot}{0.86\linewidth}{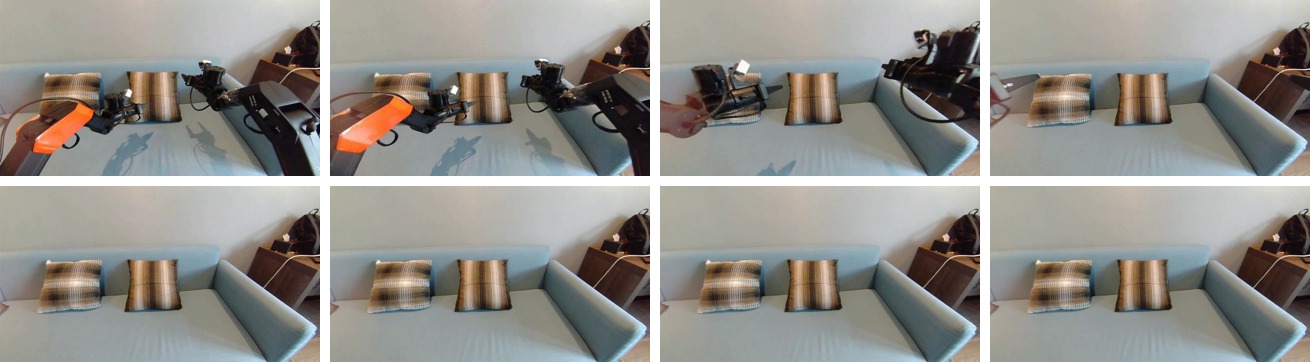}
    \begin{chatreply}{openai}{GPT-6 Astra}
      The robot retracts both empty grippers outward and upward until they leave the frame, without touching the couch or pillows.
    \end{chatreply}
    \begin{chatreply}[chatused=clprobot]{openai}{GPT-6.1 Sol\chatusedmark{clprobot}}
      The robot retracts both empty grippers outward and out of view without touching the cushions on the blue sofa.
    \end{chatreply}
    \begin{chatreply}{qwen}{Qwen3.6-35B-A3B}
      The robot \caperr{moves the plaid pillow from the right side of the couch to the left side, placing it next to the other pillow}.
    \end{chatreply}
  \end{chatwindow}
  \end{minipage}
  \par\vspace{1mm}
  \begin{minipage}[t]{0.493\textwidth}
  \begin{chatwindow}[equal height group=capcmp2]{clpego}{\faHandPaper}{Egocentric \textperiodcentered{} EgoVerse}
    \chatrequest{clpego}{0.86\linewidth}{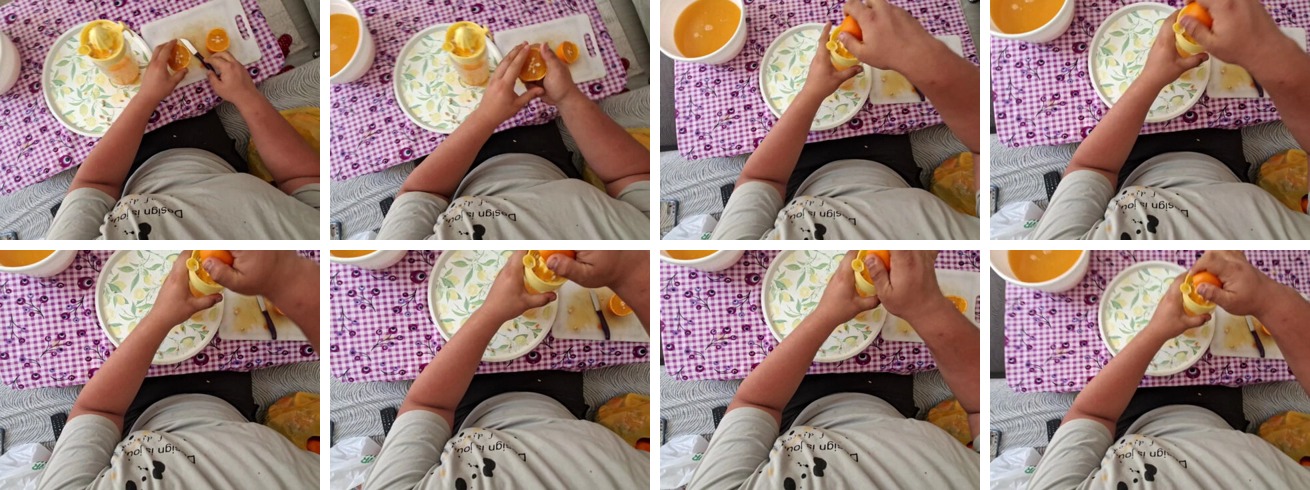}
    \begin{chatreply}[chatused=clpego]{openai}{GPT-6 Astra\chatusedmark{clpego}}
      The hands pass an orange half from left to right, then the right hand presses and twists it against a yellow juicer while the left hand steadies the juicer.
    \end{chatreply}
    \begin{chatreply}{openai}{GPT-5.6 Sol}
      The hands lift an orange half from the cutting board and squeeze it over a yellow citrus juicer held above a patterned plate.
    \end{chatreply}
    \begin{chatreply}{qwen}{Qwen3.8-Flash-Next}
      The hands grasp a halved orange and press it firmly onto the yellow reamer, rotating and squeezing the fruit to extract juice.
    \end{chatreply}
  \end{chatwindow}
  \end{minipage}\hfill
  \begin{minipage}[t]{0.493\textwidth}
  \begin{chatwindow}[equal height group=capcmp2]{clpweb}{\faGlobeAmericas}{General \textperiodcentered{} OpenVid-1M (Pexels)}
    \chatrequest{clpweb}{0.66\linewidth}{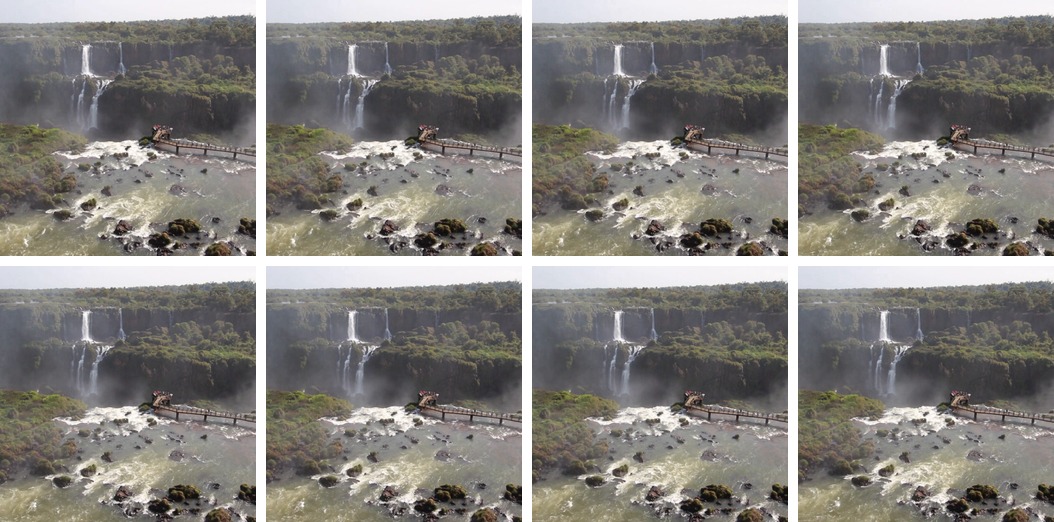}
    \begin{chatreply}{openai}{GPT-6 Astra}
      \caperr{The scene is static.}
    \end{chatreply}
    \begin{chatreply}[chatused=clpweb]{openai}{GPT-5.6 Sol\chatusedmark{clpweb}}
      Water cascades down the cliffs and rushes around dark rocks beneath a footbridge as mist drifts across the falls.
    \end{chatreply}
    \begin{chatreply}{qwen}{Qwen3.8-Flash-Next}
      The water flows continuously down the white waterfall and churns in the greenish-brown river below, while a group of people stands stationary on a wooden bridge.
    \end{chatreply}
  \end{chatwindow}
  \end{minipage}
  \par\vspace{0.5mm}
  \caption{\textbf{Captioner comparison.} Each window shows one request, with eight of its 16 frames, and the verbatim reply of each candidate captioner next to its logo. \faCheckCircle~marks the captioner used for the dataset (\cref{tab:supp_groups}), and \caperr{red} marks content that the frames contradict.}
  \label{fig:supp_captions}
\end{figure*}

\begin{table*}[t]
  \caption{\textbf{Stage-1 sources} (\texttt{robovidx}: RoVid-X). Canvas and content are height$\times$width; the trainer reflect-pads the content to the canvas. Weights are rounded. $\times k$ marks $k$ same-geometry sources of (nearly) equal size; for these rows, clips and weight are totals over the $k$ sources. Six further Open X-Embodiment sources (\texttt{kaist} 443, \texttt{asu} 392, \texttt{pr2tab} 390, \texttt{stretch} 388, \texttt{lsmo} 200, and \texttt{edan} 111 clips) each have weights below .0005.}
  \label{tab:supp_sources}
  \centering
  \footnotesize
  \setlength{\tabcolsep}{3.2pt}
  \begin{tabular}{@{}lrccr r@{}}
    \toprule
    Source & Clips & Canvas & Content & FPS & Weight \\
    \midrule
    \texttt{openvid} & 141,811 & 256$\times$256 & 256$\times$256 & 24 & .2402 \\
    \texttt{vidgen1m} ($\times$5) & 950,590 & 192$\times$320 & 176$\times$320 & 5--60 & .2000 \\
    \texttt{egoverse} & 14,459 & 256$\times$320 & 240$\times$320 & 9--10 & .0413 \\
    \texttt{rekadaily\_176x320} & 83,741 & 192$\times$320 & 176$\times$320 & 8--12 & .0342 \\
    \texttt{rekadaily\_240x320} & 63,346 & 256$\times$320 & 240$\times$320 & 10--12 & .0258 \\
    \texttt{robovidx\_224x320} ($\times$7) & 1,014,544 & 256$\times$320 & 224$\times$320 & 10 & .1448 \\
    \texttt{robovidx\_176x320} ($\times$2) & 282,003 & 192$\times$320 & 176$\times$320 & 10 & .0402 \\
    \texttt{robovidx\_192x304} & 105,022 & 192$\times$320 & 192$\times$304 & 10 & .0150 \\
    \texttt{robocoin\_240x320} & 27,035 & 256$\times$320 & 240$\times$320 & 5 & .0324 \\
    \texttt{robocoin\_176x320} & 18,074 & 192$\times$320 & 176$\times$320 & 5 & .0216 \\
    \texttt{libero\_90} & 17,207 & 192$\times$320 & 160$\times$320 & 20 & .0558 \\
    \texttt{bridge} & 2,258 & 256$\times$320 & 240$\times$320 & 5 & .0186 \\
    \texttt{droid} & 976 & 192$\times$320 & 176$\times$320 & 5 & .0186 \\
    \texttt{oxe\_bcz} & 43,177 & 256$\times$320 & 160$\times$208 & 5 & .0327 \\
    \texttt{oxe\_furniture} & 30,063 & 256$\times$256 & 224$\times$224 & 5 & .0302 \\
    \texttt{oxe\_playfusion} & 7,148 & 256$\times$256 & 144$\times$144 & 5 & .0072 \\
    \bottomrule
  \end{tabular}
  \hfill
  \begin{tabular}{@{}lrccr r@{}}
    \toprule
    Source & Clips & Canvas & Content & FPS & Weight \\
    \midrule
    \texttt{oxe\_rt1} & 7,082 & 256$\times$320 & 256$\times$320 & 3 & .0071 \\
    \texttt{oxe\_hydra} & 5,411 & 256$\times$320 & 240$\times$320 & 5 & .0054 \\
    \texttt{oxe\_maniskill} & 2,954 & 256$\times$256 & 256$\times$256 & 20 & .0031 \\
    \texttt{oxe\_robocook} & 2,833 & 256$\times$256 & 256$\times$256 & 5 & .0028 \\
    \texttt{oxe\_ucsdpp} & 2,694 & 256$\times$256 & 224$\times$224 & 3 & .0027 \\
    \texttt{oxe\_mutex} & 2,490 & 256$\times$256 & 144$\times$144 & 5 & .0025 \\
    \texttt{oxe\_taco} & 2,176 & 256$\times$320 & 144$\times$192 & 15 & .0022 \\
    \texttt{oxe\_roboturk} & 2,054 & 256$\times$320 & 240$\times$320 & 5 & .0021 \\
    \texttt{oxe\_viola} & 2,091 & 256$\times$256 & 224$\times$224 & 20 & .0021 \\
    \texttt{oxe\_rpt} & 1,649 & 256$\times$320 & 240$\times$320 & 5 & .0019 \\
    \texttt{oxe\_mvp} & 665 & 256$\times$320 & 240$\times$320 & 5 & .0014 \\
    \texttt{oxe\_food} & 1,257 & 256$\times$320 & 240$\times$320 & 5 & .0013 \\
    \texttt{oxe\_robovqa} & 1,082 & 256$\times$320 & 256$\times$320 & 8--60 & .0011 \\
    \texttt{oxe\_ur5} & 1,038 & 256$\times$320 & 240$\times$320 & 5 & .0010 \\
    \texttt{oxe\_iamlab} & 1,016 & 192$\times$320 & 176$\times$320 & 5 & .0010 \\
    \texttt{oxe\_fanuc} & 907 & 256$\times$256 & 224$\times$224 & 5 & .0009 \\
    \texttt{oxe\_jaco} & 681 & 256$\times$256 & 224$\times$224 & 5 & .0007 \\
    \bottomrule
  \end{tabular}
\end{table*}

\paragraph{Per-dataset processing.}
VidGen-1M~\citep{vidgen1m2024} contributes one 33-frame window per video, the one with the most motion, at the native frame rate and from 16:9 videos only.
OpenVid-1M~\citep{openvid2025} contributes consecutive windows of its stock-footage families (Pixabay, Pexels, and Mixkit) and of its CelebV face videos at 24\,fps.
RekaDaily~\citep{rekadaily2026} contributes windows from the 33,276 first-person phone recordings of 980 randomly sampled shards, keeping only recordings with at least 1080 lines; windows are taken at about 10\,fps, up to 16 per long recording and up to 2 per 10--30\,s capture.
EgoVerse~\citep{egoverse2026} episodes are balanced across contributing organizations and kept only when their annotations describe the recorded activity.

RoVid-X~\citep{rovidx2026} videos are windowed at 10\,fps, with up to three windows per video.
For budget reasons, we caption the first window of every AgiBot World~\citep{agibotworld2025} video and all windows of every RoboMIND~\citep{robomind2025}, Galaxea~\citep{galaxea2025}, ActionNet~\citep{actionnet}, and RDT~\citep{liu2025rdt} video; AgiBot World first windows make up 848,581 of the 1,401,569 RoVid-X clips.
We exclude the BridgeData~V2, DROID, and RoboCOIN parts of RoVid-X, which duplicate sources already in the Stage-1 data.
RoboCOIN~\citep{robocoin2025} contributes up to 30 episodes from each of 741 subsets, and DROID is windowed with a temporal stride of 3 (5\,fps).
LIBERO clips show the third-person and wrist views side by side.

\subsection{Resolution Normalization}
\label{sec:supp_resolution}

Each clip is written at a content resolution that fits one of the generator's 256-tier canvases (\cref{tab:supp_canvas}), and the trainer reflect-pads it to the canvas when loading.
For a new source, we pick the canvas whose aspect ratio is closest to the native one, scale the frames to fit the canvas on the tighter axis while preserving their aspect ratio, round each side to a multiple of 16, and resize with an antialiased bicubic filter.
For example, $480{\times}640$ videos (4:3) land on the $256{\times}320$ canvas with $240{\times}320$ content, and $720{\times}1280$ videos (16:9) on the $192{\times}320$ canvas with $176{\times}320$ content.

LIBERO, BridgeData~V2, and DROID clips are stored at their native resolution and resized to their content resolution when loaded.
Some Open X-Embodiment sources with small native frames keep a smaller content resolution, as listed in \cref{tab:supp_sources}.
Every written clip is verified by a full decode: 33 frames, the recorded frame rate, and the recorded resolution.

\begin{table}[t]
  \caption{\textbf{Canvases} (height$\times$width) of the generator's 256 tier and their aspect ratios (width/height). The Stage-1 clips use the first three, which are square or landscape.}
  \label{tab:supp_canvas}
  \centering
  \footnotesize
  \setlength{\tabcolsep}{4pt}
  \begin{tabular}{@{}lccccc@{}}
    \toprule
    Canvas & 256$\times$256 & 256$\times$320 & 192$\times$320 & 320$\times$256 & 320$\times$192 \\
    Aspect & 1.00 & 1.25 & 1.67 & 0.80 & 0.60 \\
    \bottomrule
  \end{tabular}
\end{table}

\subsection{Cleaning}
\label{sec:supp_cleaning}

The cleaning pipeline uses no learned model and no caption matching.
It fully decodes every clip, computes per-frame statistics on all 33 frames (luma on a $64{\times}64$ area-downsampled grayscale image in $[0,1]$, a difference hash, RGB histograms, and the variance of the Laplacian), and applies the rules of \cref{tab:supp_cleaning}.

Rules marked ``flag'' send a clip to a review pack in the default preset and remove it in the strict preset, which we use where data are abundant: on the OpenVid-1M and EgoVerse sources, on the windows added to OpenVid-1M in a second pass, and on the VidGen-1M, RoVid-X, and RekaDaily windows before they were added to the Stage-1 data.
The Open X-Embodiment, LIBERO, BridgeData~V2, and DROID sources received the default preset followed by a pruning of flagged clips, and RoboCOIN only the structural checks.
Every removal moves the clip to a quarantine directory instead of deleting it.

The thresholds are calibrated on the Stage-1 clips: live 5-fps robot frame pairs differ by at least 0.0018 in mean absolute luma, egocentric camera motion reaches a pixel difference of 0.152, a hash distance of 20, and a histogram change of 0.18, the largest legitimate luma jump is 0.036, and truly static clips have zero whole-clip drift, while slow 24-fps nature scenes drift by 0.002 to 0.011.
The strict pass removed 37,727 of 994,367 VidGen-1M windows (3.8\%), 192,641 of 3,116,906 RoVid-X windows (6.2\%), 798 of 147,885 RekaDaily windows (0.5\%), and 69,692 of the 202,656 windows of the second OpenVid-1M pass (34\%, mostly low-motion stock footage).

\begin{table*}[t]
  \caption{\textbf{Cleaning rules.} Per-frame statistics are computed on all 33 frames. Motion is the mean absolute difference of adjacent grayscale frames on a 0--255 scale; a near-identical pair has a mean absolute luma difference below 0.001 and a hash distance of at most 1. Flagged clips go to a review pack in the default preset and are removed in the strict preset.}
  \label{tab:supp_cleaning}
  \centering
  \footnotesize
  \begin{adjustbox}{max width=\textwidth}%
  \begin{tabular}{@{}>{\raggedright\arraybackslash}p{2.5cm}>{\raggedright\arraybackslash}p{6.3cm}>{\raggedright\arraybackslash}p{4.4cm}>{\raggedright\arraybackslash}p{2.8cm}@{}}
    \toprule
    Rule & Default preset & Strict preset & Decision \\
    \midrule
    Mostly black / white & frame mean $<0.02$ ($>0.98$), std $<0.02$, on $\ge$80\% of frames & $0.03$ ($0.97$), std $<0.03$, on $\ge$60\% & remove \\
    Almost frozen & $\ge$95\% near-identical pairs and whole-clip drift $<0.0015$ & $\ge$85\% pairs with difference $<0.0015$ and hash distance $\le 2$; drift $<0.003$ & remove \\
    Low motion & $\ge$50\% near-identical pairs or motion $<0.30$ & $\ge$35\% or $<0.50$ & flag \\
    Severe flicker & $\ge$2 adjacent mean-luma jumps $\ge 0.45$ & jumps $\ge 0.35$ & remove \\
    Possible flicker & exactly one such jump & same & flag \\
    Scene cut & pixel diff.\ $>0.18$, hash dist.\ $>24$, histogram change $>0.40$, new shot persists 2 frames & $0.16$, $22$, $0.30$ & remove (web, ego., and strict passes); flag (other robot sources) \\
    Possible scene cut & gates met, persistence not met & same & flag \\
    Exact duplicate & identical content hash & same & keep first copy \\
    Mostly blurry & median variance of the Laplacian $<20$ & $<30$ & flag \\
    Structural & unreadable, $\neq$33 frames, or frame rate, duration, or resolution out of range & same & remove \\
    \bottomrule
  \end{tabular}\end{adjustbox}
\end{table*}

\subsection{Captioning}
\label{sec:supp_captioning}

\paragraph{Classes and formats.}
Each source belongs to one of three classes, which selects the prompt (\cref{fig:supp_prompts}) and the caption format.
Robot sources receive ``\emph{Task:} \textless task\textgreater. \emph{Current action:} \textless sentence\textgreater.'' and egocentric sources the same format with a sentence about the hands; general web sources receive the sentence alone, since they have no reliable task annotation to fill the \emph{Task} field.

The task text comes from each source's original annotation, cleaned deterministically of embodiment names, dataset identifiers, recording codes, and symbols (\eg, \texttt{galbot\_G1\_Pick\_up\_trash\_on\_the\_table\_0501\_04} becomes ``Pick up trash on the table.''); it is never shown to the captioner.
For example, in a pilot run before the production captioning of the Stage-1 data, GPT-6 Astra captioned a RoVid-X window as ``\emph{Task:} Open microwave door, place object inside, and close door. \emph{Current action:} The robot extends its arm rightward and lowers its gripper toward the front of the gray microwave.''

\paragraph{Requests.}
For each window, the captioner receives the prompt followed by 16 of the 33 frames (indices 0, 2, 4, 6, 9, 11, 13, 15, 17, 19, 21, 23, 26, 28, 30, and 32) at the stored resolution; LIBERO composites are sent uncropped, and the prompt names the third-person panel.
Each reply is reduced to one sentence.
A reply that consists of the prompt's static sentence (\eg, ``The robot remains stationary.'') removes the window from the Stage-1 data.
Replies stating that the action is unclear are kept as captions, except for RoVid-X, where such windows are removed; in the egocentric sources, 31,121 of 161,546 windows (19\%) keep the unclear sentence, mostly RekaDaily windows whose activity label is a walking direction, and windows whose request fails receive their class's unclear sentence.
\Cref{tab:supp_groups} lists the captioner of each dataset together with its sampling weight.

\paragraph{Captioner comparison.}
\Cref{fig:supp_captions} shows the replies of the candidate captioners to the same request on four windows.
On these windows, Cosmos3-Super reports the moving arm as stationary, GPT-5.6 Sol misses the block in its gripper, Qwen3.8-Flash-Next reverses the direction of the motion, Qwen3.6-35B-A3B describes a pillow placement that does not occur, and GPT-6 Astra reports the waterfall as static, a reply that would remove the window from the Stage-1 data.

\subsection{Stage-1 Test Set}
\label{sec:supp_testset}

The image-to-video test set of Stage~1 (Sec.~4.3 of the main paper) has 120 cases with ground-truth futures, 40 each from web, egocentric, and robot videos, and none of its clips is used in Stage-1 training.
The web cases come from DAVIS 2017~\citep{davis2017} and from OpenVid-1M clips held out of the Stage-1 data.
The egocentric cases come from the EgoDex test split~\citep{hoque2025egodex}, EgoVerse Aria recordings held out of the Stage-1 data, and the EPIC-KITCHENS-100 validation split~\citep{damen2022rescaling}.
The robot cases come from DROID, ManiSkill~\citep{tao2024maniskill3} demonstrations, AgiBot, RoboDojo~\citep{chen2026robodojo}, and our own UR recordings.
Our UR recordings were collected separately from the demonstrations and evaluation trials of the five real-world tasks of \cref{sec:supp_real_setup} and appear only in this test set, not in any training stage.
Each case consists of the first frame, the 33-frame ground-truth clip at the frame rate of its source, and a caption in the format of its class (\cref{sec:supp_captioning}).
We select the cases by hand so that each class covers diverse content.
For the web class, we pick clips of human activities, urban and natural scenes, and driving, with both static and moving viewpoints.
For the egocentric and robot classes, we only ensure that no clip overlaps with the Stage-1 data and that the cases together cover multiple skills and embodiments.
None of these criteria depends on the generated clips, and Table~2 of the main paper reports results on all 120 cases.

\paragraph{Evaluation.}
Both conditions use the same frozen generator, the same conditioning frame, and the same caption in our training-style prompt (\cref{sec:supp_train_s1}), so they differ only in how the generator is conditioned, through all text states of the reasoner (\emph{Text}) or through the gateway (\emph{Ours}).
Each model generates the 33 frames of a case with 35 sampling steps, a guidance scale of 6.0, and seed~0.
\Cref{tab:supp_gateway_stats} adds two baselines and paired intervals for the PSNR and FVD~\citep{unterthiner2018fvd} of Table~2 of the main paper. \emph{Copy} repeats the conditioning frame for all 33 frames, so it has no dynamics, and \emph{Text (native)} prompts Cosmos3-Nano with the caption alone in its native format. \emph{Text (native)} stays below \emph{Text} in every domain, so our training-style prompt does not weaken the original model, and it stays below the gateway on egocentric and robot videos. \emph{Copy} has the highest FVD in every domain and also the highest PSNR, because PSNR penalizes any motion that is not aligned pixel by pixel with the ground truth. The gains of the gateway in robot PSNR and in egocentric and robot FVD keep their sign over the paired 95\% bootstrap intervals (10{,}000 resamples over the 40 cases of a domain). These intervals are only indicative. Each resample repeats clips, and the FVD covariance of 40 clips has rank at most 39 in the 400 dimensions of the I3D logits. A PSNR gain can also come from less motion.

\begin{table*}[t]
  \caption{\textbf{Future prediction with baselines and intervals} on the 120 held-out test cases (40 per domain). Copy: the conditioning frame repeated; Text (native): Cosmos3-Nano prompted with the caption alone; Text and Ours as in Table~2 of the main paper. $\Delta$: Ours minus Text, with its paired 95\% bootstrap interval.}
  \label{tab:supp_gateway_stats}
  \tablestyle{5pt}{1.1}
  \begin{tabular}{lcccccc}
    \toprule
    & \multicolumn{2}{c}{Web (40)} & \multicolumn{2}{c}{Egocentric (40)} & \multicolumn{2}{c}{Robot (40)} \\
    \cmidrule(lr){2-3}\cmidrule(lr){4-5}\cmidrule(lr){6-7}
    & PSNR$\uparrow$ & FVD$\downarrow$ & PSNR$\uparrow$ & FVD$\downarrow$ & PSNR$\uparrow$ & FVD$\downarrow$ \\
    \midrule
    Copy & 14.70 & 1653 & 18.43 & 1963 & 17.51 & 2828 \\
    Text (native) & 14.17 & 1138 & 17.54 & 1465 & 15.63 & 1487 \\
    Text & 14.33 & 1124.3 & 17.88 & 1416.9 & 15.98 & 1390.4 \\
    \oursrow Ours & 14.05 & 1136.9 & 17.91 & 1285.2 & 16.26 & 1133.4 \\
    \midrule
    $\Delta$ & $-0.28$ & $+12.6$ & $+0.03$ & $-131.7$ & $+0.28$ & $-257.0$ \\
    95\% interval & {[$-0.63$, $+0.07$]} & {[$-48$, $+74$]} & {[$-0.21$, $+0.27$]} & {[$-219$, $-44$]} & {[$+0.07$, $+0.49$]} & {[$-351$, $-163$]} \\
    \bottomrule
  \end{tabular}
\end{table*}
PSNR and SSIM~\citep{wang2004ssim} compare frames 1 to 32 of each generated clip with the ground truth, since frame 0 is the conditioning frame, and are averaged over the 40 cases of each class.
FVD compares the I3D features (Kinetics-400 logits) of frames 1 to 32 between the 40 generated clips and the 40 ground-truth clips of each class.
Because FVD is biased on few clips, we also pool all 120 cases, where FVD is {643.6} for the gateway and {755.7} for \emph{Text}.

\paragraph{Prompt length, native resolution, and adapted text.}
{In the \emph{Text} condition, the generator reads the states of 142 prompt tokens on average (caption, metadata, and template), so the gateway is lightweight in its 1.05M trainable parameters rather than in its 256 tokens. The gateway is trained at the 256 tier with 33 frames; at the 480 tier with 93 frames, the native setting of Cosmos3-Nano, it reaches FVDs of 1178, 1306, and 1194 on web, egocentric, and robot videos against 1162, 1395, and 1421 for \emph{Text}, so it does not degrade outside its training regime. As an equal-budget adaptation that keeps the text pathway, we train LoRA adapters with 1.05M parameters, as many as the queries, on the reasoner with the data, loss, and schedule of Stage~1; at the 256 tier, they reach FVDs of 1131, 1279, and 1140, close to the 1137, 1285, and 1133 of the gateway, so the gateway matches an adapted text interface while giving the policy a fixed set of query states to read regardless of the prompt length.}

\subsection{Qualitative Future Prediction}
\label{sec:supp_qual}

\begin{figure*}[p]
  \centering
  {\small\qualheader}
  \qualcase{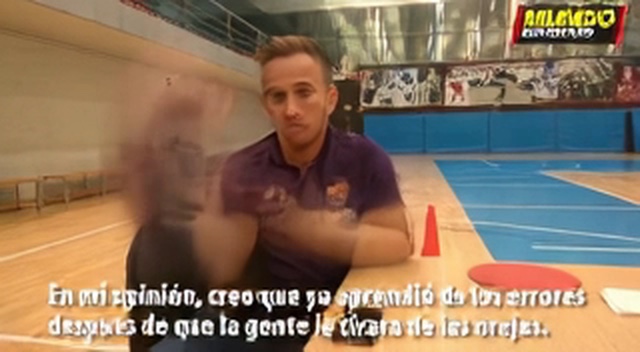}{clpweb}{(1) Web, OpenVid-1M}{A man in a purple sports shirt speaks while raising his right hand, then brings both hands together near his chest.}{0.33\,s}{0.58\,s}
  \qualcase{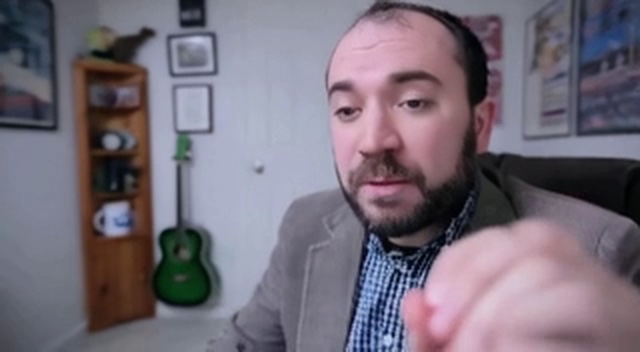}{clpweb}{(2) Web, OpenVid-1M}{A bearded man raises and spreads his hands while gesturing toward the camera.}{0.04\,s}{1.33\,s}
  \qualcase{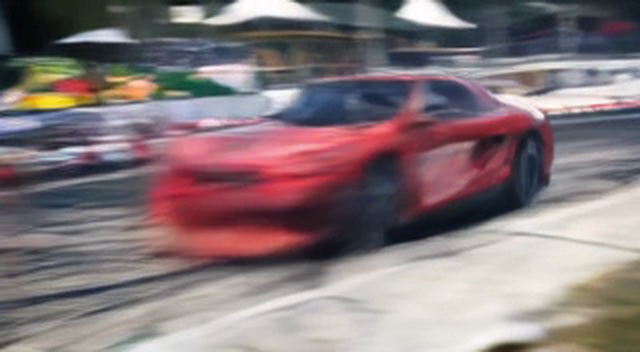}{clpweb}{(3) Web, DAVIS 2017}{A red race car approaches around a bend, slides sideways past the camera with faint tire smoke, and moves away to the left as the camera pans left to follow.}{0.12\,s}{0.54\,s}
  \qualcase{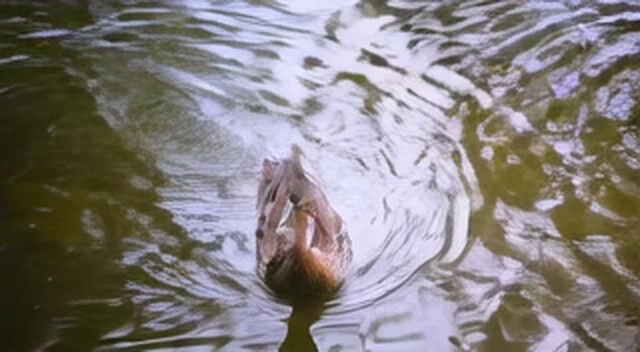}{clpweb}{(4) Web, DAVIS 2017}{A brown duck swims slowly through greenish water, turning from facing right to facing forward and slightly left as ripples spread around it.}{0.33\,s}{1.17\,s}
  \qualcase{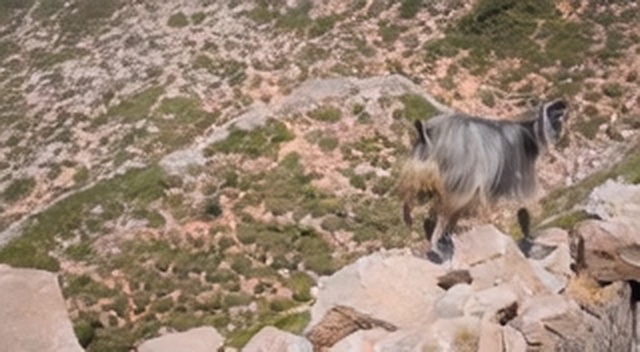}{clpweb}{(5) Web, DAVIS 2017}{A shaggy gray-and-tan goat steps carefully to the right across pale rocks as the camera pans right to follow it.}{0.12\,s}{1.08\,s}
  \vspace{-2pt}
  \caption{\textbf{More qualitative future prediction on web videos.} Five held-out test cases (\cref{sec:supp_testset}) with their prompts, showing the ground truth, the generator conditioned through the gateway (Ours), and Cosmos3-Nano at an earlier (top) and a later (bottom) time.}
  \label{fig:supp_qual_web}
\end{figure*}

\begin{figure*}[p]
  \centering
  {\small\qualheader}
  \qualcase{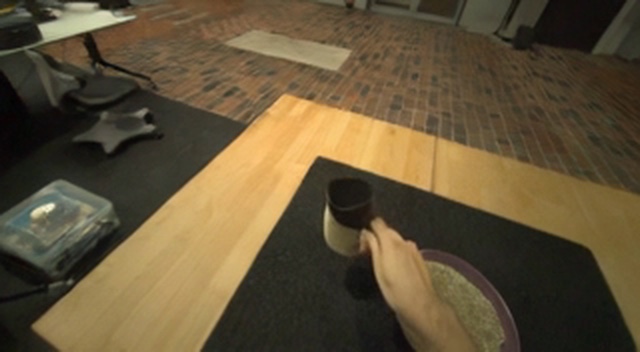}{clpego}{(6) Egocentric, EgoVerse (Aria)}{Task: Scoop granular objects from one bowl to another. Current action: The right hand moves a black measuring scoop from above the small bowl across the purple bowl, then places it on the black mat to the right and releases it.}{0.80\,s}{2.60\,s}
  \qualcase{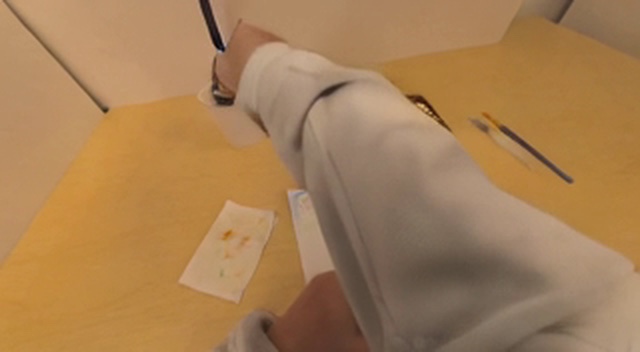}{clpego}{(7) Egocentric, EgoDex}{Task: Paint clean brush. Current action: The right hand moves a blue-handled paintbrush from above the paper into a white cup, swirls it briefly, then withdraws it and brings it back toward the paper.}{0.10\,s}{1.80\,s}
  \qualcase{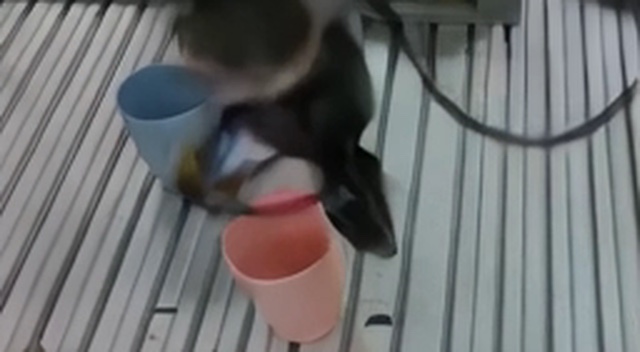}{clprobot}{(8) Robot, UR}{Task: Stack the red cup on the blue cup. Current action: The robot lowers its gripper into the pink cup, briefly tilts and shifts it, then raises the gripper away.}{0.80\,s}{3.00\,s}
  \qualcase{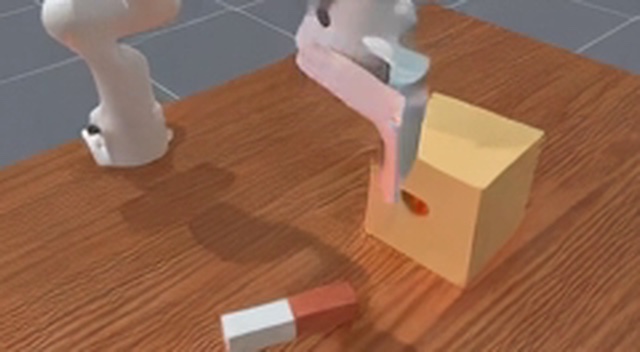}{clprobot}{(9) Robot, ManiSkill}{Task: Insert the peg into the horizontal hole in the box. Current action: The robot lowers its gripper, grasps the white end of a red-and-white rectangular bar, and lifts and moves it toward the opening in the yellow block.}{0.20\,s}{1.00\,s}
  \qualcase{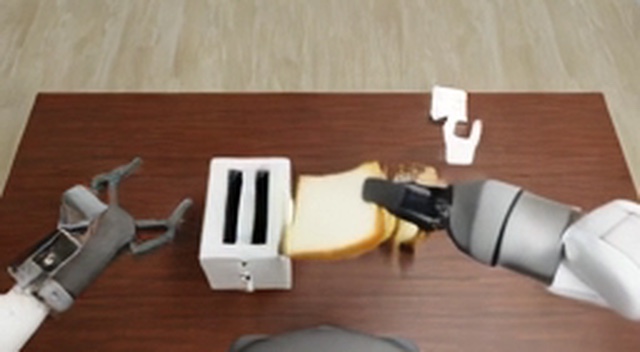}{clprobot}{(10) Robot, AgiBot}{Task: Pick up a slice of bread with the right hand and pass it to the left hand. Current action: The robot pulls its right gripper down and away from the yellow bread slices beside the white toaster, then moves it back toward them without visibly grasping anything.}{0.27\,s}{1.87\,s}
  \vspace{-2pt}
  \caption{\textbf{More qualitative future prediction on egocentric and robot videos.} Five held-out test cases, shown as in \cref{fig:supp_qual_web}.}
  \label{fig:supp_qual_egorobot}
\end{figure*}

\Cref{fig:supp_qual_web,fig:supp_qual_egorobot} compare ten cases of this test set in the setting of Fig.~5 of the main paper, each at an earlier and a later time of the prediction, and case~(5) shows the goat of that figure at two other times.
All ten cases are held out from the Stage-1 training pool, so they test whether the gateway generalizes to unseen videos.
For each case, the frozen generator predicts the clip from its first frame and its prompt, and it is conditioned either through the gateway (Ours) or on all text states of the reasoner (Cosmos3-Nano).
A prompt admits several plausible futures, so we compare how faithfully the dynamics of bodies and objects are rendered rather than how closely the motion follows the ground truth.

In the samples shown, Cosmos3-Nano has four recurring failures that conditioning through the gateway avoids.
First, moving bodies dissolve: the raised arm is a ghost that grows into a phantom limb across the frame (1), both gesturing hands turn into see-through smears while the face starts to deform (2), and the robot arm becomes a shapeless dark mass that bleeds into the blue cup and later dissolves the pink cup (8).
Second, rigid objects deform: the front half of the drifting car is smeared while its rear stays sharp (3), and the gripper flattens into a bracket that dents the box and carries a phantom copy of the peg while the real peg stays untouched (9).
Third, animals lose their shape: the duck loses its head as it turns toward the camera (4), and the head of the goat becomes a frontal, mask-like face (5).
Fourth, objects fuse or change scale: the measuring scoop and the small grain bowl merge into one goblet and the small bowl vanishes from the mat (6), the reaching arm swells to about twice its width and covers the palette and the paper (7), and the toast slices grow into oversized white bread while a bracket of the gripper detaches and floats above it (10).

Moreover, the two time steps show that these failures develop during the rollout.
At the earlier time, Cosmos3-Nano still renders most scenes like the ground truth, whereas by the later time its bodies and objects have dissolved, deformed, fused, or vanished.
In contrast, our predictions in these samples keep the bodies, robots, and objects solid, separate, and at their true scale at both times.
These ten cases illustrate qualitative failure modes rather than provide a systematic count. Table~2 of the main paper reports per-domain metrics on all 120 held-out test cases; on web videos, the original model scores slightly better.

\subsection{Caption Following}
\label{sec:supp_gateway_analysis}

The Alignment columns of Table~2 of the main paper measure how well the generated clips follow their captions.
A blind VLM judge (GPT-6.1) receives 16 frames sampled uniformly from one clip, including its first and last frames, together with the caption and the clip duration.
It grades only whether the motion and events match the caption, above all the current action of robot and egocentric captions, and ignores image quality unless it makes the action unrecognizable.
It returns a score from 1 to 5 and whether the described action is completed (yes, partial, or no).

Each request holds one clip without the name of its model, and all requests run in one shuffled order.
Every clip is judged twice, and the two repeats agree exactly in 91.3\% of the 600 pairs (the 120 cases under \emph{Text}, ours, the ground truth, and the two negative controls below) and within one point in 99.0\% (Pearson $r{=}0.94$).
We compare the two conditions on the same cases with a percentile bootstrap over cases (10,000 resamples).

The gateway matches the original model in caption following.
Its mean score is 4.09 against 4.02 for \emph{Text} (difference $+0.07$, 95\% confidence interval $[-0.10,+0.25]$), and its completion rate is 0.769 against 0.735.
No difference is significant in any domain, and the largest gain is on robot videos (4.11 \vs 3.88).
Both conditions stay below the ground-truth clips (4.92 overall; 4.80, 4.97, and 5.00 on web, egocentric, and robot videos), which bound the score from above. The completion rate, with yes counted as 1, partial as 0.5, and no as 0, is 0.875, 0.675, and 0.756 for the gateway and 0.875, 0.625, and 0.706 for \emph{Text} on the three domains, against 0.956, 0.994, and 1.000 for the ground truth.
{The judge comes from the model family that wrote the egocentric and robot captions (\cref{tab:supp_groups}), so we repeat the evaluation with an open judge of another family (Qwen3-VL-235B-A22B), which gives 3.97 to the gateway and 3.93 to \emph{Text}. As negative controls, the GPT-6.1 judge gives 1.31 to the \emph{Copy} clips of \cref{tab:supp_gateway_stats} and 1.86 to our clips paired with the caption of another case from the same domain.}

\subsection{Probing the Gateway}
\label{sec:supp_probe}

The following analyses test whether the gateway keeps its role after policy training and what its states encode (Sec.~4.3 of the main paper).

\paragraph{After policy training.}
We re-attach the frozen generator to the midtrained reasoner. As in Stage~1, the query states are computed from the caption in our training-style prompt, but with the midtrained reasoner and queries, and the generator predicts the 120 test cases of \cref{sec:supp_testset} through them. \Cref{tab:supp_probe} shows that policy training costs the gateway part of its advantage. The midtrained gateway reaches FVDs of 1288, 1410, and 1296 on web, egocentric, and robot videos, against 1137, 1285, and 1133 after Stage~1. It still conditions the generator better than the text states on robot videos (1296 against 1390) and on par on egocentric videos (1410 against 1417), whereas it falls behind them on web videos (1288 against 1124). {It also conditions the generator far better than random queries.} The states that the action expert reads therefore remain a conditioning interface of the generator after policy training, although a weaker one than after Stage~1.

\paragraph{Linear probe.}
{A linear probe predicts the motion in the future frames of 10,000 windows held out from the Stage-1 data: the direction (cosine and sine) and the log speed of their mean optical flow, computed with RAFT~\citep{teed2020raft} over all 33 frames. The probe reads frozen states computed from the caption in our training-style prompt: the last-layer query states (mean over queries) of the Stage-1 gateway, of the midtrained gateway, or of random queries, or the last-layer text states of the original Cosmos3-Nano (mean over tokens). Trained on 8,000 windows and tested on the other 2,000, it reaches an $R^2$ of 0.58 with the Stage-1 queries and 0.50 with the midtrained queries, against 0.44 with the text states and 0.31 with random queries (Table~2 of the main paper reports 0.58 and 0.44). All four inputs see the same caption, so training through the generator organizes what the caption implies about the coming motion into a more predictive form, and policy training keeps part of it.}

\paragraph{Counterfactual captions and unseen sources.}
{For each of the 120 test cases, we also generate through the Stage-1 gateway with the caption of another case of the same domain; the judge of \cref{sec:supp_gateway_analysis} scores these clips 3.62 against the swapped caption and 1.74 against the original one, so the generated motion follows the caption that passes through the gateway. On the cases from datasets that contribute no Stage-1 clips, the gateway reaches an FVD of 1270 against 1348 for \emph{Text}, so its advantage extends to sources that Stage~1 never saw. On the robot cases among them, it reaches a robot FVD of 1187 against 1402 for \emph{Text}.}
\begin{table}[t]
  \caption{\textbf{Probing the gateway} on the 120 test cases (FVD per domain; PSNR and SSIM averaged over the three domains) and with the linear motion probe ($R^2$ on 2,000 held-out windows). In the top block, all states are computed from the caption in our training-style prompt (\cref{sec:supp_testset}) without camera views. Bottom: on held-out robot episodes, states that the midtrained policy computes from the camera views and the instruction (row~8: the variant without Stage~1 of Table~4 of the main paper, at 0\%) and, as references, the text states that the original Cosmos3-Nano computes from the instruction, and an empty prompt; --: not evaluated. Probe $R^2$: linear probe for the end-effector displacement over the next 16 steps (2,000 test windows). Dir.\ match: futures rendered by the frozen generator from these states in which the gripper moves within 45 degrees of the executed direction, both measured by RAFT optical flow (200 episodes; uniformly random directions: 25\%; \cref{sec:supp_decoded}).}
  \label{tab:supp_probe}
  \centering
  \footnotesize
  \setlength{\tabcolsep}{2.6pt}
  \begin{tabular}{@{}lcccccc@{}}
    \toprule
    & & & \multicolumn{3}{c}{FVD$\downarrow$} & Probe \\
    \cmidrule(lr){4-6}
    Conditioning states & PSNR$\uparrow$ & SSIM$\uparrow$ & Web & Ego. & Robot & $R^2\uparrow$ \\
    \midrule
    Text (Cosmos3-Nano) & 16.06 & 0.494 & 1124 & 1417 & 1390 & {0.44} \\
    Stage-1 gateway & 16.07 & 0.490 & 1137 & 1285 & 1133 & {0.58} \\
    Midtrained gateway & 15.77 & 0.476 & 1288 & 1410 & 1296 & 0.50 \\
    Random queries & {15.21} & {0.462} &{1544} & {1627} & {1578} & {0.31} \\
    \bottomrule
  \end{tabular}

  \vspace{2mm}
  \begin{tabular}{@{}lcc@{}}
    \toprule
    Views + instruction (midtrained) & Probe $R^2\uparrow$ & Dir.\ match (\%)$\uparrow$ \\
    \midrule
    Query states (ours) & {0.61} & {71} \\
    Query states, no Stage~1 (row~8) & {0.47} & {44} \\
    Visual states (ours) & {0.66} & \na \\
    Text states, Cosmos3-Nano & \na & {52} \\
    Empty prompt & \na & {29} \\
    \bottomrule
  \end{tabular}
\end{table}

\paragraph{Observation-conditioned probe.}
{The query states that the action expert reads at test time are computed from the camera views and the instruction. To test whether they encode the motion of the observed scene, we compute them with the midtrained model on 2,000 windows of episodes withheld from midtraining (LIBERO-90 and Open X-Embodiment) and fit a linear probe to the end-effector displacement over the next 16 steps (8,000 training windows from other withheld episodes). The probe reaches an $R^2$ of 0.61 with the query states of \method, against 0.47 with those of the variant without Stage~1 (row~8 of Table~4 of the main paper, 0\%), and 0.66 when it reads the visual states, which see the scene directly (bottom of \cref{tab:supp_probe}). Stage~1 therefore makes the query states carry more of the motion that the observed scene is about to show.} \Cref{sec:supp_decoded} renders these states into future frames and compares the motion of the gripper in them with the executed one.

\paragraph{What the gateway carries.}
In Stage~1, the reasoner computes the query states from the caption and the clip metadata alone, and the generator reads the first frame directly (\cref{tab:supp_attention}).
The gateway therefore carries no appearance of a particular scene beyond what its caption names, and the priors of the generator on texture, lighting, and rendering remain in its weights, which Stage~2 discards.
What Stage~1 compresses into the conditioning space of the generator are the motion priors that the generator needs from the prompt to render a described future, namely how the described bodies and objects move and where their motion leads.
Four results are consistent with this reading.
First, matching the original model in Table~2 of the main paper is necessary rather than sufficient evidence, because the equal-budget LoRA adapters of \cref{sec:supp_testset} match it as well, whereas the policy built on their states is weaker (row~13 of Table~4 of the main paper).
Second, the base WAM, which keeps its generator, remains more robust on six of the seven LIBERO-Plus dimensions (\cref{tab:liberoplus}), whereas the largest gains of Stage~1 are on the Robot and Language dimensions (\cref{tab:supp_ablation_dims}).
Third, static or shuffled Stage-1 targets recover at most {37}\% of the gain on LIBERO-Plus (\cref{tab:supp_s1_controls}), and Stage~1 through a generator without pretraining recovers only about a quarter of it (\cref{tab:supp_untrained_gen}), so the gain depends on the motion in the clips and on the pretrained priors of the world model.
Fourth, Stage~2 gives the queries other inputs than Stage~1, namely the camera views and the instruction through a fine-tuned reasoner, and starts from the Stage-1 queries only as an initialization, which it keeps close to its Stage-1 values during both midtraining and post-training (\cref{sec:supp_s1_controls}).

\subsection{Decoded Futures}
\label{sec:supp_decoded}
The paragraph Probing for Motion Priors in Sec.~4.3 of the main paper decodes the query states of the policy with the frozen generator and tests whether the rendered gripper moves the way the robot then moves. This section gives the protocol, and the bottom block of \cref{tab:supp_probe} lists the results.

\paragraph{Episodes and rendering.}
We draw 200 episodes of LIBERO-90 and Open X-Embodiment that midtraining never saw and take one time step $t$ from each, at which the end effector moves by at least 8 pixels in the third-person view over the next 16 executed steps, so that its direction is defined. At $t$, the midtrained policy computes the query states from the camera views and the instruction. We re-attach the frozen generator of Cosmos3-Nano as in \cref{sec:supp_probe}, and it renders 16 future frames from the current third-person frame through these query states, with the sampler and seed described in \cref{sec:supp_testset}.

\paragraph{Optical flow.}
We estimate the motion of the gripper in two sequences that start from the same current frame: the 16 rendered frames and the recorded frames of the next 16 executed steps. RAFT~\citep{teed2020raft} computes the optical flow between consecutive frames of each sequence at the resolution of the generator. A gripper mask restricts each flow field to the gripper: we mark the gripper in the current frame with a box and carry this mask to every later frame of the sequence by warping it with the flow of that sequence. The mean flow inside the mask, summed over all consecutive pairs, gives the 2D displacement of the gripper in the image. Only the directions of the two displacements are compared, because the rendered and the executed sequences need not span the same time, so their lengths are not comparable.

\paragraph{Direction match.}
A rendered future matches when the direction of its displacement differs from the executed one by less than 45 degrees. Uniformly random directions satisfy this in 90 of 360 degrees, that is, in 25\% of the cases. We apply the same protocol to the query states of the variant without Stage~1 (row~8 of Table~4 of the main paper), to the text states that the original Cosmos3-Nano computes from the instruction, and to an empty prompt.

\paragraph{Results.}
The futures rendered from the query states of \method match in 71\% of the 200 episodes, against 44\% for the variant without Stage~1, 52\% for the text states of the original model, and 29\% for the empty prompt (bottom of \cref{tab:supp_probe}). The empty prompt stays near chance, so the current frame alone barely predicts where the gripper goes. Stage~1 therefore makes the states that the policy reads carry the motion that the robot then executes.

\section{Robot Data and Action Space}
\label{sec:supp_robot}

\subsection{Unified Action Space}
\label{sec:supp_canon}

Every robot dataset is converted to one layout, so that all embodiments share one expert.
\begin{itemize}
  \item \textbf{Layout.} Each arm $i$ occupies dimensions $10i$ to $10i{+}9$: position (3), rotation in the 6D representation~\citep{zhou2019continuity}, \ie, the first two columns of the rotation matrix (6), and gripper (1). Vectors are zero-padded to 64 dimensions, and state and action masks mark the unavailable dimensions.
  \item \textbf{Frames.} Absolute poses are expressed in the robot base frame, with translations in meters and rotations in the 6D representation of the layout above. The controlled point is the tool center point, with $z$ along the fingers and $x$ toward the right finger of the gripper.
  \item \textbf{State.} The absolute tool pose (from forward kinematics of the joints when available) and the gripper opening (1 = open), both arranged in the layout above.
  \item \textbf{Action.} The per-step change from the current pose: the translation as an offset in the base frame, the rotation $R_{\text{cur}}^{\top}R_{\text{target}}$ in 6D form, expressed in the current tool frame, and the commanded gripper opening. We use the recorded controller commands where they exist (LIBERO and LIBERO-Plus, where the conversion inverts exactly to the operational-space command, and RT-1) and the achieved change between consecutive states otherwise (BridgeData~V2 with the OpenVLA relabeling, DROID, BC-Z, and the other Open X-Embodiment datasets).
  \item \textbf{Normalization.} Per dataset, $n=2(a-q_{01})/(q_{99}-q_{01})-1$ with the 1st and 99th percentiles $q_{01},q_{99}$; normalized targets are clamped to $\pm2.2$.
\end{itemize}
The converters check forward kinematics, frame conventions, and controller semantics against each dataset, and each episode keeps its native state and action for reference.

\subsection{Midtraining Data}
\label{sec:supp_midtrain}

\Cref{tab:supp_pools} lists the robot data.
Midtraining uses 22 datasets in 23 splits (BridgeData~V2 has a labeled and an unlabeled split): LIBERO-90 with its third-person and wrist views, and 21 Open X-Embodiment datasets with one third-person view each; \texttt{berkeley\_rpt} and \texttt{nyu\_door\_opening} are excluded because they have only a wrist camera.
Batches mix embodiments and view counts, with one quantile normalizer per dataset (22 in total) and per-dataset sampling weights.
Episodes without an instruction (all of the unlabeled BridgeData~V2 split and 3,287 DROID episodes) are trained with an empty instruction for the reasoner.
Our midtraining includes BridgeData~V2 and RT-1, which the released checkpoints of Fast-WAM, Motus, and Cosmos3-Nano lack.

\begin{table*}[t]
  \caption{\textbf{Robot data} in the unified action space.}
  \label{tab:supp_pools}
  \centering
  \footnotesize
  \setlength{\tabcolsep}{4pt}
  \begin{adjustbox}{max width=\textwidth}%
  \begin{tabular}{@{}>{\raggedright\arraybackslash}p{4.6cm}>{\raggedright\arraybackslash}p{3.6cm}lrr>{\raggedright\arraybackslash}p{2.3cm}@{}}
    \toprule
    Data & Robot & Rate, views & Episodes & Frames & Used in \\
    \midrule
    LIBERO-90~\citep{liu2023libero} & Franka (sim.) & 20\,Hz, 2 & 3,921 & 0.57M & midtraining \\
    BridgeData~V2~\citep{walke2023bridgedata}, labeled + unlabeled & WidowX 250 & 5\,Hz, 1 & 38,660 + 14,532 & 1.31M + 0.59M & midtraining, SimplerEnv \\
    RT-1 (fractal)~\citep{brohan2022rt} & Google Robot & 3\,Hz, 1 & 87,204 & 3.79M & midtraining, SimplerEnv \\
    DROID~\citep{khazatsky2024droid}, successful episodes & Franka & 15\,Hz, 1 & 9,502 & 2.87M & midtraining \\
    BC-Z~\citep{jang2022bcz} & Google Robot & 10\,Hz, 1 & 39,350 & 5.43M & midtraining \\
    17 smaller Open X-Embodiment sets~\citep{oxe2024} & Franka (11 sets), UR5, Jaco 2, Fanuc, Stretch, DLR EDAN, xArm7 & 1 view & 9,884 & 2.32M & midtraining \\
    \midrule
    Midtraining total (22 datasets, 23 splits) & 9 embodiments & & 203,053 & 16.86M & \\
    \midrule
    LIBERO Spatial, Object, Goal, Long~\citep{liu2023libero} & Franka (sim.) & 20\,Hz, 2 & 1.7k & 0.27M & LIBERO \\
    LIBERO-Plus training set~\citep{liberoplus2025} & Franka (sim.) & 20\,Hz, 2 & 14,347 & 2.24M & LIBERO-Plus \\
    \bottomrule
  \end{tabular}\end{adjustbox}
\end{table*}

\subsection{Post-Training Data}
\label{sec:supp_posttrain}

\Cref{tab:supp_posttrain} lists the post-training runs, all initialized from the midtrained model.
The official LIBERO-Plus training set consists of 14,347 replays of the original demonstrations of the 40 LIBERO tasks in scenes with camera (offset by 5$^\circ$ from the test viewpoints), lighting, background, sensor-noise, and object-layout variations; it contains no perturbed robot initial states and keeps the 40 original instructions.

\begin{table*}[t]
  \caption{\textbf{Post-training} runs.}
  \label{tab:supp_posttrain}
  \centering
  \small
  \setlength{\tabcolsep}{4pt}
  \begin{adjustbox}{max width=\textwidth}%
  \begin{tabular}{@{}lllll@{}}
    \toprule
    Benchmark & Training data & Views & State input & Steps \\
    \midrule
    LIBERO & human demonstrations of the four evaluated suites & third-person + wrist & yes & 7.5k \\
    SimplerEnv & BridgeData~V2 (labeled + unlabeled) and RT-1, 50/50 by episodes & one third-person & no & 24k \\
    LIBERO-Plus & official LIBERO-Plus training set only & front + wrist & yes & {15k} \\
    RoboTwin~2.0 & official demonstrations, 50 clean + 500 randomized per task & {head + two wrist} & {yes} & {30k} \\
    RoboTwin~2.0 & official demonstrations, 50 clean per task (\cref{tab:supp_robotwin_c2r}) & {head + two wrist} & {yes} & {15k} \\
    RoboDojo & official simulation demonstrations (34 of the 42 tasks) & three cameras & yes & {30k} \\
    UR7e & teleoperated UR7e demonstrations & external + two wrist & yes & {6k} \\
    \bottomrule
  \end{tabular}\end{adjustbox}
\end{table*}

\subsection{Data Hygiene}
\label{sec:supp_hygiene}

No training episode starts from an evaluation initial state of LIBERO or LIBERO-Plus, and no reported model is trained on policy rollouts, including rollouts on the LIBERO-Plus evaluation variants.
{The demonstrations that we use for RoboTwin~2.0, RoboDojo, and the UR7e also start from none of their evaluation initial states.}
{No checkpoint of \method is selected on any data split; every benchmark follows the fixed checkpoint rule of \cref{sec:supp_train_s2}.}
Stage~1 and midtraining include LIBERO-90, which shares scenes, objects, and some instructions with the evaluated suites (all ten LIBERO-Long scenes also appear in LIBERO-90) but none of their evaluation initial states.
To bound the effect of this overlap, we rerun Stage~1 and midtraining without LIBERO-90; with three training seeds, \method then reaches {98.8\%} on LIBERO and {91.2\%} on LIBERO-Plus, against 99.1\% and 91.5\% with it.
For the RoboTwin~2.0 results of \cref{tab:robotwin}, the post-training data are the official 50 clean and 500 randomized demonstrations per task, and the clean-only model of \cref{tab:supp_robotwin_c2r} uses only the 50 clean demonstrations per task.

\section{Training Details}
\label{sec:supp_train}

\subsection{Stage~1}
\label{sec:supp_train_s1}

The reasoner's prompt contains the caption, the clip's duration and frame rate, and its resolution; the caption is dropped for 10\% of the samples.
The first of the 9 latent frames stays clean and is excluded from the loss.
Since the VAE is frozen, every clip is encoded once; the latents of all Stage-1 clips (about 1.1\,TiB in float32) are held in GPU memory in bfloat16 (about 0.6\,TB), sharded across the 16 GPUs.
Each GPU processes 24 packed clips per step, for 384 clips per step, and training runs for 62,500 steps (24M samples).
Training takes about 2,150 A800-equivalent GPU-hours (\cref{sec:supp_efficiency}).

\subsection{Stage~2}
\label{sec:supp_train_s2}

\Cref{tab:supp_optim} lists the optimization settings of our default recipe; in midtraining, noise levels follow the timestep sampler of Waver~\citep{waver2025}, which builds on SD3~\citep{esser2024sd3}, with a timestep shift of 3.
All runs use AdamW~\citep{loshchilov2019adamw} with $\beta=(0.9,0.95)$, weight decay 0.01 on the expert only, gradient clipping at 1.0, and 1k to 2k warm-up steps, with FSDP~\citep{zhao2023fsdp}, fp32 master weights, and bfloat16 compute (the expert runs in fp32); the token embeddings stay frozen.
Frames are kept in memory as JPEG (quality 95).
Midtraining takes about 14,500 A800-equivalent GPU-hours (\cref{sec:supp_efficiency}).

\paragraph{Recipes.}
Three named post-training recipes appear in this paper (\cref{tab:supp_recipes}). The \emph{default} recipe trains \method (\cref{tab:supp_optim}) and Cosmos3-Nano in Table~1 of the main paper; Cosmos3-Nano trains the modules of its official recipe with its reasoner frozen, and the other reproduced baselines use their released recipes with the SimplerEnv tuning of \cref{sec:supp_sources}. The Cosmos3-Nano of Table~1 of the main paper starts from our midtraining on SimplerEnv and from its released base checkpoint on LIBERO, LIBERO-Plus, and RoboTwin~2.0, on which \cref{sec:supp_matched} also starts it from our midtraining. The \emph{official} recipe is the released post-training configuration of Cosmos3-Nano, which the cost comparison of \cref{sec:supp_efficiency} uses for its per-robot Cosmos3-Nano runs; its joint runs train one policy for both robots with this schedule or with twice its steps. The \emph{unified} recipe applies the schedule of the official recipe to \method, so that \cref{tab:supp_train_cost,tab:supp_harness} compare both models under one schedule.
{Under the default recipe, Cosmos3-Nano keeps the trainable modules and the 30-step sampler of its released post-training configuration (\cref{tab:supp_recipes,tab:supp_latency}).}

\begin{table*}[t]
  \caption{\textbf{Post-training recipes} on SimplerEnv. Default: Table~1 of the main paper and \cref{tab:simpler}. Official and unified: the cost comparison of \cref{tab:supp_train_cost,tab:supp_harness} and Fig.~4 of the main paper, which use their first training seed. Final (pro rata): the last checkpoint that \cref{tab:supp_harness} evaluates, with the GPU-hours of the run in proportion to its steps.}
  \label{tab:supp_recipes}
  \tablestyle{5pt}{1.1}
  \begin{tabular}{lllll}
    \toprule
    & \multicolumn{2}{c}{Default} & Official & Unified \\
    \cmidrule(lr){2-3}
    & \method & Cosmos3-Nano & Cosmos3-Nano & \method \\
    \midrule
    Trained modules & reasoner, queries, expert & generator, action head & generator, action head & reasoner, queries, expert \\
    Policies & 1 (both robots) & {2 (per robot)} & 2 (per robot) & 1 (both robots) \\
    Initialization & our midtraining & our midtraining & official or our midtraining & our midtraining \\
    Checkpoint & {last-3 average} & {last-3 average} & final & final (pro rata) \\
    Training seeds & 3 & 3 & {3} & {3} \\
    WidowX step limit & official & 3$\times$ official & official & official \\
    Executed actions & 12 of 16 & 16 of 16 & 16 of 16 & 12 of 16 \\
    \bottomrule
  \end{tabular}
\end{table*}

Post-training saves a checkpoint every 750 to 1,500 steps.
Following our standard protocol, we post-train \method with three training seeds on each simulation benchmark of Table~1 of the main paper (four on UR7e, \cref{sec:supp_real}; one run on RoboDojo, \cref{sec:supp_protocols}), and Table~1 reports their mean.
{We select no checkpoint of \method on any data split and never average weights across runs. LIBERO, LIBERO-Plus, RoboTwin~2.0, RoboDojo, and UR7e use the final checkpoint of each run, and on SimplerEnv each run of the default recipe uses the uniform average~\citep{wortsman2022soups} of its own last three checkpoints, a rule fixed before any evaluation; the official and unified runs of \cref{sec:supp_efficiency} use their final checkpoint (\cref{tab:supp_recipes}).}
A training seed re-draws the post-training data order, noise levels, and dropout. Stage~1 and midtraining run once for each variant and are shared by its three seeds, so the standard deviations of \cref{sec:supp_ablation_more,sec:supp_results} measure post-training variance, except on RoboDojo (\cref{sec:supp_robodojo}), where they are over evaluation seeds; \cref{sec:supp_s1_controls} repeats Stage~1 and midtraining once for \method and the variant without Stage~1.
{For \method, midtraining is a single run shared by all benchmarks, each of which starts from its final checkpoint. The SimplerEnv settings of \method under the default recipe (24k steps, the last-three average, 12 of 16 executed actions, and no instruction dropout) were fixed before the first SimplerEnv evaluation.} {More generally, every design choice and hyperparameter of \method, including the number of queries, the learning rates, and the post-training recipe, was fixed on LIBERO-90 and on held-out training episodes before any evaluation on a test benchmark, and the controls without the gateway received the larger tuning budgets that \cref{sec:supp_s1_controls,sec:supp_tuned_controls} report.}

\begin{table}[t]
  \caption{\textbf{Stage-2 optimization.}}
  \label{tab:supp_optim}
  \centering
  \footnotesize
  \setlength{\tabcolsep}{3pt}
  \begin{tabular}{@{}lll@{}}
    \toprule
    & Midtraining & Post-training \\
    \midrule
    Reasoner LM lr & $2{\times}10^{-5}$ (full) & $2{\times}10^{-5}$ (full) \\
    Vision encoder lr & frozen & $2{\times}10^{-5}$ \\
    $Q_0$ lr & $5{\times}10^{-5}$ & $5{\times}10^{-5}$ \\
    Expert lr & $10^{-4}$ & $10^{-4}$ \\
    Noise level $\tau$ & Waver sampler, shift 3 & Beta(1.5, 1) \\
    Noise draws per pass & 8 & 8 \\
    Action-loss weight & 10 & 1 \\
    Target clamp & $\pm2.2$ & $\pm2.2$ \\
    Expert residual dropout & 0 & 0.2 \\
    Instruction dropout & 0.1 & 0.1 (SimplerEnv 0) \\
    Sampler & 30 Euler, shift 3 & 10 Euler, shift 1 \\
    \bottomrule
  \end{tabular}
\end{table}

\subsection{Ablation Variants}
\label{sec:supp_ablation}

Table~4 of the main paper ablates the design choices of \method and evaluates every variant on LIBERO, LIBERO-Plus, and RoboTwin~2.0 with the protocols of \cref{sec:supp_protocols}.
Following our standard protocol, every entry is the mean over three training seeds, and \cref{tab:supp_ablation_more} records the standard deviations of rows 1 to 12.
Rows 2 to 12 each change only the listed choice, and all other components, data, and training stages follow \method.

\paragraph{Context of the action expert (rows 2 to 5).}
In \method, every expert layer $l$ cross-attends to $C_l=[V_l;Q_l]$, the visual and query states of reasoner layer $l$ (\cref{sec:supp_expert}).
Row 2 adds the text states $T_l$ of the instruction, $C_l=[V_l;T_l;Q_l]$, which tests whether excluding the text costs performance.
Row 3 keeps only the query states, $C_l=Q_l$, so the expert perceives the scene only through the gateway.
Row 4 keeps only the visual states, $C_l=V_l$.
The camera views precede the instruction under the causal mask of the reasoner, so $V_l$ does not depend on the instruction, and this variant receives no language input at all.
Row 5 removes the gateway entirely: the expert reads the visual and text states, $C_l=[V_l;T_l]$, of the Cosmos3-Nano reasoner without any learnable queries. {\Cref{sec:supp_tuned_controls} tunes this control and repeats it on the released Qwen3-VL-8B.}

\begin{figure*}[t]
  \centering
  \begin{adjustbox}{max width=\textwidth}\begin{tikzpicture}[x=1in, y=1in, >=stealth,
      box/.style={draw=clpblue, line width=0.7pt, rounded corners=2.5pt, fill=white, text=clpnavy,
                  font=\footnotesize, align=center, inner sep=3pt, minimum height=0.42in},
      frz/.style={box, fill=clplight!55},
      lossbox/.style={box, draw=clpnavy, fill=clpnavy, text=white, font=\footnotesize\bfseries},
      flow/.style={->, draw=clpnavy, line width=0.7pt},
      head/.style={font=\small\bfseries, text=clpnavy},
      note/.style={font=\scriptsize\itshape, text=clpblue, align=center}]
    \node[head] at (1.07, 2.92) {(a) Ours};
    \node[box, text width=1.25in] (a1) at (1.07, 2.45) {caption $c$};
    \node[frz, text width=0.86in] (a2) at (0.58, 1.86) {frozen\\reasoner};
    \node[box, text width=0.62in] (a3) at (1.67, 1.86) {queries\\$Q_0$};
    \node[box, text width=1.25in] (a4) at (1.07, 1.27) {query states $Q_l$\\(every layer)};
    \node[box, text width=0.48in, font=\scriptsize] (a6) at (0.27, 0.68) {first frame\\+ noise};
    \node[frz, text width=1.20in] (a5) at (1.36, 0.68) {frozen video\\generator};
    \node[lossbox, text width=1.25in] (a7) at (1.07, 0.09) {denoising loss};
    \draw[flow] (a1.south -| a2) -- (a2);
    \draw[flow] (a3) -- (a2);
    \draw[flow] (a2.south) -- (a2.south |- a4.north);
    \draw[flow] (a4.south -| a5) -- (a5);
    \draw[flow] (a6) -- (a5);
    \draw[flow] (a5.south -| a7) -- (a7);
    \node[note] at (1.07, -0.33) {needs no action labels:\\web, egocentric, and robot videos};
    \node[head] at (3.40, 2.92) {(b) Row 6: WoG-style alignment};
    \node[box, text width=0.95in] (b1) at (2.86, 2.45) {caption $c$\\+ first frame};
    \node[box, text width=0.95in] (b2) at (2.86, 1.86) {reasoner (frozen)\\+ queries $Q_0$};
    \node[box, text width=0.95in] (b3) at (2.86, 1.27) {query states\\$\to$ MLP};
    \node[box, text width=0.92in] (b4) at (3.96, 2.45) {future\\frames};
    \node[frz, text width=0.92in] (b5) at (3.96, 1.86) {frozen DINOv2\\and CLIP};
    \node[frz, text width=0.92in, draw=clperr] (b6) at (3.96, 1.27) {Q-Former\\{\color{clperr}\scriptsize action loss}};
    \node[lossbox, text width=1.25in] (b7) at (3.40, 0.09) {cosine loss};
    \draw[flow] (b1) -- (b2); \draw[flow] (b2) -- (b3);
    \draw[flow] (b4) -- (b5); \draw[flow] (b5) -- (b6);
    \draw[flow] (b3.south) -- (b3.south |- b7.north);
    \draw[flow] (b6.south) -- (b6.south |- b7.north);
    \node[note, text=clperr, anchor=east] at (3.92, 0.72) {labeled data only};
    \node[note] at (3.40, -0.33) {target space needs action labels:\\in our data, robot clips only};
    \node[head] at (5.73, 2.92) {(c) LaWAM~\citep{chen2026lawam} (Table~1)};
    \node[box, text width=1.95in] (c1) at (5.73, 2.45) {current frame and future frame};
    \node[frz, text width=1.95in] (c2) at (5.73, 1.86) {frozen DINOv3~\citep{simeoni2025dinov3} features};
    \node[box, text width=0.92in] (c3) at (5.18, 1.27) {inverse dynamics\\$\to$ latent action $z$};
    \node[box, text width=0.92in] (c4) at (6.28, 1.27) {LaWM decoder\\$\to$ future feature};
    \node[box, text width=0.92in, dashed] (c6) at (5.18, 0.68) {policy queries\\regress $z$ later};
    \node[lossbox, text width=0.92in] (c5) at (6.28, 0.09) {feature MSE\\+ KL};
    \draw[flow] (c1) -- (c2);
    \draw[flow] (c2.south -| c3) -- (c3);
    \draw[flow] (c2.south -| c4) -- (c4);
    \draw[flow] (c3) -- node[above, font=\scriptsize, text=clpnavy] {$z$} (c4);
    \draw[flow] (c4) -- (c5);
    \draw[flow, dashed] (c3) -- (c6);
    \node[note] at (5.73, -0.33) {a new world model in a frozen image space,\\trained on robot and egocentric videos};
    \draw[clpblue!40, line width=0.5pt] (2.24, -0.45) -- (2.24, 3.02);
    \draw[clpblue!40, line width=0.5pt] (4.57, -0.45) -- (4.57, 3.02);
  \end{tikzpicture}\end{adjustbox}
  \caption{\textbf{Stage-1 objective of \method \vs row~6 and LaWAM.} (a) Our queries are the only conditioning interface of the frozen generator of a pretrained video world model and are trained with its denoising loss, so they must carry everything it needs to render the future from the first frame; the clips need no action labels. (b) Row~6 adapts WoG~\citep{su2026world}: a Q-Former first distills frozen DINOv2 and CLIP features of the future frames through the action loss, which only data with action labels can train, and the same queries are then aligned with these frozen conditions by a cosine-similarity loss. (c) The LaWAM baseline of Table~1 of the main paper learns a new latent world model (LaWM) in a frozen DINOv3 feature space, whose inverse dynamics infers latent actions and whose decoder predicts future features, and then trains its policy to regress these latent actions. Shaded boxes are frozen modules; the queries, the MLP, the Q-Former before alignment, and the LaWAM modules are trained.}
  \label{fig:supp_future_align}
\end{figure*}
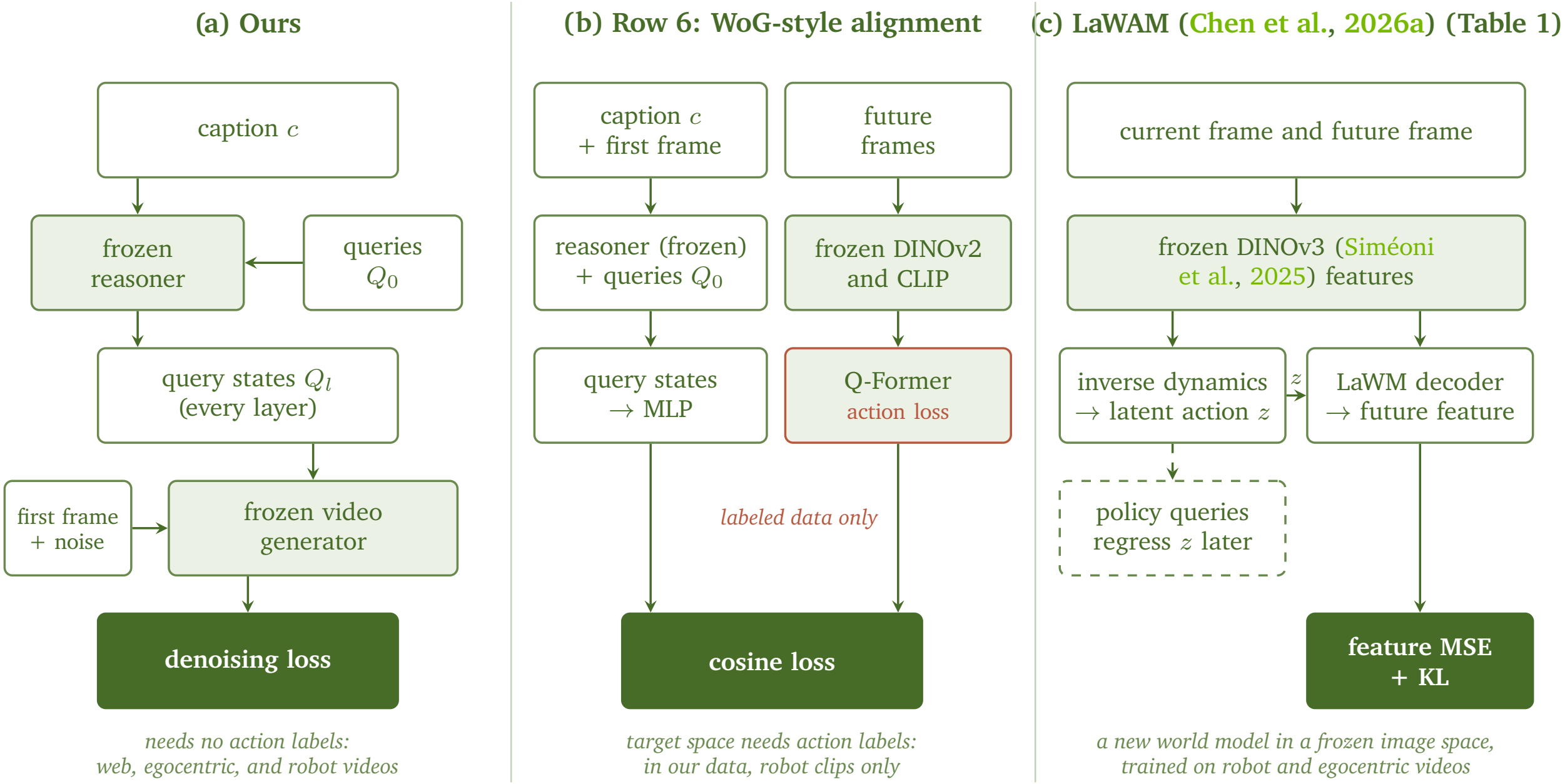

\paragraph{Latent query settings (rows 6 and 7).}
Row 6 replaces the Stage-1 objective with the future alignment of latent world-action models~\citep{su2026world,luo2026beingh07}, adapted from WoG~\citep{su2026world} (\cref{fig:supp_future_align}).
WoG trains in two steps. It first encodes future frames with frozen foundation models (DINOv2~\citep{oquab2024dinov2}, with SigLIP~\citep{zhai2023siglip} in simulation or with a video VAE) and compresses these features with a Q-Former~\citep{li2023blip2} into a low-dimensional condition space that guides its action head. This step is trained through the action loss, so it can only use data with action labels, mainly robot demonstrations. It then freezes this space and trains its vision-language backbone, read out by learnable queries, to predict the conditions of the future frames with a cosine-similarity loss alongside the action loss, so that at test time the policy infers them from the current observation.
{Row 6 adapts both steps. Its condition space distills frozen DINOv2 and CLIP~\citep{radford2021clip} features of the future frames (CLIP in place of SigLIP) with a Q-Former trained through the action loss, and therefore only on the Stage-1 robot clips that come with action labels. Like our Stage~1, its second step then trains only the 256 queries and a small MLP, with the reasoner frozen and without the action loss, to align the query states with these frozen conditions by a cosine-similarity loss on the clips, captions, and schedule of Stage~1, and Stage~2 then adds the action loss as for \method. As in WoG, the reasoner also reads the first frame of each clip, so the queries can predict the future of the current scene.} No video generator is involved. Row 6 therefore differs from \method in what the queries are trained to carry, a compact condition of the future frames instead of everything that the frozen generator needs to render them, and in the data that defines its target space: the conditions can only be learned from data with action labels, whereas Stage~1 of \method learns from web, egocentric, and robot videos without action labels. Table~1 of the main paper compares the full WoG.
Row 7 uses 16, 128, or 512 queries instead of 256.

\paragraph{Stage-1 data (rows 8 to 10).}
Row 8 trains the queries in Stage~1 on 0\%, 20\%, or 50\% of the Stage-1 data.
At 0\%, Stage~1 is skipped, so the queries start from a random initialization and are learned only in Stage~2. The 20\% and 50\% subsets are drawn with the sampling weights of \cref{tab:supp_groups}, and each subset is trained with the same schedule as the full Stage-1 run on all clips.

Row 9 trains Stage~1 only on the web and egocentric clips, and row 10 trains it only on the robot clips without LIBERO-90.
Both subsets keep the relative sampling weights of \cref{tab:supp_groups} and the schedule of the full Stage-1 run.

\paragraph{Stage~2 (rows 11 and 12).}
Row 11 keeps the reasoner frozen during midtraining and post-training, so only the action expert and the queries are trained, and the queries receive their gradients through the frozen reasoner.
Row 12 skips midtraining, so post-training starts directly from the reasoner of Cosmos3-Nano, the queries learned in Stage~1, and a randomly initialized action expert, which is the same initialization that midtraining uses in \method (Sec.~4.1 of the main paper). Rows 13 to 15 are the alternatives to Stage~1 of \cref{sec:supp_s1_controls}, and row 15 also re-tunes the learning rate of post-training.

\subsection{Seed Variance of the Ablations}
\label{sec:supp_ablation_more}

Every entry of Table~4 of the main paper is the mean over three training seeds, and \cref{tab:supp_ablation_more} records the standard deviation of each entry in rows 1 to 12.

\begin{table}[t]
  \caption{\textbf{Seed variance of the ablations}: standard deviation (in points) over the three training seeds behind each entry of rows 1 to 12 of Table~4 of the main paper, with the same row numbers.}
  \label{tab:supp_ablation_more}
  \tablestyle{3pt}{1.05}
  \begin{tabular}{clccc}
    \toprule
    & Variant & LIBERO & LIBERO-Plus & RoboTwin \\
    \midrule
    \circled{1} & Ours & {0.2} & {0.4} & {0.6} \\
    \circled{2} & visual + query + text & {0.4} & {0.7} & {0.9} \\
    \circled{3} & query only & {1.8} & {2.4} & {1.9} \\
    \circled{4} & visual only & {2.1} & {1.7} & {2.6} \\
    \circled{5} & visual + text & {0.4} & {0.9} & {0.8} \\
    \circled{6} & future alignment & {0.8} & {1.0} & {1.1} \\
    \circled{7} & 16/128/512 queries & {0.6/0.3/0.4} & {1.3/0.6/0.7} & {0.9/0.9/0.8} \\
    \circled{8} & 0/20/50\% data & {0.5/0.4/0.4} & {1.1/0.8/0.8} & {0.8/0.6/0.7} \\
    \circled{9} & web + egocentric only & {0.4} & {0.6} & {0.9} \\
    \circled{10} & robot only & {0.6} & {1.2} & {1.5} \\
    \circled{11} & frozen reasoner & {1.2} & {2.3} & {1.6} \\
    \circled{12} & no midtraining & {0.6} & {1.0} & {1.3} \\
    \bottomrule
  \end{tabular}
\end{table}

\subsection{Stage-1 Controls}
\label{sec:supp_s1_controls}

To test whether control benefits from the dynamics of the Stage-1 videos or merely from a better-scaled initialization, we retrain Stage~1 with the same queries, captions, data, and schedule but remove the motion from its targets: \emph{static} repeats the first frame of every clip, and \emph{shuffled frames} permutes the frames of every clip. Both variants then run midtraining and post-training as \method does, with three training seeds on LIBERO and LIBERO-Plus.

\Cref{tab:supp_s1_controls} shows that static and shuffled targets lose most of the gain of Stage~1 over random queries, on the average and on the Robot dimension of LIBERO-Plus, where the advantage of \method concentrates, and they keep at most 37\% of it on LIBERO-Plus (3.3 of 8.9 points with shuffled frames).
Static targets also make the caption uninformative about the target, so they remove caption grounding together with the motion, whereas shuffled frames keep the caption informative but make the target incoherent. Together, the controls show that the full gain needs temporally coherent clips, in line with the motion priors that Sec.~4.3 of the main paper attributes to the gateway.

{An independently tuned baseline without Stage~1 (query learning rates of 2, 5, 10, and 20$\times10^{-5}$ and 1$\times$ or 1.5$\times$ the post-training steps, best of eight settings on LIBERO and on LIBERO-Plus) closes at most 1.1 points of the gain of Stage~1 (8.9 points on LIBERO-Plus and 26.9 on its Robot dimension).} Each variant of row~8 of Table~4 of the main paper runs its own midtraining, after its own Stage~1 except at 0\%, and LIBERO-Plus success increases with the fraction of Stage-1 data (82.6, 86.7, and 89.9\% at 0, 20, and 50\%, against 91.5\% at 100\%). Only at 0\% and 100\% do we repeat these stages with new seeds (lower block of \cref{tab:supp_s1_controls}).

{To compare the gain of Stage~1 with the variation between runs of Stage~1 and midtraining, we repeat Stage~1 with new seeds for the data order, the noise, and the query initialization, followed by its own midtraining, and we repeat the midtraining of the variant without Stage~1. With three training seeds each, the second runs reach 99.0\%, 91.3\%, and 87.6\% (\method) and 94.7\%, 82.9\%, and 61.8\% (without Stage~1) on LIBERO, LIBERO-Plus, and its Robot dimension (lower block of \cref{tab:supp_s1_controls}), and 90.6\% and 86.2\% on RoboTwin~2.0. The gain of Stage~1 thus changes by at most 1.1 points between the two independent runs of these stages (8.9 and 8.4 points on LIBERO-Plus, 26.9 and 25.8 on its Robot dimension, and 4.9 and 4.4 on RoboTwin~2.0), a small fraction of the gain itself.}

Aligning the queries with future-frame features as in WoG (row~6 of Table~4 of the main paper), without the generator, recovers 37\%, 75\%, and 20\% of the gain of Stage~1 on LIBERO, LIBERO-Plus, and RoboTwin~2.0. {A no-Stage-1 policy trained to convergence, with three times the post-training steps and a re-tuned learning rate, reaches 97.6\%, 84.3\%, and 87.0\% on LIBERO, LIBERO-Plus, and RoboTwin~2.0, still 1.5, 7.2, and 3.8 points below \method, including 4.2 points on the six LIBERO-Plus dimensions other than Robot (row~15 of Table~4 of the main paper). On SimplerEnv, the variant without Stage~1 reaches 71.6\%, 76.1\%, and 70.2\% on WidowX and in Google VM and VA (the three tasks of Table~1 of the main paper), 7.6 to 8.3 points below \method, and 72.9\%, 77.0\%, and 71.4\% when trained to convergence, still 6.5 to 7.0 points below the policy with Stage~1.}

{Averaged over the 256 queries, the cosine similarity of $Q_0$ to its Stage-1 values is 0.94 after midtraining and 0.93 after post-training, against 0.02 between two random initializations, so Stage~2 keeps the queries close to the values that Stage~1 learned through the generator.}

{Two further controls (rows~13 and~14 of Table~4 of the main paper) test whether the gateway matters or any adaptation through the generator would do. First, instead of the queries, we train LoRA adapters with the same 1.05M parameters on the reasoner through the original text pathway of the generator, with the data, loss, and schedule of Stage~1, and train the policy on the visual and text states of the adapted reasoner, as in row~5 of Table~4 of the main paper. It reaches 96.6\%, 85.6\%, and 87.2\% on LIBERO, LIBERO-Plus, and RoboTwin~2.0, against 94.7\%, 82.8\%, and 85.5\% without the adaptation and 99.1\%, 91.5\%, and 90.8\% for \method. Second, we skip Stage~1 and instead add the loss of the frozen generator on the query states to midtraining (weight 0.1), as InternVLA-A1.5 does during policy training. This co-training reaches 97.8\%, 87.1\%, and 88.0\% at 2.4$\times$ the GPU-hours of midtraining. Both alternatives thus recover at most about half of the gain of Stage~1 on LIBERO-Plus and RoboTwin~2.0.}

{Policy success also tracks how well each gateway conditions the generator. For 11 Stage-1 settings, \cref{tab:supp_fidelity} lists the robot FVD of the frozen generator conditioned through the gateway on the robot cases of the test set (\cref{sec:supp_testset}) next to the LIBERO-Plus success of the resulting policy. Lower FVD goes with higher success (Spearman $\rho=0.90$ between $-$FVD and success), although the robot-only gateway renders robot clips about as well as \method and still trails it by 2.6 points, so video quality alone does not determine the success of the policy.}

\begin{table}[tp]
  \caption{\textbf{Gateway video quality and policy success}: robot FVD of the frozen generator conditioned through the Stage-1 gateway of each setting on the 40 robot cases of the test set, and LIBERO-Plus success of the resulting policy (\%, mean over three training seeds).}
  \label{tab:supp_fidelity}
  \tablestyle{4pt}{1.1}
  \begin{tabular}{lcc}
    \toprule
    Stage-1 setting & Robot FVD$\downarrow$ & LIBERO-Plus \\
    \midrule
    \oursrow Ours: all data, 256 queries & 1133 & 91.5 \\
    50\% of the data & {1176} & 89.9 \\
    20\% of the data & {1268} & 86.7 \\
    Web and egocentric only & {1349} & 87.5 \\
    Robot only & {1141} & 88.9 \\
    16 queries & {1412} & 71.0 \\
    128 queries & {1150} & 90.7 \\
    512 queries & {1128} & 91.2 \\
    Static targets & {1497} & {84.7} \\
    Shuffled frames & {1462} & {85.9} \\
    Random queries (no Stage~1) & {1578} & 82.6 \\
    \bottomrule
  \end{tabular}
\end{table}

\Cref{tab:supp_ablation_dims} splits LIBERO-Plus into its dimensions for the main ablation rows. The Robot dimension rises from 61.2 without Stage~1 to 88.1 with it, and skipping midtraining keeps 86.0, so the robustness to perturbed robot initial states is tied to Stage~1 rather than to the robot data of midtraining.

{Rows~9 and~10 split the gain on the Robot dimension by the source of the Stage-1 clips: Stage~1 on the robot clips alone reaches 84.9\% on it, and on the web and egocentric clips alone 74.3\%, against 61.2\% without Stage~1 and 88.1\% with all clips (\cref{tab:supp_ablation_dims}). The robot clips thus account for most of this gain, as the explanation below expects.}

{To test whether this robustness comes from ignoring the robot state, we post-train \method and the variant without Stage~1 without the robot-state token, with three seeds each. On the Robot dimension, they reach 87.5\% and 62.4\% (88.1\% and 61.2\% with the token), so the gain of Stage~1 does not come from a weaker reliance on the robot state.} A likely explanation is that the robot clips of Stage~1 show the described motions from many arm poses, so the query states encode where a motion leads rather than how it starts. {To test this explanation, we classify the failed episodes on the Robot dimension. Without Stage~1, 64\% of the failures retrace the demonstrated motion from the perturbed start and miss the object, against 31\% with Stage~1, and a linear probe on the query states predicts the displacement from the end effector to the target object with $R^2$ of 0.71 with Stage~1 and 0.38 without it.}

\begin{table}[t]
  \caption{\textbf{Stage-1 controls}: success rates (\%), each the mean over three training seeds. Robot: the perturbed-robot-initial-state dimension of LIBERO-Plus. Lower block: a second, independent run of Stage~1 (where used) and midtraining.}
  \label{tab:supp_s1_controls}
  \tablestyle{4pt}{1.1}
  \begin{tabular}{lccc}
    \toprule
    Stage-1 variant & LIBERO & LIBERO-Plus & Robot \\
    \midrule
    \oursrow Ours (videos) & 99.1 & 91.5 & 88.1 \\
    Static & {95.6} & {84.7} & {66.3} \\
    Shuffled frames & {96.2} & {85.9} & {69.8} \\
    No Stage~1 (row 8, 0\%) & 94.5 & 82.6 & {61.2} \\
    \quad tuned & {95.0} & {83.3} & {62.3} \\
    No Stage~1, 3$\times$, tuned (row 15) & {97.6} & {84.3} & {63.0} \\
    LoRA text pathway (row 13) & {96.6} & {85.6} & {68.3} \\
    Co-training, no Stage~1 (row 14) & {97.8} & {87.1} & {72.9} \\
    \midrule
    \multicolumn{4}{l}{\textit{Repeated with new seeds}} \\
    \oursrow Ours (videos) & {99.0} & {91.3} & {87.6} \\
    No Stage~1 (row 8, 0\%) & {94.7} & {82.9} & {61.8} \\
    \bottomrule
  \end{tabular}
\end{table}

\begin{table*}[t]
  \caption{\textbf{LIBERO-Plus dimensions of the main ablation rows} (Table~4 of the main paper): success rates (\%), each the mean over three training seeds.}
  \label{tab:supp_ablation_dims}
  \tablestyle{6pt}{1.1}
  \begin{tabular}{clcccccccc}
    \toprule
    & Variant & Camera & Robot & Language & Light & Background & Noise & Layout & Avg. \\
    \midrule
    \oursrow \circled{1} & Ours & 91.0 & 88.1 & 93.5 & 93.2 & 95.7 & 93.1 & 85.8 & 91.5 \\
    \circled{5} & visual + text & {85.2} & {58.9} & {84.1} & {92.6} & {90.2} & {88.3} & {80.1} & 82.8 \\
    \circled{6} & future alignment & {90.0} & {79.3} & {90.7} & {94.1} & {94.7} & {92.2} & {84.0} & 89.3 \\
    \circled{8} & 0\% data & {86.0} & {61.2} & {82.9} & {91.7} & {89.5} & {87.6} & {79.3} & 82.6 \\
    \circled{9} & web + egocentric only & {89.6} & {74.3} & {90.1} & {92.4} & {94.1} & {91.6} & {80.4} & 87.5 \\
    \circled{10} & robot only & {89.9} & {84.9} & {90.8} & {92.6} & {94.0} & {91.9} & {78.2} & 88.9 \\
    \circled{11} & frozen reasoner & {55.8} & {40.3} & {63.1} & {72.6} & {70.4} & {66.2} & {58.6} & 61.0 \\
    \circled{12} & no midtraining & {90.2} & {86.0} & {92.1} & {92.4} & {94.3} & {92.0} & {81.6} & 89.8 \\
    \bottomrule
  \end{tabular}
\end{table*}

\paragraph{Generator without pretraining.}
{To test whether the gain needs the pretrained priors of the world model or only the video-denoising task on our clips, we repeat Stage~1 through a generator of the same architecture without pretraining. A frozen generator with random weights would give the queries no informative gradient, so this generator starts from a random initialization and is trained jointly with 256 new queries on the clips, captions, and loss of Stage~1 with the schedule of the full Stage-1 run. Only the pretrained weights of the generator are missing. To avoid a new midtraining run, we post-train its queries on LIBERO-Plus directly from the reasoner of Cosmos3-Nano as in row~12 of Table~4 of the main paper, and we post-train random queries in the same way, each with three training seeds.}

{\Cref{tab:supp_untrained_gen} shows that the queries trained through the generator without pretraining reach 83.1\% on LIBERO-Plus against 81.0\% for random queries and 89.8\% for the Stage-1 queries of row~12. They therefore recover only 2.1 of the 8.8 points, about a quarter of the gain of Stage~1. Within the Stage-1 schedule, this generator renders the 40 robot test cases through its own queries with an FVD of 1764, which is worse than the 1487 of the pretrained generator prompted with text alone (\emph{Text (native)}, \cref{tab:supp_gateway_stats}) and far from its 1133 through the gateway. Its queries recover 4.7 of the 10.4 points on the Language dimension and only 4.9 of the 27.4 points on the Robot dimension, so the diversity of the captions can explain part of the gain on Language, whereas the gain on Robot depends on the pretrained generator. In total, the pretrained priors of the world model account for about three quarters of the gain of Stage~1 and for most of its gain on the perturbed robot initial states of LIBERO-Plus. This agrees with row~6, whose targets come from pretrained image encoders and which recovers 75\% of the gain on LIBERO-Plus after midtraining: the gain follows pretrained priors about the future, and the motion priors of the world model transfer best.}

\begin{table*}[t]
  \caption{\textbf{Stage~1 through a generator without pretraining}: LIBERO-Plus success rates (\%) after post-training without midtraining, each the mean over three training seeds. Without pretraining: the generator starts from a random initialization and is trained jointly with the queries on the clips, captions, loss, and schedule of Stage~1. Pretrained: the frozen generator of Cosmos3-Nano, as in row~12 of Table~4 of the main paper.}
  \label{tab:supp_untrained_gen}
  \tablestyle{6pt}{1.1}
  \begin{tabular}{lcccccccc}
    \toprule
    Queries & Camera & Robot & Language & Light & Background & Noise & Layout & Avg. \\
    \midrule
    Random, no Stage~1 & {85.1} & {58.6} & {81.7} & {91.0} & {88.4} & {86.6} & {75.9} & {81.0} \\
    Stage~1, generator without pretraining & {86.2} & {63.5} & {86.4} & {91.3} & {89.6} & {87.5} & {77.0} & {83.1} \\
    \oursrow Stage~1, pretrained generator (row~12) & {90.2} & {86.0} & {92.1} & {92.4} & {94.3} & {92.0} & {81.6} & 89.8 \\
    \bottomrule
  \end{tabular}
\end{table*}

\subsection{Tuned and Stock-Backbone Controls}
\label{sec:supp_tuned_controls}

{To test whether the control without the gateway is under-tuned, we sweep the post-training of row~5 of Table~4 of the main paper (the expert reads the visual and text states of the Cosmos3-Nano reasoner, without queries), starting from its midtrained checkpoint. The sweep covers reasoner learning rates of $1$ and $2{\times}10^{-5}$, expert learning rates of $5{\times}10^{-5}$ and $10^{-4}$, and 1$\times$ or 1.5$\times$ the post-training steps. \Cref{tab:supp_tuned_controls} reports the best of these eight settings on LIBERO and on LIBERO-Plus and, on RoboTwin~2.0, the better of the default setting and the setting that is best on LIBERO-Plus, each with three training seeds. Choosing the best setting on the test benchmarks favors the control.}

{Tuning lifts row~5 to 95.9\% on LIBERO, above $\pi_0$ (94.2\%) and below the other published VLAs of Table~1 of the main paper. These VLAs start from their own robot pretraining. Tuned row~5 remains 7.6 points below \method on LIBERO-Plus, 27.7 points below it on its Robot dimension, and 4.4 points below it on RoboTwin~2.0.}

\begin{table}[t]
  \caption{\textbf{Tuned control without the gateway}: success rates (\%), each the mean over three training seeds, for the best of eight post-training settings on LIBERO and on LIBERO-Plus; on RoboTwin, the better of the default setting and the setting that is best on LIBERO-Plus. Robot: the perturbed-robot-initial-state dimension of LIBERO-Plus; RoboTwin: the mean success rate over both the clean and the randomized scenes.}
  \label{tab:supp_tuned_controls}
  \tablestyle{2.5pt}{1.1}
  \begin{tabular}{lcccc}
    \toprule
    Policy & LIBERO & LIBERO-Plus & Robot & RoboTwin \\
    \midrule
    Row 5 (visual + text) & 94.7 & 82.8 & {58.9} & 85.5 \\
    \quad tuned & {95.9} & {83.9} & {60.4} & {86.4} \\
    \oursrow \textbf{Ours} & 99.1 & 91.5 & 88.1 & 90.8 \\
    \bottomrule
  \end{tabular}
\end{table}

\paragraph{Stock backbone.}
Among the external models, only the base WAM shares our midtraining data (\cref{sec:supp_matched}), and it keeps its reasoner frozen. Our reasoner comes from the official base checkpoint of Cosmos3-Nano and inherits the Qwen3-VL-8B architecture, but we do not assume that its weights equal the released Qwen3-VL-8B checkpoint (\cref{sec:supp_params}).
{A reasoner that is a weaker backbone for control than the released Qwen3-VL-8B~\citep{bai2025qwen3} would inflate the gain of the gateway over the controls of Table~4 of the main paper. To test this, we build a conventional VLA on the released weights. Its action expert has the architecture of \method and reads the visual and text states of every layer ($C_l=[V_l;T_l]$) as in row~5, so it attends to all prompt tokens and uses no queries. To avoid a new midtraining run, this control skips midtraining as row~12 does. We compare it with two policies trained the same way: row~5 without midtraining reads the same states of the Cosmos3-Nano reasoner, and row~12 is \method without midtraining. All three start from a randomly initialized expert and post-train with the default recipe on the data of \cref{tab:supp_posttrain}, with three training seeds on LIBERO, LIBERO-Plus, and SimplerEnv, under the evaluation protocols of \cref{sec:supp_protocols}.}

{\Cref{tab:supp_stock_vlm} shows that the backbone does not explain this gain. The controls on the released Qwen3-VL-8B and on the Cosmos3-Nano reasoner differ by at most 1.0 points on every benchmark average, within the seed variation of both (standard deviations of 0.5 to 2.4 points). Row~12 exceeds both by 3.9 to 4.9 points on LIBERO, 8.6 to 8.7 points on LIBERO-Plus, 29.4 to 30.1 points on its Robot dimension, and 7.1 to 8.1 points on SimplerEnv. These gaps are close to those with midtraining (4.4, 8.7, and 29.2 points over row~5, and 7.6 to 8.3 points on SimplerEnv over row~8; \cref{sec:supp_s1_controls}), and tuning lifts row~5 by at most 1.2 points on the benchmark averages (\cref{tab:supp_tuned_controls}).}
Rows~2 and~5 also show that routing the instruction only through the queries does not weaken the controls. Row~5 gives the expert the text states without queries and performs on par with the random queries of row~8 (94.7 \vs 94.5\% on LIBERO and 82.8 \vs 82.6\% on LIBERO-Plus), and adding the text states to \method brings no gain (row~2).

\begin{table*}[t]
  \caption{\textbf{Control with a stock backbone}: success rates (\%), each the mean over three training seeds. In the upper block, every policy skips midtraining and post-trains with the default recipe from a randomly initialized expert. Stock VLA: the expert reads the visual and text states of the released Qwen3-VL-8B; row~5: the same states of the Cosmos3-Nano reasoner; row~12 and Ours: \method. VM and VA: Google Robot visual matching and variant aggregation over the three tasks of Table~1 of the main paper.}
  \label{tab:supp_stock_vlm}
  \tablestyle{3.6pt}{1.1}
  \begin{adjustbox}{max width=\textwidth}%
  \begin{tabular}{llcccccccccccc}
    \toprule
    & & & \multicolumn{8}{c}{LIBERO-Plus} & \multicolumn{3}{c}{SimplerEnv} \\
    \cmidrule(lr){4-11}\cmidrule(l){12-14}
    Policy & Reasoner & LIBERO & Camera & Robot & Language & Light & Background & Noise & Layout & Avg. & WidowX & VM & VA \\
    \midrule
    \grouprow{14}{Without midtraining}
    Stock VLA & Qwen3-VL-8B & 94.0 & 84.8 & 55.9 & 83.7 & 91.6 & 89.3 & 87.1 & 76.0 & 81.2 & 68.0 & 73.9 & 67.3 \\
    \circled{5} visual + text & Cosmos3-Nano & 93.0 & 84.8 & 56.6 & 82.5 & 91.8 & 88.0 & 88.1 & 76.0 & 81.1 & 68.1 & 73.5 & 66.7 \\
    \oursrow \circled{12} \textbf{Ours} & Cosmos3-Nano & 97.9 & {90.2} & {86.0} & {92.1} & {92.4} & {94.3} & {92.0} & {81.6} & 89.8 & 76.1 & 81.5 & 74.4 \\
    \grouprow{14}{With midtraining (Table~1 of the main paper)}
    \oursrow \textbf{Ours} & Cosmos3-Nano & 99.1 & 91.0 & 88.1 & 93.5 & 93.2 & 95.7 & 93.1 & 85.8 & 91.5 & 79.9 & 83.7 & 77.9 \\
    \bottomrule
  \end{tabular}\end{adjustbox}
\end{table*}

\section{Benchmarks and Evaluation Protocols}
\label{sec:supp_eval}

\subsection{Benchmarks}
\label{sec:supp_benchmarks}

\paragraph{LIBERO.}
LIBERO~\citep{liu2023libero} evaluates language-conditioned manipulation with a simulated Franka Panda arm.
Its four suites contain 10 tasks each and vary the spatial layout (Spatial), the objects (Object), and the goals (Goal) of the tasks, whereas Long (LIBERO-10) contains long-horizon tasks that chain several subtasks.
Spatial places the same objects in different layouts, Object asks the robot to pick different objects in the same scene, and Goal asks for different goals with the same objects and layout.
Each task comes with 50 human-teleoperated demonstrations, and a separate set of 90 tasks (LIBERO-90) is also available for training, which our Stage-1 data and midtraining use (\cref{sec:supp_composition,sec:supp_midtrain}).
A trial succeeds when the goal predicate of the task holds within the step limit.

\paragraph{LIBERO-Plus.}
LIBERO-Plus~\citep{liberoplus2025} tests the robustness of LIBERO policies with 10,030 perturbed tasks.
The perturbations cover seven dimensions: camera viewpoint, robot initial state, language instruction, lighting, background texture, sensor noise, and object layout.
They are applied to the 40 tasks of the four LIBERO suites, and the benchmark reports the success rate in each dimension, so it shows which factor a policy is sensitive to rather than only its average success over all perturbations.

\paragraph{SimplerEnv.}
SimplerEnv~\citep{li2024simplerenv} evaluates policies trained on real-robot data in simulated counterparts of real setups.
It covers the WidowX setup of BridgeData~V2~\citep{walke2023bridgedata} under visual matching and the Google Robot setup of RT-1~\citep{brohan2022rt} under visual matching (VM) and variant aggregation (VA), which aggregates the results over scene variations such as backgrounds, lighting, and distractors.
The WidowX tasks put a spoon on a towel, put a carrot on a plate, stack a green block on a yellow block, and put an eggplant into a basket.
The Google Robot tasks pick a coke can, move an object near another, open or close a drawer, and open the top drawer and place an apple into it, the last being the long-horizon task.
Visual matching overlays real backgrounds on the simulated scene to reduce the visual gap to the real setups, so success in SimplerEnv correlates with real-robot success.

\paragraph{RoboTwin~2.0.}
RoboTwin~2.0~\citep{chen2025robotwin2} evaluates bimanual manipulation in simulation.
Its 50 dual-arm tasks range from single-object grasping and placing to handovers between the arms, stacking, and articulated objects such as a laptop and a microwave.
It provides clean scenes and domain-randomized scenes with cluttered tables, varied backgrounds and lighting, and different table heights, so the randomized setting measures robustness to visual distractors.

\paragraph{RoboDojo.}
RoboDojo~\citep{chen2026robodojo} evaluates bimanual manipulation with ARX X5 arms in Isaac Sim.
Its 42 base tasks span five capability dimensions: generalization (12 tasks), precision (8), long horizon (8), memory (6), and open tasks (8).
The open tasks follow dynamic instructions zero-shot and have no training demonstrations.
Each generalization task also has a randomized variant with new object instances, clutter, backgrounds, and lighting.

\subsection{Evaluation Protocols}
\label{sec:supp_protocols}

\paragraph{LIBERO.}
Four suites of 10 tasks, each evaluated from the 50 standard initial states (2,000 episodes per replicate), with {two} replicates that differ in the flow noise; we report the mean success rate over the replicates.

\paragraph{LIBERO-Plus.}
We run each of the 10,030 tasks of the released task classification once (camera 1,599, robot 1,550, language 1,537, light 1,142, background 1,076, noise 1,601, and layout 1,525 tasks) and report the success rate of each dimension and, as Avg., their mean; the benchmark's task-weighted total is 91.2\% for \method.
We also evaluate the reproduced baselines on all 10,030 tasks.
For X-VLA and LingBot-VA, we raise the episode limit to 800 steps, which favors them: with the official horizon, their task-weighted totals are 1.8 and 2.3 points lower (79.7\% and 69.3\%) than with 800 steps (81.5\% and 71.6\%).

\paragraph{SimplerEnv.}
We follow the StarVLA protocol~\citep{starvla2026}.
The WidowX tasks (visual matching) are putting the spoon on the towel, the carrot on the plate, and the eggplant in the basket, and stacking the green block on the yellow block.
\method runs each WidowX task in 8 runs of 24 episodes (192 trials per task) with the official step limit of 60 steps (120 for the eggplant task).
The Google Robot tasks, under visual matching and variant aggregation, are picking the coke can, moving near, opening or closing the drawer, and putting the apple into the drawer.

For every baseline that we reproduce, we train three seeds and average each over {four to eight} evaluation seeds, because their rollouts vary strongly between seeds.
In \cref{tab:simpler}, their Google Robot averages cover the first three tasks and leave out the apple task, except for Cosmos3-Nano, whose averages cover all four tasks as ours do. Table~1 of the main paper and \cref{tab:supp_simpler3} average the first three tasks for every row that reports them.
We relax the step limits of these baselines but not ours: their WidowX episodes last 120 steps on every task, and those of Cosmos3-Nano last three times the official limit. {Fast-WAM and Motus also execute 4 of their 8 predicted actions per query, which worked better than their official 8 in our reproduction.}
Cosmos3-Nano is midtrained on the same robot data as \method (\cref{sec:supp_midtrain}) before its post-training.
Its reasoner stays frozen, whereas \method fine-tunes its reasoner.

X-VLA reports 95.8\% on WidowX without a step limit and with its best seed, so we reproduce its WidowX results under our protocol. {Under the protocol of X-VLA, without a step limit and with the best of three evaluation seeds, \method reaches 95.6\% on WidowX.}
To validate the harness, we evaluate released checkpoints with their official settings and reproduce their published averages within {1.0} points (\cref{tab:supp_harness_check}). Under the official WidowX step limit, the released X-VLA checkpoint reaches {73.6\%} over three evaluation seeds, close to our reproduction (74.3\%).

\begin{table}[t]
  \caption{\textbf{Harness check}: published results and our evaluation of the released checkpoints with their official settings (\%). Google VM and VA: four-task averages that include the apple task, as in the per-task results of \cref{tab:simpler}.}
  \label{tab:supp_harness_check}
  \tablestyle{4pt}{1.1}
  \begin{tabular}{llcc}
    \toprule
    Model & Setting & Published & Our harness \\
    \midrule
    X-VLA & Google VM & 80.4 & {79.6} \\
    X-VLA & Google VA & 75.7 & {75.1} \\
    Xiaomi-Robotics-0 & Google VM & 85.5 & {84.9} \\
    Xiaomi-Robotics-0 & Google VA & 74.7 & {74.2} \\
    InternVLA-A1.5 & WidowX & 80.8 & {79.9} \\
    X-VLA & WidowX, no limit & 95.8 & {94.8} \\
    InternVLA-A1.5 & RoboTwin, own setup & 93.3/93.0 & {93.0/92.7} \\
    \bottomrule
  \end{tabular}
\end{table}
No SimplerEnv success rate counts an episode as successful at an intermediate step, and these baselines run in a common benchmark harness with their own inference code.

\paragraph{RoboTwin~2.0.}
\method is evaluated on all 50 tasks with 100 trials per task in each setting (\cref{tab:supp_robotwin_tasks}).
We run \method and every method that we reproduce or re-evaluate on SAPIEN 3.0.3, while the rows taken from publications keep their reported results (\cref{sec:supp_sources}).
For AHA-WAM, we re-evaluate the released checkpoints of its three training seeds and report their mean.
For \cref{tab:supp_robotwin_c2r}, we retrain Motus on the 50 clean-scene demonstrations of each task and evaluate it with 100 trials per task in each setting, using the same simulator and evaluation seeds as \method. Every policy that we train on RoboTwin~2.0 uses the official demonstrations: 50 clean and 500 randomized per task for \cref{tab:robotwin}, and the 50 clean ones for \cref{tab:supp_robotwin_c2r}. 

\paragraph{Simulator version.}
RoboTwin~2.0 runs on the SAPIEN simulator, and we use its release 3.0.3 because it runs more stably than the beta release 3.0.0b1.
Published results may come from another simulator version, so a method that we re-evaluate can score below its published result.
For example, InternVLA-A1.5 reports 93.3\% and 93.0\% under its own setup and reaches 91.4\% and 90.4\% in our evaluation. {Under its own simulator release (3.0.0b1), where we evaluate both methods in our harness, \method reaches 92.8\% and 92.5\%, within 0.2 points of the 93.0\% and 92.7\% that InternVLA-A1.5, the best method on SAPIEN 3.0.3 (\cref{tab:robotwin}), reaches there (\cref{tab:supp_harness_check}).}
{With the simulator release of its own setup, our harness reproduces its published results within 0.3 points (93.0\% and 92.7\%; \cref{tab:supp_harness_check}), so the drop comes from the simulator version rather than from the evaluation harness.}

\paragraph{RoboDojo.}
We follow the official episode counts, step limits, and summarizer.
Like the 30 baselines, \method is post-trained on the official simulation demonstrations, which cover 34 of the 42 base tasks: the randomized variants of the generalization tasks and the eight open tasks have none, and the open tasks are zero-shot by design.
The step limit of each task with demonstrations is 1.2 times the 90th-percentile length of its demonstrations.

For each evaluation seed, every generalization task runs 25 base and 25 randomized episodes and every other task runs 50 episodes (2,100 episodes), on the public layouts that the seed selects.
An episode ends as a success at the first step at which all staged checks pass and as a failure at the per-task step limit, and a failed episode earns a partial process score on tasks that define one.
The success rate (SR) and the score are averaged within each dimension and then over the five dimensions of the benchmark.

The policy receives the three 480$\times$640 camera views resized to 256$\times$320, the end-effector state, and the instruction, predicts a chunk of 16 actions with 10 Euler steps, and executes the first 12 (0.48\,s).
We evaluate the final checkpoint without checkpoint selection under evaluation seeds 0 and 1 and report the mean and standard deviation across these two evaluation seeds, which both cover all 42 tasks.

Our runs use the public layouts of the primary leaderboard setting in Isaac Sim on our own GPU nodes rather than the official online evaluation system.
Their renders are about 12\% brighter than the official ones, and in an open-loop probe this changes the predicted actions by at most 0.03\,mm, so we apply no correction.

\subsection{Sources of Baseline Numbers}
\label{sec:supp_sources}

By default, baseline numbers are taken from the publications. When a method does not report a benchmark, we take the published results that the vla-eval leaderboard~\citep{choi2026vlaeval} lists for it and reproduce it ourselves when none exist; the exceptions below reproduce or re-evaluate some published results so that the compared methods share a simulator release or a training set ($^*$ in each table; $^\dagger$ in \cref{tab:robotwin} marks released checkpoints that we only re-evaluate). The individual sources are as follows.
On LIBERO, $\pi_0$ is taken from OpenVLA-OFT~\citep{kim2025fine}, $\pi_{0.5}$ from the openpi LIBERO results, and DiT4DiT and LaWAM from Table~1 of their papers~\citep{ma2026dit4dit,chen2026lawam}. The OpenVLA baseline of the main paper is its fine-tuned variant OpenVLA-OFT~\citep{kim2025openvla,kim2025fine}.

On LIBERO-Plus, $\pi_0$ is the reproduction by ACoT-VLA~\citep{acotvla2026} from its official checkpoint, $\pi_{0.5}$ is the openpi checkpoint post-trained on the LIBERO-Plus training set and released as pi05-libero-plus-targeted by Alakazam Studios, as listed on the LIBERO-Plus leaderboard~\citep{liberoplus2025}, OpenVLA-OFT is the variant post-trained by the benchmark authors~\citep{liberoplus2025}, StarVLA-$\alpha$ is its default specialist (Table~17 of~\citep{ye2026starvla}), VLA-Adapter is the published result listed by the leaderboard, Cosmos Policy is the evaluation of its official checkpoint by Zhang \etal~\citep{zhang2026robust}, Being-H0.7 is as reported by Qwen-RobotManip~\citep{qwenrobotmanip2026}, 3DVLA is applied to $\pi_{0.5}$, ImageWAM uses its 9B backbone, and X-VLA and Xiaomi-Robotics-0 are fine-tuned on the LIBERO-Plus training set and evaluated with our protocol, as \method is.
We also reproduce the LIBERO-Plus results of Motus, Fast-WAM, LingBot-VA, and LaWAM with the same protocol. For X-VLA and LingBot-VA, we raise the episode limit of this protocol to 800 steps (\cref{sec:supp_protocols}).
Zhang \etal~\citep{zhang2026robust} also evaluate X-VLA and Fast-WAM, but zero-shot from their LIBERO checkpoints, and our reproductions with LIBERO-Plus training reach higher averages.
Every LIBERO-Plus Avg.\ is the unweighted mean of the seven dimensions, which can differ from the task-weighted totals that some sources print.
The rows of $\pi_0$, StarVLA-$\alpha$, Cosmos Policy, and ImageWAM are zero-shot evaluations of LIBERO checkpoints (marked $^\circ$ in \cref{tab:liberoplus}), whereas \method, $\pi_{0.5}$, OpenVLA-OFT, Being-H0.7, and the rows that we reproduce are trained on the LIBERO-Plus training set; the other rows follow their sources.

On SimplerEnv, the results of $\pi_0$ are as compiled by Xiaomi-Robotics-0~\citep{xiaomirobotics2026} (its Table~5 and Appendix~B), those of $\pi_{0.5}$ are the specialist averages reported by StarVLA-$\alpha$~\citep{ye2026starvla} (its Table~1), and those of OpenVLA-OFT are the published results listed by the vla-eval leaderboard~\citep{choi2026vlaeval}.
The WidowX results of X-VLA (which reports 95.8\% under its own setup) and all results of Cosmos3-Nano are our reproductions under the protocol of \cref{sec:supp_protocols}.
Motus, Fast-WAM, LingBot-VA, Cosmos Policy, and LaWAM report no SimplerEnv results, and InternVLA-A1.5 reports only WidowX, so we reproduce their missing SimplerEnv results under the same protocol.  {For each of these reproductions, we start from its released recipe and tune three of its hyperparameters on SimplerEnv: the learning rate, the number of steps, and the number of executed actions per query. Cosmos3-Nano instead follows the default recipe (\cref{sec:supp_train_s2}). Table~1 of the main paper and \cref{tab:simpler,tab:supp_simpler3} report the tuned results. Tuned this way, Motus, Fast-WAM, LingBot-VA, and Cosmos Policy trail LaWAM only slightly, with Cosmos Policy a little ahead of Motus, and every reproduced WAM stays below \method. We will release the configurations, training logs, and learning curves of all reproduced baselines.}
World Guidance (WoG)~\citep{su2026world} reports only SimplerEnv in simulation, so we evaluate it ourselves on LIBERO, LIBERO-Plus, and RoboTwin~2.0 under our protocols of \cref{sec:supp_protocols}.

On RoboTwin~2.0, the rows of $\pi_0$, $\pi_{0.5}$, ABot-M0, LingBot-VLA, UWM, and GigaWorld-Policy in \cref{tab:robotwin} are published values as compiled by Efficient-WAM~\citep{efficientwam2026}, which also gives its own result, and its Motus row gives the published results of Motus (we retrain Motus for \cref{tab:supp_robotwin_c2r}).
StarVLA-$\alpha$ gives the results of its default 4B specialist (Table~1 of~\citep{ye2026starvla}): trained on clean and randomized scenes in \cref{tab:robotwin}, and on clean scenes in \cref{tab:supp_robotwin_c2r}, where it reports no randomized-scene result.
Being-H0.7~\citep{luo2026beingh07} is not open-sourced, so its RoboTwin~2.0 row also gives its published results rather than a reproduction.

For \cref{tab:robotwin}, we re-evaluate InternVLA-A1.5, AHA-WAM, Fast-WAM, and LingBot-VA on SAPIEN 3.0.3 (\cref{sec:supp_protocols}), we reproduce LaWAM on it, and we train and evaluate DiT4DiT and WoG ourselves.
{We re-evaluate every method whose released checkpoints cover both settings, so that the strongest open methods share one simulator, and the rows without $^*$ or $^\dagger$ in \cref{tab:robotwin} keep their published values.}
Xiaomi-Robotics-0, OpenVLA-OFT, Diffusion Policy, and Cosmos Policy have no published result with clean and randomized training, so we reproduce them in this setting on SAPIEN 3.0.3.
We also reproduce X-VLA with the same protocol, and our reproduction exceeds the 72.8\% that Motus~\citep{bi2025motus} reports for it in both settings.
Cosmos3-Nano reports no RoboTwin~2.0 results, so its rows in \cref{tab:robotwin,tab:supp_robotwin_c2r} are our own evaluations.
\Cref{tab:supp_robotwin_c2r} trains every policy on clean-scene demonstrations only.

On RoboDojo, all baseline results are those of the benchmark paper~\citep{chen2026robodojo}, whose authors train every baseline on the benchmark's simulation demonstrations and evaluate most of them over three training seeds.
Across all benchmarks, every Cosmos3-Nano row is our own reproduction.
{As a check of our training pipelines, the LIBERO-Plus-trained reproductions of Motus, Fast-WAM, LingBot-VA, and LaWAM reach 97.1, 97.2, 97.5, and 98.0\% on the four standard LIBERO suites, within 1.0 points of the published 97.7, 97.6, 98.5, and 98.6\% on the same suites.}

\section{Full Benchmark Results}
\label{sec:supp_results}

Table~1 of the main paper summarizes representative methods; this section gives the full comparison on each simulation benchmark, with all baselines and the success rate of every suite, perturbation dimension, or task.
\Cref{sec:supp_eval} describes the protocols and the source of every baseline number.
\Cref{tab:supp_seed_std} gives the standard deviation over the three training seeds of every benchmark-level result of \method in Table~1 of the main paper.

\begin{figure*}[t]
  \centering
  \includegraphics[width=0.97\textwidth]{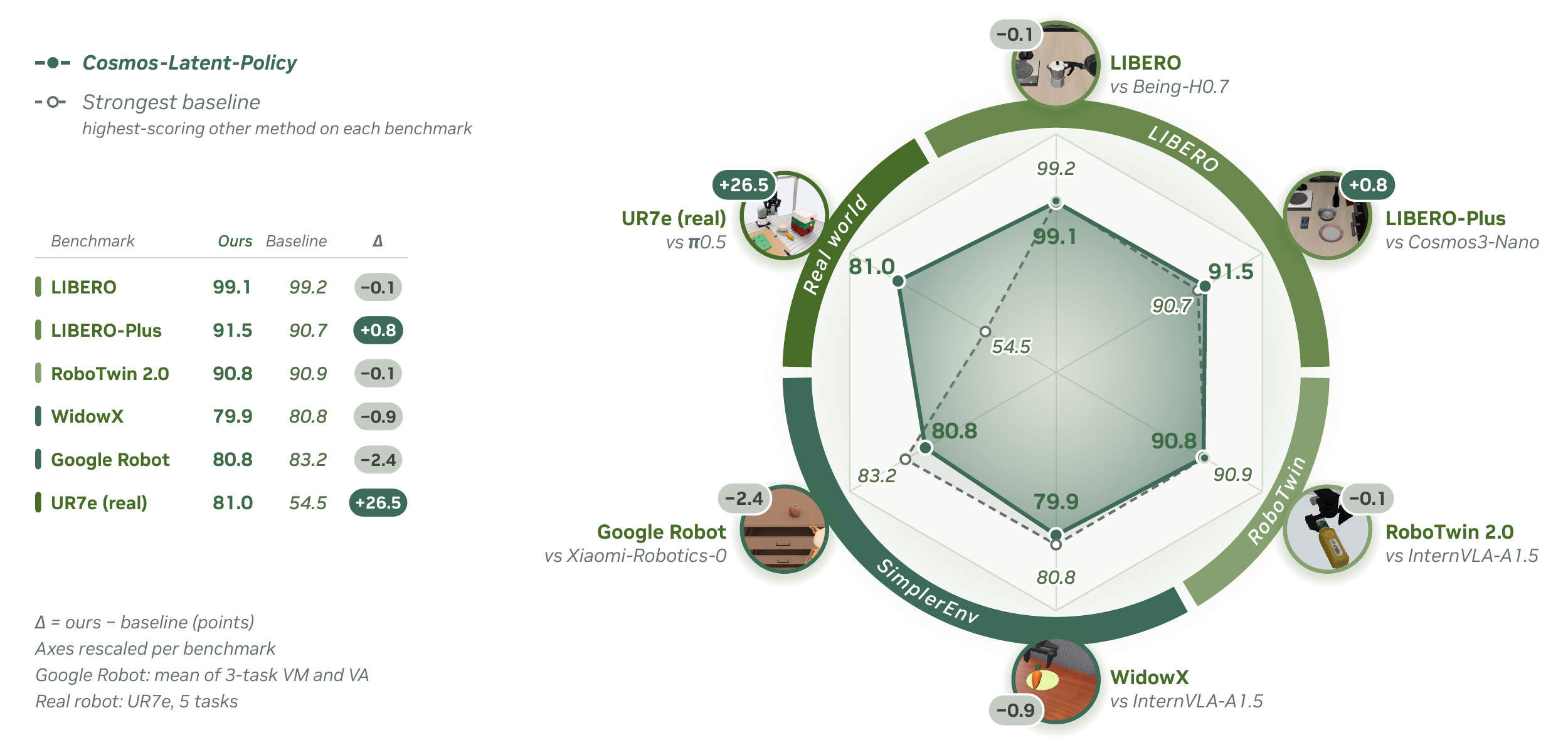}
  \caption{\textbf{\method \vs the strongest baseline on each benchmark of Tables~1 and~3 of the main paper.}
    Each axis compares \method with the highest-scoring other method in \cref{tab:libero,tab:liberoplus,tab:simpler,tab:robotwin} (Table~3 of the main paper for the real robot), and each axis has its own scale.
    The pills give the difference in points, so a negative value marks a benchmark where the baseline is ahead.
    Google Robot is the mean of the three-task visual-matching and variant-aggregation averages in \cref{tab:supp_simpler3}, as in Table~1 of the main paper.}
  \label{fig:supp_radar}
\end{figure*}

\begin{table}[tp]
  \caption{\textbf{Seed variation of \method in Table~1 of the main paper}: mean and standard deviation over three training seeds (\%). Google Robot: the three tasks of Table~1, and all four tasks below them.}
  \label{tab:supp_seed_std}
  \tablestyle{3pt}{1.1}
  \begin{tabular}{lcc}
    \toprule
    Setting & Mean & Std. \\
    \midrule
    LIBERO & 99.1 & {0.1} \\
    LIBERO-Plus & 91.5 & {0.3} \\
    RoboTwin~2.0 clean & 91.4 & {0.5} \\
    RoboTwin~2.0 randomized & 90.2 & {0.6} \\
    SimplerEnv WidowX VM & 79.9 & {1.2} \\
    SimplerEnv Google VM & 83.7 & {1.1} \\
    SimplerEnv Google VA & 77.9 & {1.2} \\
    \quad VM, four tasks & 85.1 & {0.9} \\
    \quad VA, four tasks & 80.4 & {1.0} \\
    \bottomrule
  \end{tabular}
\end{table}
\Cref{fig:supp_radar} compares \method with the strongest baseline on each benchmark of Tables~1 and~3 of the main paper, and \cref{sec:supp_robodojo} adds the RoboDojo benchmark.

\subsection{LIBERO}
\label{sec:supp_libero}

\begin{table}[tp]
  \caption{\textbf{LIBERO} success rates (\%). Best in \textbf{bold}, second \underline{underlined}; --: not reported.}
  \label{tab:libero}
  \tablestyle{4.2pt}{1.1}
  \begin{threeparttable}
  \begin{tabular}{lccccc}
    \toprule
    Method & Spatial & Object & Goal & Long & Avg. \\
    \midrule
    \grouprow{6}{VLA-based methods}
    $\pi_0$~\citep{black2024pi_0} & 96.8 & 98.8 & 95.8 & 85.2 & 94.2 \\
    $\pi_{0.5}$~\citep{intelligence2025pi_} & 98.8 & 98.2 & 98.0 & 92.4 & 96.9 \\
    OpenVLA-OFT~\citep{kim2025fine} & 97.6 & 98.4 & 97.9 & 94.5 & 97.1 \\
    StarVLA-$\alpha$~\citep{ye2026starvla} & 99.0 & \second{99.8} & 98.5 & 94.1 & 97.9 \\
    GR00T~N1.7~\citep{gr00tn17,bjorck2025gr00t} & 97.7 & 98.5 & 97.5 & 94.4 & 97.0 \\
    X-VLA~\citep{xvla2025} & 98.2 & 98.6 & 97.8 & 97.6 & 98.1 \\
    Spatial Forcing~\citep{spatialforcing2025} & \second{99.4} & 99.6 & \second{98.8} & 96.0 & 98.5 \\
    VLA-Adapter-Pro~\citep{vlaadapter2025} & \best{99.6} & 99.6 & 98.2 & 96.4 & 98.5 \\
    Xiaomi-Robotics-0~\citep{xiaomirobotics2026} & 98.8 & \best{100.0} & \second{98.8} & 97.2 & 98.7 \\
    InternVLA-A1.5~\citep{internvla2026a15} & 98.6 & \second{99.8} & 98.6 & \second{98.4} & 98.9 \\
    \grouprow{6}{Video-based WAMs}
    Motus~\citep{bi2025motus} & 96.8 & \second{99.8} & 96.6 & 97.6 & 97.7 \\
    Fast-WAM~\citep{yuan2026fast} & 98.2 & \best{100.0} & 97.0 & 95.2 & 97.6 \\
    ImageWAM~\citep{imagewam2026}$^\S$ & 97.2 & 99.2 & \second{98.8} & \second{98.4} & 98.4 \\
    LingBot-VA~\citep{li2026causal} & 98.5 & 99.6 & 97.2 & \best{98.5} & 98.5 \\
    DiT4DiT~\citep{ma2026dit4dit} & 98.4 & 99.6 & 98.6 & 97.6 & 98.6 \\
    Cosmos Policy~\citep{kim2026cosmos} & 98.1 & \best{100.0} & 98.2 & 97.6 & 98.5 \\
    Cosmos3-Nano~\citep{agarwal2026cosmos}$^*$ & 97.8 & 99.6 & 97.8 & 95.4 & 97.7 \\
    \grouprow{6}{Latent-based WAMs}
    Being-H0.7~\citep{luo2026beingh07} & \na & \na & \na & \na & \best{99.2} \\
    WoG~\citep{su2026world}$^*$ & 99.0 & 99.2 & 98.2 & 97.6 & 98.5 \\
    LaWAM~\citep{chen2026lawam} & \second{99.4} & 99.6 & 98.4 & 97.0 & 98.6 \\
    \oursrow \textbf{Ours} & 99.2 & \best{100.0} & \best{99.6} & 97.4 & \second{99.1} \\
    \bottomrule
  \end{tabular}
  \begin{tablenotes}[flushleft]\footnotesize
    \item[$*$] Evaluated by us under the protocol of \cref{sec:supp_protocols}.
    \item[$\S$] Builds on image editing instead of video generation~\citep{imagewam2026}.
  \end{tablenotes}
  \end{threeparttable}
\end{table}

\Cref{tab:libero} reports the success rate of each of the four suites and their average.

\subsection{LIBERO-Plus}
\label{sec:supp_liberoplus}

\begin{table*}[tp]
  \caption{\textbf{LIBERO-Plus} success rates (\%) under seven perturbation dimensions; Avg.\ is the mean over the dimensions. Best in \textbf{bold}, second \underline{underlined}; --: not reported.}
  \label{tab:liberoplus}
  \tablestyle{6pt}{1.1}
  \begin{adjustbox}{max width=\textwidth}%
  \begin{threeparttable}
  \begin{tabular}{lcccccccc}
    \toprule
    Method & Camera & Robot & Language & Light & Background & Noise & Layout & Avg. \\
    \midrule
    \grouprow{9}{VLA-based methods}
    $\pi_0$~\citep{black2024pi_0}$^\circ$ & 61.0 & 40.8 & 63.5 & 89.3 & 84.1 & 80.1 & 76.4 & 70.7 \\
    $\pi_{0.5}$~\citep{intelligence2025pi_} & 83.6 & 75.2 & 85.1 & 96.2 & 96.3 & 93.2 & 86.0 & 87.9 \\
    OpenVLA-OFT~\citep{kim2025fine,liberoplus2025} & 92.8 & 30.3 & 85.8 & 94.9 & 93.9 & 89.3 & 77.6 & 80.7 \\
    StarVLA-$\alpha$~\citep{ye2026starvla}$^\circ$ & 48.7 & 63.4 & 86.8 & 95.8 & 94.6 & 75.0 & 80.2 & 77.8 \\
    X-VLA~\citep{xvla2025}$^*$ & 89.0 & 75.1 & 62.6 & 91.8 & 93.0 & 94.8 & 69.2 & 82.2 \\
    Xiaomi-Robotics-0~\citep{xiaomirobotics2026}$^*$ & \second{95.7} & 58.6 & 88.2 & 96.0 & 94.5 & 95.1 & 78.8 & 86.7 \\
    VLA-Adapter~\citep{vlaadapter2025} & 92.6 & 52.6 & 85.1 & 93.2 & 90.7 & 89.5 & \best{93.2} & 85.3 \\
    InternVLA-A1.5~\citep{internvla2026a15} & 83.1 & 55.1 & 86.9 & 96.4 & \best{98.2} & 95.6 & 85.2 & 85.8 \\
    3DVLA~\citep{threedvla2026} & 75.6 & \second{77.4} & 88.6 & 97.4 & \second{97.7} & 85.3 & 86.6 & 86.9 \\
    ACoT-VLA~\citep{acotvla2026} & \best{96.6} & 70.4 & 79.7 & 95.1 & 97.1 & \second{95.9} & 85.0 & 88.5 \\
    Qwen-RobotManip~\citep{qwenrobotmanip2026} & 87.2 & 75.5 & 85.6 & 96.6 & \second{97.7} & \best{97.7} & 87.3 & 89.7 \\
    \grouprow{9}{Video-based WAMs}
    Motus~\citep{bi2025motus}$^*$ & 73.7 & 56.8 & 84.0 & 91.4 & 86.7 & 76.3 & 73.9 & 77.5 \\
    Fast-WAM~\citep{yuan2026fast}$^*$ & 80.7 & 45.1 & 70.3 & 90.2 & 91.0 & 78.1 & 72.6 & 75.4 \\
    ImageWAM~\citep{imagewam2026}$^{\circ\S}$ & 79.8 & 58.7 & \best{95.2} & 96.1 & 91.2 & 93.3 & 83.1 & 85.3 \\
    LingBot-VA~\citep{li2026causal}$^*$ & 73.7 & 67.9 & 67.3 & 80.8 & 75.6 & 67.5 & 72.2 & 72.1 \\
    Cosmos Policy~\citep{kim2026cosmos}$^\circ$ & 75.8 & 63.3 & 81.7 & 96.5 & 88.9 & 92.7 & 82.2 & 83.0 \\
    Cosmos3-Nano~\citep{agarwal2026cosmos}$^*$ & 94.9 & 66.8 & \second{94.3} & \best{98.4} & 97.6 & \second{95.9} & 87.0 & \second{90.7} \\
    \grouprow{9}{Latent-based WAMs}
    Being-H0.7~\citep{luo2026beingh07} & 82.0 & 59.0 & 82.8 & \second{97.8} & 90.0 & 93.5 & \second{88.5} & 84.8 \\
    WoG~\citep{su2026world}$^*$ & 83.1 & 57.6 & 80.7 & 97.6 & 90.5 & 92.2 & 81.1 & 83.3 \\
    LaWAM~\citep{chen2026lawam}$^*$ & 94.4 & 67.7 & 83.5 & 95.8 & 95.6 & 94.3 & 81.9 & 87.6 \\
    \oursrow \textbf{\method{}} & 91.0 & \best{88.1} & 93.5 & 93.2 & 95.7 & 93.1 & 85.8 & \best{91.5} \\
    \bottomrule
  \end{tabular}
  \begin{tablenotes}[flushleft]\footnotesize
    \item[$*$] Reproduced by us under the protocol of \cref{sec:supp_protocols}.
    \item[$\circ$] Zero-shot evaluation of a LIBERO checkpoint without LIBERO-Plus training (\cref{sec:supp_sources}).
    \item[$\S$] Builds on image editing instead of video generation~\citep{imagewam2026}.
  \end{tablenotes}
  \end{threeparttable}\end{adjustbox}
\end{table*}

\Cref{tab:liberoplus} reports the success rate under each perturbation dimension; Avg.\ is their unweighted mean, and the task-weighted total of \method is 91.2\% (\cref{sec:supp_eval}). {Evaluated zero-shot, our LIBERO checkpoint reaches 84.1\% on LIBERO-Plus (79.6, 75.3, 86.0, 91.8, 90.7, 85.2, and 80.1\% on the seven dimensions in the order of \cref{tab:liberoplus}), second among the zero-shot results of \cref{tab:liberoplus} behind ImageWAM (85.3\%) and the highest of them on the Robot dimension (75.3\% \vs at most 63.4\%).}

\subsection{SimplerEnv}
\label{sec:supp_simpler}

\begin{table*}[tp]
  \caption{\textbf{SimplerEnv} success rates (\%) on WidowX visual matching (VM) and Google Robot VM and variant aggregation (VA). Best in \textbf{bold}, second \underline{underlined}; --: not reported; averages of the rows that we do not reproduce are as reported in their sources and can differ slightly from the mean of the printed tasks.}
  \label{tab:simpler}
  \tablestyle{3.5pt}{1.1}
  \begin{adjustbox}{max width=\textwidth}%
  \begin{threeparttable}
  \begin{tabular}{l ccccc ccccc ccccc}
    \toprule
    & \multicolumn{5}{c}{WidowX (VM)} & \multicolumn{5}{c}{Google Robot (VM)} & \multicolumn{5}{c}{Google Robot (VA)} \\
    \cmidrule(lr){2-6}\cmidrule(lr){7-11}\cmidrule(l){12-16}
    Method & Spoon & Carrot & Block & Eggplant & Avg. & Coke & Near & Drawer & Apple\tnote{$\dagger$} & Avg. & Coke & Near & Drawer & Apple\tnote{$\dagger$} & Avg. \\
    \midrule
    \grouprow{16}{VLA-based methods}
    $\pi_0$~\citep{black2024pi_0} & 83.8 & 52.5 & 52.5 & 87.9 & 69.2 & 97.9 & 78.7 & 62.3 & 46.6 & 71.4 & 90.1 & \second{80.7} & 27.6 & 20.5 & 54.7 \\
    $\pi_{0.5}$~\citep{intelligence2025pi_} & \na & \na & \na & \na & 46.9 & \na & \na & \na & \na & 72.7 & \na & \na & \na & \na & 68.4 \\
    OpenVLA-OFT~\citep{kim2025fine} & 34.2 & 30.0 & 30.0 & 72.5 & 41.8 & 72.3 & 69.6 & 47.2 & \na & 63.0 & 65.3 & 59.0 & 12.2 & \na & 45.5 \\
    StarVLA-$\alpha$~\citep{ye2026starvla} & 90.3 & 38.5 & 29.7 & \best{100.0} & 64.6 & 95.3 & 75.0 & 68.8 & 66.1 & 76.0 & \second{91.3} & 75.1 & 55.0 & 59.4 & 70.2 \\
    X-VLA~\citep{xvla2025} & 88.9$^*$ & \second{75.0}$^*$ & 61.1$^*$ & 72.2$^*$ & 74.3$^*$ & \second{98.3} & \best{97.1} & 69.5 & 56.5 & 80.4 & 85.5 & 79.8 & 61.9 & \second{75.7} & \second{75.7} \\
    Xiaomi-Robotics-0~\citep{xiaomirobotics2026} & \best{95.8} & 62.5 & \best{75.0} & 83.3 & 79.2 & \best{98.7} & \second{88.8} & \second{79.6} & \second{75.0} & \best{85.5} & 88.2 & 76.8 & \second{67.2} & 66.7 & 74.7 \\
    InternVLA-A1.5~\citep{internvla2026a15} & \second{92.4} & \best{85.4} & \second{69.5} & 75.7 & \best{80.8} & 62.0$^*$ & 67.9$^*$ & 44.4$^*$ & 0.9$^*$ & 58.1$^*$ & 55.4$^*$ & 52.3$^*$ & 39.7$^*$ & 4.8$^*$ & 49.1$^*$ \\
    CogACT~\citep{cogact2024} & 71.7 & 50.8 & 15.0 & 67.5 & 51.3 & 91.3 & 85.0 & 71.8 & 50.9 & 74.8 & 89.6 & \best{80.8} & 28.3 & 46.6 & 61.3 \\
    SpatialVLA~\citep{spatialvla2025} & 16.7 & 25.0 & 29.2 & \best{100.0} & 42.7 & 86.0 & 77.9 & 57.4 & \na & 75.1 & 88.0 & 72.7 & 41.8 & \na & 70.7 \\
    \grouprow{16}{Video-based WAMs}
    Motus~\citep{bi2025motus}$^*$ & 72.8 & 64.7 & 58.5 & 69.6 & 66.4 & 89.8 & 76.2 & 57.9 & 12.9 & 74.6 & 80.5 & 66.6 & 43.8 & 10.9 & 63.7 \\
    Fast-WAM~\citep{yuan2026fast}$^*$ & 79.8 & 66.4 & 62.5 & 61.6 & 67.6 & 78.8 & 79.2 & 67.4 & 1.0 & 75.1 & 91.2 & 57.6 & 44.6 & 2.6 & 64.4 \\
    LingBot-VA~\citep{li2026causal}$^*$ & 70.1 & 62.4 & 53.7 & 75.8 & 65.5 & 70.2 & 85.8 & 66.0 & 4.6 & 74.0 & 79.6 & 69.3 & 40.2 & 10.5 & 63.0 \\
    Cosmos Policy~\citep{kim2026cosmos}$^*$ & 63.0 & 65.6 & 59.8 & 81.7 & 67.5 & 69.7 & 82.6 & 74.5 & 20.9 & 75.6 & 91.0 & 67.2 & 36.1 & 10.8 & 64.8 \\
    Cosmos3-Nano~\citep{agarwal2026cosmos}$^*$ & 84.3 & 67.8 & 69.2 & 68.0 & 72.3 & 95.2 & 73.8 & 77.3 & 66.7 & 78.3 & 86.8 & 74.0 & 63.1 & 61.4 & 71.3 \\
    \grouprow{16}{Latent-based WAMs}
    WoG~\citep{su2026world} & 79.2 & 50.0 & 33.0 & \second{91.7} & 63.5 & 89.0 & 82.5 & 62.5 & \na & 78.0 & 87.9 & 75.0 & 19.3 & \na & 60.7 \\
    LaWAM~\citep{chen2026lawam}$^*$ & 77.1 & 61.4 & 48.5 & 89.8 & 69.2 & 92.2 & 80.2 & 58.3 & 8.3 & 76.9 & 84.4 & 68.0 & 45.5 & 6.0 & 66.0 \\
    \oursrow \textbf{\method{}} & 87.0 & 67.7 & 65.1 & \best{100.0} & \second{79.9} & 95.8 & 74.2 & \best{81.2} & \best{89.2} & \second{85.1} & \best{93.5} & 71.9 & \best{68.2} & \best{87.8} & \best{80.4} \\
    \bottomrule
  \end{tabular}
  \begin{tablenotes}[flushleft]\footnotesize
    \item[$*$] Reproduced by us under the protocol of \cref{sec:supp_protocols}; the Google Robot averages of our reproductions exclude the Apple task, except for Cosmos3-Nano.
    \item[$\dagger$] Several methods do not report this long-horizon task, on which most previous approaches attain low success rates~\citep{li2025cronusvla}.
  \end{tablenotes}
  \end{threeparttable}\end{adjustbox}
\end{table*}

\Cref{tab:simpler} reports every task of the three settings.
\method outperforms every compared WAM in all three settings. In Google VM over the first three tasks, its lead over the base WAM is small (83.7\% against 82.1\%; \cref{tab:supp_simpler3}).
On the long-horizon Apple task, it reaches 89.2\% and 87.8\%, ahead of Cosmos3-Nano (66.7\% and 61.4\%), while the other reproduced WAMs reach at most 20.9\%.
Averaged over the first three Google Robot tasks, which all rows with results except $\pi_{0.5}$ report, \method reaches 83.7\% in visual matching and 77.9\% in variant aggregation (\cref{tab:supp_simpler3}), compared with visual-matching success rates of 89.0\% for Xiaomi-Robotics-0 and 88.3\% for X-VLA. Table~1 of the main paper reports these three-task averages.
{The apple task asks the robot to open the top drawer and then place the apple into it. Every policy that we evaluate on it, \method and the reproductions, follows the official SimplerEnv protocol and step limit, under which the instruction switches to the second subtask halfway through the episode and an episode succeeds only if the apple ends inside the drawer. Over three training seeds, \method reaches 89.2$\pm$1.4\% and 87.8$\pm$1.7\% in visual matching and variant aggregation, and 88.6\% and 87.1\% with all 16 actions of a chunk executed. In its rollouts, it opens the drawer during the first subtask in most episodes and then places the apple, whereas Cosmos3-Nano more often stalls at the drawer handle. With final checkpoints instead of the last-three average, \method reaches 79.4\%, 83.2\%, and 77.3\% and Cosmos3-Nano 71.9\%, 81.8\%, and 74.0\% on WidowX and in Google VM and VA (three tasks), so the checkpoint rule changes our margins over Cosmos3-Nano in Table~1 of the main paper by at most 0.2 points.}
{Some reproduced results are low on single tasks, so we inspected their rollouts. InternVLA-A1.5, which reports no Google Robot results, rarely opens the top drawer, which also caps its apple task (0.9\%), and the reproduced WAMs other than Cosmos3-Nano rarely complete the long-horizon apple task.} These reproductions use the released code of each method with the tuned settings of \cref{sec:supp_sources}, and the same harness reproduces published results of released checkpoints (\cref{tab:supp_harness_check}).
{To rule out errors in our pipeline, we also ran these reproductions on the failing tasks with their released inference code outside our harness, which reproduced their success within 2.1 points, and we checked that their action, gripper, and rotation conventions match their training data.}
\begin{table}[tp]
  \caption{\textbf{SimplerEnv Google Robot averages over the first three tasks} (coke, near, and drawer; \%), computed from \cref{tab:simpler} for every row that reports these tasks. Best in \textbf{bold}, second \underline{underlined}; --: not reported.}
  \label{tab:supp_simpler3}
  \tablestyle{8pt}{1.1}
  \begin{threeparttable}
  \begin{tabular}{lcc}
    \toprule
    Method & Google VM & Google VA \\
    \midrule
    \grouprow{3}{VLA-based methods}
    $\pi_0$~\citep{black2024pi_0} & 79.6 & 66.1 \\
    $\pi_{0.5}$~\citep{intelligence2025pi_} & \na & \na \\
    OpenVLA-OFT~\citep{kim2025fine} & 63.0 & 45.5 \\
    StarVLA-$\alpha$~\citep{ye2026starvla} & 79.7 & 73.8 \\
    X-VLA~\citep{xvla2025} & \second{88.3} & 75.7 \\
    Xiaomi-Robotics-0~\citep{xiaomirobotics2026} & \best{89.0} & \second{77.4} \\
    InternVLA-A1.5~\citep{internvla2026a15}$^*$ & 58.1 & 49.1 \\
    CogACT~\citep{cogact2024} & 82.7 & 66.2 \\
    SpatialVLA~\citep{spatialvla2025} & 73.8 & 67.5 \\
    \grouprow{3}{Video-based WAMs}
    Motus~\citep{bi2025motus}$^*$ & 74.6 & 63.7 \\
    Fast-WAM~\citep{yuan2026fast}$^*$ & 75.1 & 64.4 \\
    LingBot-VA~\citep{li2026causal}$^*$ & 74.0 & 63.0 \\
    Cosmos Policy~\citep{kim2026cosmos}$^*$ & 75.6 & 64.8 \\
    Cosmos3-Nano~\citep{agarwal2026cosmos}$^*$ & 82.1 & 74.6 \\
    \grouprow{3}{Latent-based WAMs}
    WoG~\citep{su2026world} & 78.0 & 60.7 \\
    LaWAM~\citep{chen2026lawam}$^*$ & 76.9 & 66.0 \\
    \oursrow \textbf{\method{}} & 83.7 & \best{77.9} \\
    \bottomrule
  \end{tabular}
  \begin{tablenotes}[flushleft]\footnotesize
    \item[$*$] Reproduced by us under the protocol of \cref{sec:supp_protocols} (\cref{tab:simpler}).
  \end{tablenotes}
  \end{threeparttable}
\end{table}

\subsection{RoboTwin~2.0}
\label{sec:supp_robotwin}

\begin{table}[tp]
  \caption{\textbf{RoboTwin~2.0} success rates (\%) in clean and randomized scenes and their mean (Avg.). Best in \textbf{bold}, second \underline{underlined}; parameter counts are not ranked; --: not reported or not counted.}
  \label{tab:robotwin}
  \tablestyle{5pt}{1.05}
  \begin{threeparttable}
  \begin{tabular}{lcccc}
    \toprule
    Method & Clean & Random & Avg. & Params \\
    \midrule
    \grouprow{5}{VLA-based methods}
    $\pi_0$~\citep{black2024pi_0} & 65.9 & 58.4 & 62.2 & 3.3B \\
    $\pi_{0.5}$~\citep{intelligence2025pi_} & 82.7 & 76.8 & 79.8 & 3.3B \\
    OpenVLA-OFT~\citep{kim2025fine}$^*$ & 15.6 & 14.7 & 15.2 & 7B \\
    StarVLA-$\alpha$~\citep{ye2026starvla} & 88.2 & 88.3 & 88.3 & 4B \\
    X-VLA~\citep{xvla2025}$^*$ & 84.2 & 82.6 & 83.4 & 0.9B \\
    Xiaomi-Robotics-0~\citep{xiaomirobotics2026}$^*$ & 78.0 & 75.8 & 76.9 & 4.7B \\
    InternVLA-A1.5~\citep{internvla2026a15}$^\dagger$ & \best{91.4} & \best{90.4} & \best{90.9} & 2.7B \\
    ABot-M0~\citep{abotm02026} & 86.1 & 85.1 & 85.6 & 4.2B \\
    LingBot-VLA~\citep{lingbotvla2026} & 86.5 & 85.3 & 85.9 & 4B \\
    \grouprow{5}{Other policies}
    Diffusion Policy~\citep{chi2025diffusion}$^*$ & 41.8 & 37.9 & 39.8 & \na \\
    \grouprow{5}{Video-based WAMs}
    Motus~\citep{bi2025motus} & 88.7 & 87.0 & 87.9 & 8B \\
    Efficient-WAM~\citep{efficientwam2026} & 86.7 & 85.7 & 86.2 & 1B \\
    UWM~\citep{zhu2025unified} & 81.7 & 78.6 & 80.2 & 5B \\
    GigaWorld-Policy~\citep{ye2026gigaworld} & 86.4 & 85.0 & 85.7 & 5B \\
    AHA-WAM~\citep{ahawam2026}$^\dagger$ & \second{91.3} & 90.0 & 90.7 & 7.2B \\
    Fast-WAM~\citep{yuan2026fast}$^\dagger$ & 90.9 & \second{90.2} & 90.6 & 6B \\
    LingBot-VA~\citep{li2026causal}$^\dagger$ & 91.1 & \best{90.4} & \second{90.8} & 5.3B \\
    DiT4DiT~\citep{ma2026dit4dit}$^*$ & 74.9 & 74.8 & 74.9 & 2.2B \\
    Cosmos Policy~\citep{kim2026cosmos}$^*$ & 63.5 & 62.1 & 62.8 & 2B \\
    Cosmos3-Nano~\citep{agarwal2026cosmos}$^*$ & 86.3 & 85.5 & 85.9 & 16B \\
    \grouprow{5}{Latent-based WAMs}
    Being-H0.7~\citep{luo2026beingh07} & 90.2 & 89.6 & 89.9 & 3B \\
    WoG~\citep{su2026world}$^*$ & 88.7 & 86.4 & 87.6 & 7.8B \\
    LaWAM~\citep{chen2026lawam}$^*$ & 90.8 & 88.7 & 89.8 & 2.3B \\
    \oursrow \textbf{Ours} & \best{91.4} & \second{90.2} & \second{90.8} & 9B \\
    \bottomrule
  \end{tabular}
  \begin{tablenotes}[flushleft]\footnotesize
    \item[$*$] Retrained and evaluated by us on SAPIEN 3.0.3 (\cref{sec:supp_protocols}).
    \item[$\dagger$] Released checkpoint re-evaluated by us on SAPIEN 3.0.3. The other baseline rows give published results{ on a simulator release that their sources do not state} (\cref{sec:supp_sources}).
  \end{tablenotes}
  \end{threeparttable}
\end{table}

\Cref{tab:robotwin} reports success in clean and domain-randomized scenes, with the parameter count of each policy.
We train DiT4DiT~\citep{ma2026dit4dit} on 50 clean and 500 randomized demonstrations per task for 80k steps and evaluate it on all 50 tasks with 100 trials per task in each setting.

\paragraph{Trained on clean scenes.}
\Cref{tab:supp_robotwin_c2r} evaluates policies trained on clean-scene demonstrations only, in clean (C$\to$C) and domain-randomized (C$\to$R) scenes.
\method reaches the best clean-scene success (82.9\%) and the second-best average (61.8\%) after Motus (62.5\%).
Motus (49.5\%) and $\pi_{0.5}$ (46.0\%) transfer best to randomized scenes, whereas the other WAM baselines drop to between 0.2\% and 34.6\% and \method retains 40.6\%.

\begin{table}[tp]
  \caption{\textbf{RoboTwin~2.0 trained on clean scenes} (\%): trained on clean-scene demonstrations and evaluated in clean (C$\to$C) and domain-randomized (C$\to$R) scenes. Best in \textbf{bold}, second \underline{underlined}; Avg.: mean of the two settings; --: not reported.}
  \label{tab:supp_robotwin_c2r}
  \tablestyle{7pt}{1.1}
  \begin{threeparttable}
  \begin{tabular}{lccc}
    \toprule
    Method & C$\to$C & C$\to$R & Avg. \\
    \midrule
    \grouprow{4}{VLA-based methods}
    $\pi_0$~\citep{black2024pi_0} & 46.4 & 16.3 & 31.4 \\
    $\pi_{0.5}$~\citep{intelligence2025pi_} & 70.7 & \second{46.0} & 58.4 \\
    StarVLA-$\alpha$~\citep{ye2026starvla} & 50.3 & \na & \na \\
    ABot-M0~\citep{abotm02026} & 57.4 & 30.4 & 43.9 \\
    OpenVLA-OFT~\citep{kim2025fine} & 26.8 & 3.6 & 15.2 \\
    LingBot-VLA~\citep{lingbotvla2026} & 76.0 & 35.3 & 55.6 \\
    \grouprow{4}{Other policies}
    Diffusion Policy~\citep{chi2025diffusion} & 28.0 & 0.6 & 14.3 \\
    \grouprow{4}{Video-based WAMs}
    Motus~\citep{bi2025motus}$^*$ & 75.5 & \best{49.5} & \best{62.5} \\
    Efficient-WAM~\citep{efficientwam2026} & 71.7 & 1.2 & 36.4 \\
    UWM~\citep{zhu2025unified} & 26.0 & 0.2 & 13.1 \\
    GigaWorld-Policy~\citep{ye2026gigaworld} & 63.3 & 5.9 & 34.6 \\
    Fast-WAM~\citep{yuan2026fast} & 70.2 & 1.2 & 35.7 \\
    AHA-WAM~\citep{ahawam2026} & 64.3 & 3.2 & 33.8 \\
    LingBot-VA~\citep{li2026causal} & \second{80.7} & 34.6 & 57.7 \\
    Cosmos3-Nano~\citep{agarwal2026cosmos}$^*$ & 77.1 & 22.5 & 49.8 \\
    \grouprow{4}{Latent-based WAMs}
    \oursrow \textbf{Ours} & \best{82.9} & 40.6 & \second{61.8} \\
    \bottomrule
  \end{tabular}
  \begin{tablenotes}[flushleft]\footnotesize
    \item[$*$] Trained and evaluated by us on SAPIEN 3.0.3 (\cref{sec:supp_protocols}).
  \end{tablenotes}
  \end{threeparttable}
\end{table}

\paragraph{Per-task results.}
\Cref{tab:supp_robotwin_tasks} gives the success rate of \method on each of the 50 tasks in clean and randomized scenes, each over 100 trials.

\begin{table*}[tp]
  \caption{\textbf{RoboTwin~2.0 per task}: success rates (\%) of \method from one of its three training seeds on each of the 50 tasks in clean and randomized scenes, each over 100 trials. Average is the mean of the two settings, and Mean is taken over the 50 tasks.}
  \label{tab:supp_robotwin_tasks}
  \tablestyle{6pt}{1.1}\setlength{\aboverulesep}{0.4ex}\setlength{\belowrulesep}{0.65ex}
  \begin{tabular}{lrrr@{\hspace{16pt}}lrrr}
    \toprule
    Task & Clean & Random & Average & Task & Clean & Random & Average \\
    \midrule
    \rttask{adjust\_bottle} & 99 & 100 & 99.50 & \rttask{place\_can\_basket} & 80 & 74 & 77.00 \\
    \rttask{beat\_block\_hammer} & 97 & 94 & 95.50 & \rttask{place\_cans\_plasticbox} & 100 & 98 & 99.00 \\
    \rttask{blocks\_ranking\_rgb} & 100 & 96 & 98.00 & \rttask{place\_container\_plate} & 99 & 100 & 99.50 \\
    \rttask{blocks\_ranking\_size} & 81 & 75 & 78.00 & \rttask{place\_dual\_shoes} & 94 & 91 & 92.50 \\
    \rttask{click\_alarmclock} & 99 & 100 & 99.50 & \rttask{place\_empty\_cup} & 98 & 99 & 98.50 \\
    \rttask{click\_bell} & 100 & 100 & 100.00 & \rttask{place\_fan} & 90 & 94 & 92.00 \\
    \rttask{dump\_bin\_bigbin} & 99 & 96 & 97.50 & \rttask{place\_mouse\_pad} & 86 & 78 & 82.00 \\
    \rttask{grab\_roller} & 100 & 99 & 99.50 & \rttask{place\_object\_basket} & 83 & 86 & 84.50 \\
    \rttask{handover\_block} & 96 & 88 & 92.00 & \rttask{place\_object\_scale} & 87 & 89 & 88.00 \\
    \rttask{handover\_mic} & 100 & 96 & 98.00 & \rttask{place\_object\_stand} & 97 & 97 & 97.00 \\
    \rttask{hanging\_mug} & 51 & 60 & 55.50 & \rttask{place\_phone\_stand} & 92 & 93 & 92.50 \\
    \rttask{lift\_pot} & 97 & 95 & 96.00 & \rttask{place\_shoe} & 96 & 98 & 97.00 \\
    \rttask{move\_can\_pot} & 99 & 99 & 99.00 & \rttask{press\_stapler} & 88 & 94 & 91.00 \\
    \rttask{move\_pillbottle\_pad} & 98 & 97 & 97.50 & \rttask{put\_bottles\_dustbin} & 90 & 87 & 88.50 \\
    \rttask{move\_playingcard\_away} & 99 & 99 & 99.00 & \rttask{put\_object\_cabinet} & 78 & 80 & 79.00 \\
    \rttask{move\_stapler\_pad} & 87 & 84 & 85.50 & \rttask{rotate\_qrcode} & 93 & 92 & 92.50 \\
    \rttask{open\_laptop} & 97 & 97 & 97.00 & \rttask{scan\_object} & 88 & 79 & 83.50 \\
    \rttask{open\_microwave} & 91 & 88 & 89.50 & \rttask{shake\_bottle} & 100 & 100 & 100.00 \\
    \rttask{pick\_diverse\_bottles} & 86 & 78 & 82.00 & \rttask{shake\_bottle\_horizontally} & 100 & 100 & 100.00 \\
    \rttask{pick\_dual\_bottles} & 94 & 89 & 91.50 & \rttask{stack\_blocks\_three} & 82 & 74 & 78.00 \\
    \rttask{place\_a2b\_left} & 90 & 91 & 90.50 & \rttask{stack\_blocks\_two} & 93 & 91 & 92.00 \\
    \rttask{place\_a2b\_right} & 92 & 95 & 93.50 & \rttask{stack\_bowls\_three} & 82 & 83 & 82.50 \\
    \rttask{place\_bread\_basket} & 93 & 94 & 93.50 & \rttask{stack\_bowls\_two} & 95 & 94 & 94.50 \\
    \rttask{place\_bread\_skillet} & 90 & 85 & 87.50 & \rttask{stamp\_seal} & 85 & 82 & 83.50 \\
    \rttask{place\_burger\_fries} & 95 & 95 & 95.00 & \rttask{turn\_switch} & 63 & 65 & 64.00 \\
    \midrule
    Mean & 91.38 & 90.16 & 90.77 &&&& \\
    \bottomrule
  \end{tabular}
\end{table*}

\subsection{RoboDojo}
\label{sec:supp_robodojo}

\Cref{tab:supp_robodojo} compares \method with the 30 policies of the RoboDojo benchmark paper~\citep{chen2026robodojo}.
\method reaches an average score of 6.49\,$\pm$\,0.17 and an SR of 3.72\,$\pm$\,0.07\% and ranks above 24 of them.
These include the WAMs GigaWorld-Policy, AHA-WAM, and Fast-WAM and the VLAs $\pi_0$ and GR00T~N1.7, while X-WAM is the only WAM that ranks above it, with a score of 7.69 and an SR of 3.83\%.
Every policy of \cref{tab:supp_robodojo} stays below 9\% SR on average, so success on this benchmark is near the floor for all methods. The comparable SR of \method and X-WAM in Sec.~4.2 of the main paper is therefore a statement about this low level only, and our result comes from a single training run evaluated under two seeds (\cref{sec:supp_protocols}).

Its strongest dimension is long-horizon manipulation (score 12.99), in which it puts bottles into a dustbin in 49\% of the episodes.
Moreover, its precision score (9.63) is higher than that of every other WAM.
It scores 0\% on every randomized variant of the generalization tasks and on six of the eight open tasks, none of which has training demonstrations.
Five of the six policies ranked above it fine-tune robot-pretrained checkpoints such as the $\pi_{0.5}$ base model~\citep{chen2026robodojo}, whereas \method midtrains on about 200k robot episodes (Sec.~4.1 of the main paper).

\begin{table*}[tp]
  \caption{\textbf{RoboDojo} score and success rate (SR, \%) per capability dimension and their macro average (Avg.) for the 30 policies of the benchmark paper~\citep{chen2026robodojo} (Table~1, 3 Jul.\ 2026) and \method, which we evaluate with the official protocol on the public layouts (\cref{sec:supp_protocols}). Best in \textbf{bold}, second \underline{underlined}.}
  \label{tab:supp_robodojo}
  \tablestyle{3.2pt}{1.1}
  \begin{adjustbox}{max width=\textwidth}%
  \begin{tabular}{lcccccccccccc}
    \toprule
    & \multicolumn{2}{c}{Generalization} & \multicolumn{2}{c}{Precision} & \multicolumn{2}{c}{Long horizon} & \multicolumn{2}{c}{Memory} & \multicolumn{2}{c}{Open} & \multicolumn{2}{c}{Avg.} \\
    \cmidrule(lr){2-3}\cmidrule(lr){4-5}\cmidrule(lr){6-7}\cmidrule(lr){8-9}\cmidrule(lr){10-11}\cmidrule(l){12-13}
    Method & Score & SR & Score & SR & Score & SR & Score & SR & Score & SR & Score & SR \\
    \midrule
    \grouprow{13}{VLA-based methods}
    Hy-Embodied-0.5-VLA~\citep{hyembodied2026} & 11.77 & \second{8.39} & 13.81 & 8.00 & \best{25.74} & \best{14.92} & \best{13.37} & \best{12.11} & 0.65 & 0.58 & \best{13.07} & \best{8.80} \\
    Spatial Forcing~\citep{spatialforcing2025} & \best{14.12} & \best{9.33} & \second{17.33} & \second{10.58} & 23.26 & 14.58 & 5.43 & 4.11 & \second{1.78} & \second{1.58} & \second{12.38} & \second{8.04} \\
    $\pi_{0.5}$~\citep{intelligence2025pi_} & \second{13.37} & 8.17 & 12.40 & 5.50 & \second{23.54} & \second{14.67} & 5.78 & 4.56 & \best{1.98} & \best{1.67} & 11.41 & 6.91 \\
    X-VLA~\citep{xvla2025} & 10.48 & 6.78 & \best{18.32} & \best{12.00} & 16.53 & 9.75 & 4.76 & 3.56 & 0.55 & 0.50 & 10.13 & 6.52 \\
    Xiaomi-Robotics-0~\citep{xiaomirobotics2026} & 7.43 & 5.56 & 8.42 & 4.58 & 13.51 & 6.92 & 5.07 & 3.67 & 0.22 & 0.17 & 6.93 & 4.18 \\
    StarVLA-$\alpha$~\citep{ye2026starvla} & 3.93 & 2.33 & 9.90 & 4.33 & 14.15 & 6.50 & 3.34 & 2.44 & 0.68 & 0.58 & 6.40 & 3.24 \\
    Galaxea G0~\citep{galaxea2025} & 4.53 & 2.83 & 8.10 & 3.83 & 12.60 & 5.58 & 3.17 & 1.89 & 0.70 & 0.67 & 5.82 & 2.96 \\
    LingBot-VLA~\citep{lingbotvla2026} & 6.71 & 4.28 & 5.33 & 1.83 & 10.89 & 5.25 & 3.82 & 2.78 & 0.72 & 0.67 & 5.50 & 2.96 \\
    EventVLA~\citep{eventvla2026} & 3.94 & 1.94 & 10.13 & 5.75 & 5.05 & 0.83 & 4.92 & \second{4.78} & 0.80 & 0.75 & 4.97 & 2.81 \\
    ABot-M0~\citep{abotm02026} & 5.73 & 3.50 & 5.50 & 1.75 & 3.96 & 0.50 & 2.44 & 2.22 & 0.72 & 0.67 & 3.67 & 1.73 \\
    $\pi_0$~\citep{black2024pi_0} & 3.94 & 2.56 & 3.56 & 0.75 & 6.19 & 2.00 & 3.47 & 2.11 & 0.25 & 0.25 & 3.48 & 1.53 \\
    GR00T~N1.7~\citep{gr00tn17,bjorck2025gr00t} & 2.16 & 1.22 & 2.54 & 0.67 & 8.30 & 3.58 & 1.06 & 0.89 & 0.18 & 0.17 & 2.85 & 1.31 \\
    InternVLA-A1~\citep{internvlaa12026} & 2.87 & 1.83 & 3.00 & 0.92 & 4.79 & 1.17 & 1.58 & 1.33 & 0.17 & 0.17 & 2.48 & 1.08 \\
    MolmoAct2~\citep{molmoact2} & 0.39 & 0.06 & 0.45 & 0.00 & 2.32 & 0.00 & 1.02 & 1.00 & 0.91 & 0.83 & 1.02 & 0.38 \\
    GO-1~\citep{agibotworld2025} & 1.58 & 1.22 & 1.45 & 0.42 & 1.13 & 0.25 & 0.70 & 0.67 & 0.08 & 0.08 & 0.99 & 0.53 \\
    H-RDT~\citep{hrdt2026} & 0.49 & 0.22 & 0.41 & 0.00 & 2.23 & 0.17 & 0.12 & 0.11 & 0.08 & 0.08 & 0.67 & 0.12 \\
    RDT-1B~\citep{liu2025rdt} & 0.56 & 0.33 & 0.38 & 0.00 & 1.13 & 0.00 & 0.49 & 0.33 & 0.00 & 0.00 & 0.51 & 0.13 \\
    DM0~\citep{dm02026} & 0.49 & 0.06 & 0.61 & 0.00 & 0.97 & 0.08 & 0.20 & 0.11 & 0.00 & 0.00 & 0.45 & 0.05 \\
    Dexora-1B~\citep{dexora2026} & 0.49 & 0.11 & 0.49 & 0.00 & 0.82 & 0.00 & 0.12 & 0.00 & 0.01 & 0.00 & 0.38 & 0.02 \\
    A1~\citep{a12026} & 0.16 & 0.00 & 0.09 & 0.00 & 1.07 & 0.00 & 0.00 & 0.00 & 0.08 & 0.08 & 0.28 & 0.02 \\
    Spirit-v1.5~\citep{spirit2026} & 0.80 & 0.50 & 0.03 & 0.00 & 0.11 & 0.00 & 0.22 & 0.22 & 0.00 & 0.00 & 0.23 & 0.14 \\
    TinyVLA~\citep{wen2025tinyvla} & 0.03 & 0.00 & 0.05 & 0.00 & 0.67 & 0.00 & 0.11 & 0.11 & 0.25 & 0.25 & 0.22 & 0.07 \\
    OpenVLA-OFT~\citep{kim2025fine} & 0.04 & 0.00 & 0.20 & 0.00 & 0.70 & 0.00 & 0.00 & 0.00 & 0.08 & 0.08 & 0.21 & 0.02 \\
    \grouprow{13}{Single-task policies}
    SmolVLA~\citep{smolvla2025} & 1.69 & 1.22 & 2.87 & 0.33 & 1.22 & 0.25 & 3.35 & 2.44 & 0.00 & 0.00 & 1.83 & 0.85 \\
    ACT~\citep{zhao2023act} & 0.69 & 0.56 & 0.85 & 0.00 & 1.73 & 0.92 & 1.65 & 0.13 & 0.00 & 0.00 & 0.98 & 0.32 \\
    \grouprow{13}{WAMs}
    X-WAM~\citep{guo2026unified} & 7.39 & 3.33 & 6.72 & 1.83 & 17.47 & 9.08 & \second{6.32} & 4.67 & 0.57 & 0.25 & 7.69 & 3.83 \\
    GigaWorld-Policy~\citep{ye2026gigaworld} & 5.34 & 2.89 & 6.15 & 1.83 & 15.51 & 8.92 & 3.46 & 2.22 & 0.54 & 0.50 & 6.20 & 3.27 \\
    AHA-WAM~\citep{ahawam2026} & 5.79 & 3.28 & 5.86 & 2.42 & 8.61 & 2.67 & 2.97 & 2.78 & 0.88 & 0.83 & 4.82 & 2.39 \\
    Fast-WAM~\citep{yuan2026fast} & 2.34 & 1.11 & 1.96 & 0.00 & 9.14 & 5.17 & 3.55 & 3.44 & 0.42 & 0.42 & 3.48 & 2.03 \\
    LDA-1B~\citep{lyu2026lda} & 0.71 & 0.17 & 3.21 & 0.50 & 1.92 & 0.08 & 2.08 & 1.78 & 0.00 & 0.00 & 1.58 & 0.51 \\
    \oursrow \textbf{\method{}} & 6.25 & 4.75 & 9.63 & 5.00 & 12.99 & 6.75 & 2.87 & 1.50 & 0.70 & 0.62 & 6.49 & 3.72 \\
    \bottomrule
  \end{tabular}\end{adjustbox}
\end{table*}

\begingroup
\subsection{Training and Inference Efficiency}
\label{sec:supp_efficiency}

This subsection details the efficiency comparison in Sec.~4.2 of the main paper: the post-training cost of \method and of Fast-WAM, Motus, and Cosmos3-Nano on SimplerEnv, the one-time cost of Stage~1, how midtraining is accounted for, and the inference latency of each policy.
We measure the training cost on SimplerEnv, where we retrain these WAMs with their own recipes on our hardware, so their costs are measured rather than estimated.

\paragraph{Accounting.}
The GPU-hours of a job are its elapsed time in the records of the cluster scheduler multiplied by its number of GPUs, so they include start-up, checkpointing, and periodic evaluation.
We report A800-equivalent GPU-hours. They scale the measured GPU-hours by the ratio of the dense BF16 peak throughput of our training GPUs to that of an A800 SXM GPU (312 TFLOPS). The same factor applies to every run, so all ratios between runs are unchanged. All training runs use 16 GPUs, and we measure inference latency on one A800 GPU.
We count the training FLOPs of one sample analytically with the frozen modules that run at every step and cross-check the main components with the FLOP counter of PyTorch; the training compute of a run is this count multiplied by the number of samples processed in the whole run.

\paragraph{Stage~1.}
Stage~1 trains only the 1.05M query parameters but runs the frozen reasoner and generator forward and backward on every clip.
Both backbones are frozen, so it keeps no gradients or optimizer states for their weights, computes the prompt prefix without gradients (\cref{sec:supp_mask}), and holds the latents of all clips in GPU memory (\cref{sec:supp_train_s1}).
Our implementation further packs 24 clips into one sequence and uses variable-length FlashAttention-2~\citep{dao2024flashattention2} with fused RMSNorm kernels.
On the same model, data, and node, these changes raise the training throughput 13.6-fold over the stock Cosmos3-Nano training pipeline, to 4.27 clips (about 140 video frames) per second per A800-equivalent GPU at 91--94\% GPU utilization (\cref{tab:supp_s1_speed}).

The 24M samples of Stage~1 took about 2,150 A800-equivalent GPU-hours; part of the run used an earlier, slower version of the implementation, and at the final throughput the run would take about 1,600 GPU-hours.
Encoding the 2.84M clips into latents once took an estimated 880 GPU-hours, whereas the stock pipeline would need about 21,300 GPU-hours for the same 24M samples, so Stage~1 costs about 7$\times$ fewer GPU-hours even with the encoding included.

\begin{table*}[tp]
  \caption{\textbf{Post-training cost on SimplerEnv} in A800-equivalent GPU-hours on 16 GPUs; \cref{tab:supp_harness} evaluates the resulting policies. The per-robot Cosmos3-Nano runs use its official recipe and differ only in their initial weights, without and with our midtraining, the joint runs train one policy for both robots with its schedule or twice its steps, and \method uses a unified recipe shared with them (\cref{tab:supp_recipes}); FLOPs: training FLOPs; GPU-hours include start-up, checkpointing, and evaluation. The lower block lists the one-time costs before post-training, which all benchmarks share; --: not applicable or not counted.}
  \label{tab:supp_train_cost}
  \tablestyle{8pt}{1.1}
  \begin{threeparttable}
  \begin{tabular}{lcccc}
    \toprule
    Training run & Policies & Trained params & FLOPs ($10^{18}$) & GPU-hours \\
    \midrule
    Fast-WAM~\citep{yuan2026fast} & 2 (per robot) & 6.0B & 256 & 1,252 \\
    Motus~\citep{bi2025motus} & 2 (per robot) & 5.9B & 356 & 3,779 \\
    Cosmos3-Nano~\citep{agarwal2026cosmos} & 2 (per robot) & 7.0B & 498 & 2,250 \\
    Cosmos3-Nano, midtrained & 2 (per robot) & 7.0B & 497 & 2,271 \\
    \quad joint policy & 1 (both robots) & 7.0B & {249} & 1,140 \\
    \quad joint, 2$\times$ steps & 1 (both robots) & 7.0B & {497} & 2,275 \\
    \oursrow \textbf{\method{}}\tnote{$\dagger$} & 1 (both robots) & 8.9B & 183 & 1,212 \\
    \midrule
    \multicolumn{5}{l}{\textit{One-time costs before post-training, shared by all benchmarks}} \\
    Stage~1 (gateway) & \na & 1.05M & {$\approx$180} & 2,149 \\
    Latent encoding (Stage-1 clips) & \na & \na & {$\approx$50} & $\approx$880 \\
    Midtraining (22 datasets) & \na & \na & {$\approx$2,200} & $\approx$14,500 \\
    Midtraining of Cosmos3-Nano (same data) & \na & \na & {$\approx$4,700} & $\approx$28,800 \\
    \bottomrule
  \end{tabular}
  \begin{tablenotes}[flushleft]\footnotesize
    \item[$\dagger$] Up to the last checkpoint that \cref{tab:supp_harness} evaluates; the GPU-hours are pro rata of the run.
  \end{tablenotes}
  \end{threeparttable}
\end{table*}

\begin{table}[tp]
  \caption{\textbf{Stage-1 training throughput} on one node with the same model and data; each row adds one change to the row above. Clips/s/GPU: clips per second per A800-equivalent GPU.}
  \label{tab:supp_s1_speed}
  \tablestyle{3pt}{1.1}
  \begin{tabular}{lcc}
    \toprule
    Training pipeline & Clips/s/GPU & Speed-up \\
    \midrule
    Stock Cosmos3-Nano pipeline & 0.313 & 1.0$\times$ \\
    + latents encoded once, in advance & 0.483 & 1.5$\times$ \\
    + 24 clips packed per sequence & 1.87 & 6.0$\times$ \\
    \oursrow + variable-length attention, fused RMSNorm & 4.27 & 13.6$\times$ \\
    \bottomrule
  \end{tabular}
  \vspace{2pt}

  \footnotesize The stock pipeline runs the VAE on the fly and trains one clip per sequence with a dense attention mask. GPU utilization rises from 24\% to 91--94\%, and the start-up of a job shortens from 64 to 14 minutes.
\end{table}

\paragraph{Policy training.}
\Cref{tab:supp_train_cost} compares the SimplerEnv post-training of \method with that of Fast-WAM, Motus, and Cosmos3-Nano on the same 16 GPUs.
For a fair comparison, \method here follows a unified post-training recipe shared with Cosmos3-Nano instead of the default recipe behind \cref{tab:simpler} (\cref{sec:supp_train_s2}).
Under its own recipe, each WAM trains one policy per robot and passes 160 to 320 future video tokens per sample through its generator.
In contrast, \method trains a single policy for both robots on samples that contain one observation and no future video.
Dropping the 7B generator also makes it affordable for \method to fine-tune its 8B reasoner, whereas the official recipe of Cosmos3-Nano trains 7.0B parameters, the size of its generator.

As a result, this policy needs $1.8{\times}10^{20}$ training FLOPs and 1,210 GPU-hours up to the last checkpoint that \cref{tab:supp_harness} evaluates, which is less than the two policies of each WAM ($2.6$ to $5.0{\times}10^{20}$ FLOPs and 1,250 to 3,780 GPU-hours) even though \method fine-tunes more parameters (8.9B including the vision encoder).
The midtrained Cosmos3-Nano run starts from the midtrained weights behind \cref{tab:simpler} and differs from the official run only in these initial weights, so its post-training costs about the same (497 \vs 498$\times10^{18}$ FLOPs and 2,270 \vs 2,250 GPU-hours).
Each sample of \method also costs fewer FLOPs than a sample of its base WAM, whose generator processes 320 future video tokens and whose VAE encodes 17 frames at every step.
Overall, \method needs 46\% fewer GPU-hours and 63\% fewer FLOPs than Cosmos3-Nano (1,210 \vs 2,250 GPU-hours) and 68\% fewer GPU-hours and 49\% fewer FLOPs than Motus (1,210 \vs 3,780 GPU-hours).
The default recipe behind \cref{tab:simpler} trains for 24k steps and costs {$2.4{\times}10^{20}$} FLOPs and 1,610 GPU-hours per training seed, still fewer FLOPs than any WAM above and fewer GPU-hours than the per-robot Cosmos3-Nano runs and Motus.

We compare the post-training cost because every model brings its own pretraining or midtraining, and post-training is the step that adapts a policy to each new scenario, including a new real-world setup.
The policy starts from the midtrained model of \cref{sec:supp_midtrain}.
Midtraining runs once for all benchmarks and embodiments and takes about 14,500 GPU-hours, whereas midtraining Cosmos3-Nano on the same data takes about 28,800 GPU-hours.
Stage~1 and the latent encoding of its clips also run once (about 3,030 GPU-hours) and are shared by all benchmarks and embodiments, whereas Motus reports about 18,000 GPU-hours on an unstated GPU type for its first two training stages~\citep{bi2025motus}. Stage~1, the latent encoding, and midtraining thus take about 17,500 GPU-hours in total, against 28,800 for midtraining Cosmos3-Nano alone.
Including every one-time training stage, \method costs about 18,700 GPU-hours up to its SimplerEnv policy, against about 31,100 for the midtrained Cosmos3-Nano (1.7$\times$ fewer GPU-hours), whose success it matches (\cref{tab:supp_harness}), and every further benchmark adds only its post-training. {In FLOPs, Stage~1 takes $1.8{\times}10^{20}$, the latent encoding $0.5{\times}10^{20}$, and midtraining $2.2{\times}10^{21}$ for \method against $4.7{\times}10^{21}$ for Cosmos3-Nano, so including every one-time training stage, \method needs 2.0$\times$ fewer FLOPs and 1.7$\times$ fewer GPU-hours up to its SimplerEnv policy.}
{To separate the policy count from the gateway, we also post-train the midtrained Cosmos3-Nano as one joint policy for both robots with its official schedule. With the budget of one per-robot policy ($2.5{\times}10^{20}$ FLOPs and 1,140 GPU-hours), it reaches 57.6\%, and it needs twice the steps ($5.0{\times}10^{20}$ FLOPs and 2,280 GPU-hours) to reach 64.1\% (\cref{tab:supp_train_cost,tab:supp_harness}). A joint Cosmos3-Nano therefore stays below \method even with 2.7$\times$ our post-training FLOPs and 1.9$\times$ our GPU-hours (64.1\% \vs 65.4\%), so the saving does not come from the policy count.}

\paragraph{Same-harness evaluation.}
The success rates of \cref{tab:simpler} follow the protocol of \cref{sec:supp_protocols}, which relaxes the step limits of the reproduced WAMs and averages three training seeds.
To compare the training cost at equal success, we also evaluate every policy in the same harness with the official step limits and the official number of executed actions per query of each method (12 of 16 for \method), averaging WidowX over three evaluation seeds (\cref{tab:supp_harness}).
Our policy runs in it through an adapter that reproduces the actions of our own client.
The official step limits, the unified recipe of \method, and the missing midtraining of the official Cosmos3-Nano make these success rates lower than those in \cref{tab:simpler}.
{The reproduced WAMs score lower here than in \cref{tab:simpler} (\eg, Fast-WAM 40.8\% \vs 75.1\% in Google VM) mainly because this harness runs their official recipes and executed actions per query, whereas \cref{tab:simpler} uses the tuned settings of \cref{sec:supp_sources}.}
{The gap between the two tables comes from the recipe rather than the harness: run in this harness with the official step limits, the default-recipe checkpoints behind \cref{tab:simpler} reach 78.9\%, 83.0\%, and 77.1\% for \method and 68.4\%, 81.2\%, and 73.8\% for Cosmos3-Nano on WidowX and in Google VM and VA over the three tasks of this harness, close to their values in Table~1 of the main paper (79.9, 83.7, and 77.9\%, and 72.3, 82.1, and 74.6\% with three times the WidowX step limit), so the margins of Table~1 hold in the common harness. At this operating point, \method needs $2.4{\times}10^{20}$ FLOPs and 1,610 GPU-hours per training seed against $4.97{\times}10^{20}$ FLOPs and 2,270 GPU-hours for the midtrained Cosmos3-Nano, 2.1$\times$ and 1.4$\times$ fewer, since its default recipe trains like its midtrained official run in \cref{tab:supp_train_cost} and differs only in the checkpoint rule (\cref{tab:supp_recipes}). The unified recipe differs from our default recipe in its schedule (\cref{sec:supp_train_s2}) and its checkpoint rule (\cref{tab:supp_recipes}).}

\Cref{tab:supp_harness} evaluates every WAM at its final checkpoint and \method at five checkpoints of its first training seed, whose GPU-hours are those of the run in proportion to the steps completed (pro rata). Under these stricter settings, \method surpasses the final success of Fast-WAM, Motus, and the official Cosmos3-Nano in all three settings after about 400 GPU-hours, whereas these WAMs are trained for 1,250 to 3,780 GPU-hours. {With their best number of executed actions per query (4 of 8), Fast-WAM and Motus reach 53.6\%, 58.9\%, and 47.2\% and 34.5\%, 60.8\%, and 49.0\% in this harness, and \method surpasses both in all three settings after about 810 GPU-hours (56.2\%, 70.1\%, and 58.6\%), still fewer than either uses.}
With our midtraining, Cosmos3-Nano reaches a mean success of 64.4\%, close to the 65.4\% of \method, but its post-training takes 1.9$\times$ the GPU-hours and 2.7$\times$ the FLOPs of ours.
{With three training seeds each, the two reach 64.0$\pm$0.8\% and 65.1$\pm$0.6\%. With all 16 actions of a chunk executed, as Cosmos3-Nano does, the first seed of \method reaches 64.6\% instead of 65.4\%. With three training seeds, the 400-GPU-hour checkpoint reaches 54.1$\pm$1.3\%, 59.6$\pm$0.9\%, and 55.8$\pm$1.2\% on WidowX, Google VM, and Google VA, still above the final Fast-WAM and Motus in all three settings.}
Fig.~4 of the main paper plots the mean of the three settings at the last evaluated checkpoint: 65.4\% for \method against 41.5\%, 42.4\%, and 64.4\% for Fast-WAM, Motus, and the midtrained Cosmos3-Nano in this harness. These are values of the first training seed with the official executed actions of each method, and only \method and this Cosmos3-Nano start from our midtraining, which includes BridgeData~V2 and RT-1 (\cref{sec:supp_midtrain}). {With their best executed actions per query, Fast-WAM and Motus reach 53.2\% and 48.1\% (\cref{tab:supp_harness}).}

\begin{table}[tp]
  \caption{\textbf{SimplerEnv success under one harness} (\%) with the official step limits against post-training A800-equivalent GPU-hours. The WAMs are evaluated at their final checkpoints and ours at checkpoints of its first training seed (GPU-hours pro rata). WidowX: mean over three evaluation seeds; VM and VA: Google Robot visual matching and variant aggregation over the coke, near, and drawer tasks.}
  \label{tab:supp_harness}
  \tablestyle{5pt}{1.1}
  \begin{tabular}{lcccc}
    \toprule
    Policy & GPU-hours & WidowX & VM & VA \\
    \midrule
    Fast-WAM~\citep{yuan2026fast} & 1,252 & 49.7 & 40.8 & 34.0 \\
    \quad best executed actions & 1,252 & {53.6} & {58.9} & {47.2} \\
    Motus~\citep{bi2025motus} & 3,779 & 29.2 & 53.4 & 44.7 \\
    \quad best executed actions & 3,779 & {34.5} & {60.8} & {49.0} \\
    Cosmos3-Nano~\citep{agarwal2026cosmos} & 2,250 & 15.3 & 52.5 & 46.2 \\
    Cosmos3-Nano, midtrained & 2,271 & 55.4 & 75.6 & 62.3 \\
    \quad joint policy & 1,140 & {47.9} & {70.2} & {54.6} \\
    \quad joint, 2$\times$ steps & 2,275 & {54.9} & {75.9} & {61.5} \\
    \midrule
    Ours & 202 & 41.3 & 60.2 & 52.3 \\
    Ours & 404 & 55.2 & 60.3 & 56.7 \\
    Ours & 606 & 51.0 & 73.0 & 61.6 \\
    Ours & 808 & 56.2 & 70.1 & 58.6 \\
    \oursrow \textbf{Ours} & 1,212 & 55.2 & 76.0 & 65.0 \\
    \bottomrule
  \end{tabular}
\end{table}

\paragraph{Inference.}
\Cref{tab:supp_latency} reports the latency per action chunk on one A800 GPU at batch size 1 in the SimplerEnv and LIBERO configurations, as the median of 50 calls after 5 warm-up calls.
To compare the models rather than their serving code, we replay every policy from CUDA graphs and verify that they give actions identical to eager execution on 100 fixed observations.

Cosmos3-Nano and Motus denoise future video jointly with the actions at every call and take 1,195 and 766\,ms, whereas \method takes 240\,ms and is therefore 5.0$\times$ and 3.2$\times$ faster.
Each policy runs with its official number of denoising steps (\cref{tab:supp_latency}), with which it reaches its reported success.
Per executed action, \method takes 20.0\,ms (240\,ms for 12 actions) and Cosmos3-Nano 74.7\,ms (1,195\,ms for 16).
{With 5, 10, and 20 instead of 30 denoising steps, Cosmos3-Nano takes 253, 441, and 818\,ms per chunk and loses 19.4, 6.9, and 1.8 points of mean success in the harness of \cref{tab:supp_harness}, so no step count makes it as fast as \method without a large loss. On the same GPU, LaWAM, X-VLA, and $\pi_{0.5}$ take 139, 98, and 186\,ms per chunk, so these policies without a video generator are faster than \method, which is on par with Fast-WAM as the fastest policy built on a video world model.}
{With 5 or 2 Euler steps instead of 10, the chunk latency of \method drops to 157 or 111\,ms, and the mean success of its shared-recipe policy in \cref{tab:supp_harness} changes by $-0.4$ or $-2.9$ points (first training seed).}
Cosmos3-Nano loses success with fewer than its 30 steps, so matching the number of steps would compare policies of unequal quality.

Fast-WAM also skips video generation at test time, and \method is on par with it (243\,ms) although it has more parameters.
The vision encoder and reasoner of \method run only once per call, and each of its ten denoising steps runs only the lightweight expert, whereas Fast-WAM first encodes every observation with the VAE of its video model.

On LIBERO with two views, \method takes 250\,ms, on par with Fast-WAM (248\,ms) and 3.8$\times$ faster than Cosmos3-Nano (957\,ms), so the second view adds only 10\,ms.
There, each policy executes several actions of every chunk before it replans (12 of 16 for \method, all 16 for Cosmos3-Nano, and 10 of 32 for Fast-WAM), so \method also executes the most actions per second: 48, against 40 for Fast-WAM and 17 for Cosmos3-Nano. These rates also depend on how many actions of a chunk each policy executes, whereas the latency per chunk does not depend on this number.

\begin{table}[tp]
  \caption{\textbf{Inference latency} (ms) per action chunk on one A800 GPU at batch size 1, with one view on SimplerEnv and two on LIBERO. Params: without the VAE; Video: denoises future video at test time; Steps: denoising steps per call. On SimplerEnv, a chunk has 16 actions for Cosmos3-Nano and ours and 8 for Motus and Fast-WAM; --: not measured.}
  \label{tab:supp_latency}
  \tablestyle{3.5pt}{1.1}
  \begin{tabular}{lccccc}
    \toprule
    Method & Params & Video & Steps & SimplerEnv & LIBERO \\
    \midrule
    Cosmos3-Nano~\citep{agarwal2026cosmos} & 16B & yes & 30 & 1,195 & 957 \\
    Motus~\citep{bi2025motus} & 8B & yes & 10 & 766 & \na \\
    Fast-WAM~\citep{yuan2026fast} & 6B & no & 10 & 243 & 248 \\
    \oursrow \textbf{Ours} & 9B & no & 10 & 240 & 250 \\
    \bottomrule
  \end{tabular}
\end{table}
\endgroup

\begin{table*}[tp]
  \caption{\textbf{Future prediction with a smaller base model} on the 120 held-out test cases (\cref{sec:supp_testset}). Text: Cosmos3-Nano conditioned by its reasoner on the caption. Ours (Nano): our gateway of 256 queries for Cosmos3-Nano, as in Table~2 of the main paper. Ours (Edge): our gateway of 64 queries for Cosmos3-Edge. Best in \textbf{bold}.}
  \label{tab:supp_edge_gateway}
  \tablestyle{6pt}{1.15}
  \begin{adjustbox}{max width=\textwidth}%
  \begin{tabular}{l ccc ccc ccc}
    \toprule
    & \multicolumn{3}{c}{PSNR$\uparrow$} & \multicolumn{3}{c}{SSIM$\uparrow$} & \multicolumn{3}{c}{FVD$\downarrow$} \\
    \cmidrule(lr){2-4}\cmidrule(lr){5-7}\cmidrule(lr){8-10}
    Videos & Text & Ours (Nano) & Ours (Edge) & Text & Ours (Nano) & Ours (Edge) & Text & Ours (Nano) & Ours (Edge) \\
    \midrule
    Web (40) & \best{14.33} & 14.05 & 13.73 & \best{0.296} & 0.269 & 0.256 & \best{1124.3} & 1136.9 & 1313 \\
    Egocentric (40) & 17.88 & \best{17.91} & 16.98 & 0.521 & \best{0.530} & 0.499 & 1416.9 & \best{1285.2} & 1364 \\
    Robot (40) & 15.98 & \best{16.26} & 16.10 & 0.666 & \best{0.671} & 0.655 & 1390.4 & \best{1133.4} & 1313 \\
    \bottomrule
  \end{tabular}\end{adjustbox}
\end{table*}

\begin{table*}[tp]
  \caption{\textbf{Robotic control with a smaller base model}: success rates (\%) in the format of Table~1 of the main paper. Params: the deployed policy, which for ours excludes the generator of its base WAM; parameter counts are not ranked. LIBERO gives the average over the four suites, and LIBERO-Plus the average over the seven perturbation dimensions. VM and VA: Google Robot visual matching and variant aggregation over all four tasks (\cref{tab:simpler}). Best in \textbf{bold}; --: not applicable.}
  \label{tab:supp_edge_policy}
  \tablestyle{5pt}{1.15}
  \begin{adjustbox}{max width=\textwidth}%
  \begin{threeparttable}
  \begin{tabular}{lccc cc cc ccc}
    \toprule
    & & & & & & \multicolumn{2}{c}{RoboTwin~2.0} & \multicolumn{3}{c}{SimplerEnv} \\
    \cmidrule(lr){7-8}\cmidrule(lr){9-11}
    Model & Base WAM & Queries & Params & LIBERO & LIBERO-Plus & Clean & Rand. & WidowX & Google VM & Google VA \\
    \midrule
    Cosmos3-Nano~\citep{agarwal2026cosmos}$^*$ & \na & \na & 16B & 97.7 & 90.7 & 86.3 & 85.5 & 72.3 & 78.3 & 71.3 \\
    \oursrow \textbf{Ours} & Cosmos3-Nano & 256 & 9B & \best{99.1} & \best{91.5} & \best{91.4} & \best{90.2} & \best{79.9} & \best{85.1} & \best{80.4} \\
    Ours & Cosmos3-Edge & 64 & 4B & 93.3 & 73.6 & 79.6 & 78.7 & 71.1 & 81.1 & 74.8 \\
    \bottomrule
  \end{tabular}
  \begin{tablenotes}[flushleft]\footnotesize
    \item[$*$] Reproduced by us under the protocol of \cref{sec:supp_protocols}, as in Table~1 of the main paper.
  \end{tablenotes}
  \end{threeparttable}\end{adjustbox}
\end{table*}

\subsection{Smaller Base Model}
\label{sec:supp_edge}

To test whether \method carries over to a smaller base model of the Cosmos~3 family~\citep{agarwal2026cosmos}, we also build it on Cosmos3-Edge and reduce the gateway from 256 to 64 queries.
Every evaluation follows \cref{sec:supp_testset} for future prediction and \cref{sec:supp_protocols} for robotic control.
All three models of \cref{tab:supp_edge_policy} follow the default recipe (\cref{tab:supp_recipes}) for a fair comparison, and Cosmos3-Nano trains the modules of its official recipe with its reasoner frozen. As in Table~1 of the main paper, this Cosmos3-Nano starts from our midtraining only on SimplerEnv (\cref{sec:supp_train_s2}).
The Edge-based policy has 4B parameters. Like the 9B policy on Cosmos3-Nano (\cref{sec:supp_params}), it keeps the reasoner of its base WAM and adds an action expert, so this count excludes the generator of Cosmos3-Edge.
{It runs its own Stage~1 on all Stage-1 clips and its own midtraining on the robot data of \method, both with the same schedules as our Stage~1 and midtraining runs on Cosmos3-Nano.}

\paragraph{Future prediction.}
\Cref{tab:supp_edge_gateway} extends Table~2 of the main paper with the gateway of Cosmos3-Edge.
With a smaller generator and a quarter of the queries, it stays close to the gateway of Cosmos3-Nano, within 0.93\,dB in PSNR and 0.031 in SSIM on every domain, and over all 120 cases it reaches 15.60\,dB and 0.470.
On robot videos, it exceeds the text-conditioned Cosmos3-Nano in PSNR (16.10 \vs 15.98\,dB) and FVD (1313 \vs 1390), and on egocentric videos in FVD (1364 \vs 1417).

\paragraph{Robotic control.}
\Cref{tab:supp_edge_policy} extends Table~1 of the main paper with the Edge-based policy.
It is comparable to the 16B Cosmos3-Nano in both Google Robot settings, with 2.8 and 3.5 more points in visual matching and variant aggregation over all four tasks, and close to it on WidowX (71.1\% against 72.3\%).
On LIBERO, LIBERO-Plus, and RoboTwin~2.0, it stays below both \method and Cosmos3-Nano, which is consistent with a benefit of the larger base model on these benchmarks.

\paragraph{Confound and scope.}
This comparison changes two factors at once: the Edge-based policy has both a smaller base model and a quarter of the queries.
On Cosmos3-Nano, \method was not tested with 64 queries. With 128 queries, it stays within 0.8 points of 256 queries on LIBERO, LIBERO-Plus, and RoboTwin~2.0, whereas 16 queries lose 6.5 to 20.5 points (row~7 of Table~4 of the main paper).
Part of the gap of the Edge-based policy may therefore come from its smaller gateway rather than from its smaller base model.
\Cref{tab:supp_edge_policy} has no Edge-based policy without Stage~1 and no Cosmos3-Edge baseline under the protocol of \cref{sec:supp_protocols}.
It shows that the recipe of \method trains a working policy on a second base model, and it does not measure the gain of Stage~1 at this scale.
Our evidence for the latent gateway comes from two models of the Cosmos~3 family, Cosmos3-Nano and Cosmos3-Edge.
Both condition their generator on the states of a vision-language reasoner in every layer, and the expert of Stage~2 reads the visual states $V_l$ of this reasoner (Secs.~3.1 and~3.3 of the main paper).
Applying \method to a world model whose generator is conditioned by a text encoder would require another source of visual states for the action expert to read.

\subsection{Matched Comparisons with the Base WAM}
\label{sec:supp_matched}

Besides the gateway and the relaxed step limits of Cosmos3-Nano (\cref{sec:supp_protocols}), \method differs from Cosmos3-Nano on SimplerEnv in one design choice and in two settings. As the design choice, it fine-tunes its reasoner, whereas Cosmos3-Nano keeps its reasoner frozen.
Both policies execute action chunks without ensembling, 12 of 16 actions for \method and all 16 for Cosmos3-Nano (\cref{sec:supp_inference,tab:supp_recipes}). \method also trains one policy for both robots, whereas Cosmos3-Nano trains one per robot (\cref{tab:supp_recipes}).
\Cref{tab:supp_matched} controls the reasoner in both directions for the two policies.

With a trainable reasoner, the success of Cosmos3-Nano changes by at most 0.5 points, and it still trails \method by 7.1 to 8.9 points.
Fine-tuning the reasoner therefore does not explain the advantage of \method over its base WAM.
Conversely, \method relies on fine-tuning its reasoner: with a frozen reasoner, its success drops to 41.0\%, 55.6\%, and 52.4\%.
We attribute this drop to the domain gap between video and action, since the queries are trained in Stage~1 on videos without actions and a frozen reasoner cannot adapt the states that the expert reads to control.
Row~11 of Table~4 of the main paper shows the same effect on LIBERO and LIBERO-Plus, where success drops to 87.3\% and 61.0\%.

The Cosmos3-Nano of \cref{tab:simpler} already starts from our midtraining. \Cref{tab:supp_matched_all} also starts it from our midtraining on LIBERO, LIBERO-Plus, and RoboTwin~2.0 and post-trains it with the default recipe. With the same midtraining, Cosmos3-Nano gains {0.4} to {1.9} points but still trails \method on LIBERO and RoboTwin~2.0, whereas on LIBERO-Plus the gap is within seed variation. {Over three seeds, the standard deviations of this Cosmos3-Nano are 0.2, 0.3, and 0.6 points, so the gaps on LIBERO and RoboTwin~2.0 are significant (Welch's $t$-test, $p<0.01$), whereas the 0.4-point gap on LIBERO-Plus is not significant ($p{=}0.18$).}

\begin{table*}[tp]
  \caption{\textbf{Base WAM with our midtraining on every benchmark}: success rates (\%), each the mean over three training seeds. On SimplerEnv, the Cosmos3-Nano of Table~1 of the main paper already starts from our midtraining. Google Robot: the three tasks of Table~1; RoboTwin~2.0: mean of clean and randomized scenes.}
  \label{tab:supp_matched_all}
  \tablestyle{6pt}{1.1}
  \begin{tabular}{lcccccc}
    \toprule
    Policy & LIBERO & LIBERO-Plus & RoboTwin~2.0 & WidowX & Google VM & Google VA \\
    \midrule
    Cosmos3-Nano (Table~1) & 97.7 & 90.7 & 85.9 & 72.3 & 82.1 & 74.6 \\
    \quad + our midtraining & {98.1} & {91.1} & {87.8} & 72.3 & 82.1 & 74.6 \\
    \oursrow \textbf{Ours} & 99.1 & 91.5 & 90.8 & 79.9 & 83.7 & 77.9 \\
    \bottomrule
  \end{tabular}
\end{table*}

\begin{table}[tp]
  \caption{\textbf{Matched comparisons with the base WAM on SimplerEnv}: success rates (\%). Each variant changes one difference between \method and Cosmos3-Nano; Google Robot: all four tasks, as in \cref{tab:simpler}.}
  \label{tab:supp_matched}
  \tablestyle{5pt}{1.1}
  \begin{threeparttable}
  \begin{tabular}{lccc}
    \toprule
    Policy & WidowX & Google VM & Google VA \\
    \midrule
    Cosmos3-Nano$^*$ (\cref{tab:simpler}) & 72.3 & 78.3 & 71.3 \\
    \quad + trainable reasoner & 71.8 & 78.0 & 71.5 \\
    \midrule
    \oursrow \textbf{Ours} (\cref{tab:simpler}) & 79.9 & 85.1 & 80.4 \\
    \quad frozen reasoner & 41.0 & 55.6 & 52.4 \\
    \bottomrule
  \end{tabular}
  \begin{tablenotes}[flushleft]\footnotesize
    \item[$*$] Reproduced by us under the protocol of \cref{sec:supp_protocols}.
  \end{tablenotes}
  \end{threeparttable}
\end{table}

\section{Real-World Experiments}
\label{sec:supp_real}

We test every method on a real UR7e arm with five tasks (Sec.~4.4 of the main paper). This section describes the hardware and the tasks (\cref{sec:supp_real_setup}), the demonstrations (\cref{sec:supp_real_data}), the evaluation protocol (\cref{sec:supp_real_protocol}), the experiment interface that runs and records every trial (\cref{sec:supp_real_ui}), how the predictions of every policy are turned into robot motion (\cref{sec:supp_real_exec}), how this execution keeps the arm from shaking (\cref{sec:supp_real_shake}), and two controls (\cref{sec:supp_real_controls}).

\begin{figure*}[t]
  \centering
  \begin{adjustbox}{max width=\textwidth}\begin{tikzpicture}[x=1in, y=1in, >=stealth,
      box/.style={draw=clpblue, line width=0.7pt, rounded corners=2.5pt, fill=white, text=clpnavy,
                  font=\footnotesize, align=center, inner sep=3pt, minimum height=0.62in, text width=0.98in},
      hl/.style={box, fill=clplight!70},
      dev/.style={draw=clpnavy, line width=0.7pt, rounded corners=2.5pt, fill=clpnavy, text=white,
                  font=\footnotesize\bfseries, align=center, inner sep=3pt, minimum height=0.55in, text width=0.52in},
      flow/.style={->, draw=clpnavy, line width=0.7pt},
      lab/.style={font=\scriptsize, text=clpblue, align=center, inner sep=1pt}]
    \node[box, minimum height=0.95in, text width=1.05in] (pol) at (0.60, 1.55)
      {\textbf{Policy}\\(any method)\\[3pt]\textit{in}: 3 cameras,\\robot state\\[3pt]\textit{out}: targets\\stamped with $t_{\text{obs}}$};
    \node[hl]  (s1) at (1.88, 1.55) {\textbf{(1) Pick the target}\\for the current time\\$k=\lfloor (t-t_{\text{obs}})/\Delta t\rfloor$};
    \node[hl]  (s2) at (3.03, 1.55) {\textbf{(2) Error to velocity}\\SO(3) pose error\\$/\Delta t$, speed caps};
    \node[hl]  (s3) at (4.18, 1.55) {\textbf{(3) Smooth}\\moving average,\\kept across predictions};
    \node[box] (s4) at (5.33, 1.55) {\textbf{(4) Check, send}\\workspace check,\\\texttt{speedL} at 15\,Hz};
    \node[dev] (arm) at (6.43, 1.55) {UR7e\\arm};
    \draw[flow] (pol.east |- s1) -- (s1);
    \draw[flow] (s1) -- (s2); \draw[flow] (s2) -- (s3); \draw[flow] (s3) -- (s4); \draw[flow] (s4) -- (arm);
    \node[hl, text width=2.13in, minimum height=0.50in] (g1) at (2.46, 0.55) {\textbf{Gripper}: opening $g\in[0,1]$ becomes\\a position on the 0--255 scale};
    \node[hl, minimum height=0.50in] (g2) at (4.18, 0.55) {\textbf{Send on change}\\no repeated commands};
    \node[dev] (grip) at (6.43, 0.55) {gripper};
    \draw[flow] (pol.south) |- (g1.west);
    \draw[flow] (g1) -- (g2); \draw[flow] (g2) -- (grip);
    \node[box, draw=clperr, text=clperr, text width=1.78in, minimum height=0.50in] (stop) at (5.84, 2.52)
      {\textbf{Stop at once}:\\missing heartbeat, stale feedback,\\expired prediction, far target};
    \draw[->, draw=clperr, line width=0.7pt] (stop.south -| arm) -- (arm.north);
    \node[lab, text=clperr, anchor=east] at (6.38, 2.03) {skips smoothing};
    \node[draw=clpblue, fill=clplight!70, minimum width=0.22in, minimum height=0.13in, inner sep=0pt] (lg) at (0.20, 2.80) {};
    \node[lab, anchor=west, text=clpnavy] at (lg.east) {\,steps that reduce shaking};
    \begin{scope}[shift={(3.40, 2.13)}, x=0.15in, y=0.021in]
      \node[font=\scriptsize\bfseries, text=clpnavy, anchor=south west] at (-1.0, 41) {(3) after a new prediction};
      \draw[->, draw=clpnavy!70, line width=0.5pt] (-1, 0) -- (8.8, 0) node[right, lab, text=clpnavy] {steps};
      \draw[->, draw=clpnavy!70, line width=0.5pt] (-1, 0) -- (-1, 40);
      \node[lab, text=clpnavy, anchor=east] at (-1.25, 35) {35\,mm/s};
      \draw[draw=clpnavy!50, line width=0.4pt] (-1.2, 35) -- (-0.8, 35);
      \draw[dashed, draw=clpblue, line width=0.8pt] (-1, 0) -- (0.5, 0) -- (0.5, 35) -- (8.2, 35);
      \draw[draw=clpnavy, line width=1.0pt] plot coordinates {(0,0) (1,17.5) (2,26.25) (3,30.63) (4,32.81) (5,33.91) (6,34.45) (7,34.73) (8,34.86)};
      \foreach \x/\y in {0/0, 1/17.5, 2/26.25, 3/30.63, 4/32.81, 5/33.91, 6/34.45, 7/34.73, 8/34.86}
        \fill[clpnavy] (\x, \y) circle (1.3pt);
      \node[lab, anchor=south] at (6.2, 35.5) {target};
      \node[lab, anchor=north west, text=clpnavy] at (2.3, 25) {sent};
    \end{scope}
    \draw[dashed, draw=clpblue, line width=0.5pt] (s3.north) -- (4.18, 2.09);
  \end{tikzpicture}\end{adjustbox}
  \caption{\textbf{Shared real-robot execution.} Every policy runs through the same controller at 15\,Hz. It (1) picks the target meant for the current time, (2) turns the pose error into a capped velocity, (3) smooths this velocity, and (4) checks and sends it. The gripper follows a continuous position that is sent only when it changes. Shaded steps reduce shaking, and stops skip the smoothing. \emph{Top:} after a new prediction, smoothing turns a jump of the target velocity into a short ramp; the sent velocity reaches 95\% of the target after five steps (0.33\,s).}
  \label{fig:supp_real_exec}
\end{figure*}
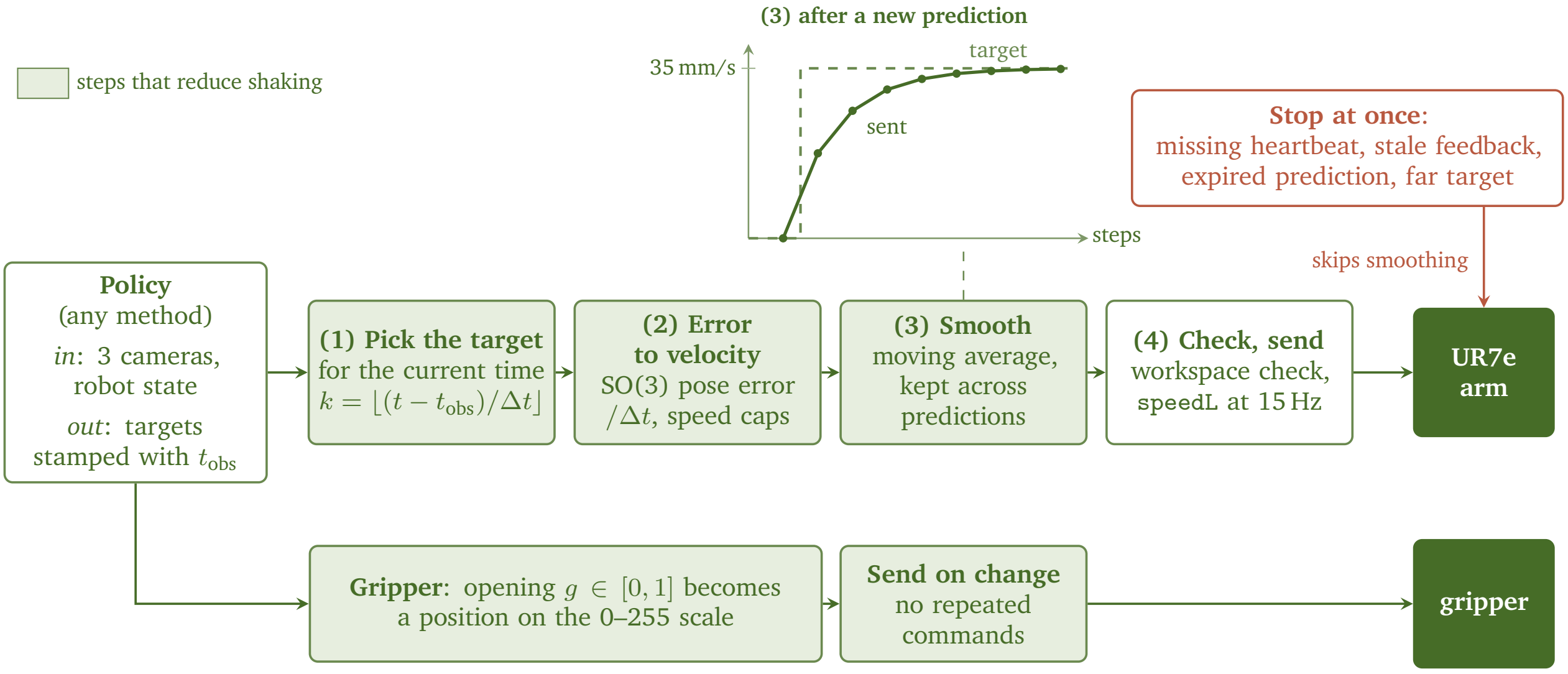

\subsection{Hardware and Tasks}
\label{sec:supp_real_setup}

The robot is a UR7e arm with a parallel gripper. Three cameras record the scene at 15 frames per second: a fixed camera that sees the whole table (1280$\times$720) and two cameras on the wrist that see the gripper and the objects up close (640$\times$480). The five tasks need different skills, namely grasping, pushing, stacking, and assembling:
\begin{itemize}
  \item \emph{Pushing block to target}: push a red block across a board to its handle cutout.
  \item \emph{Stacking green cup on blue}: pick one of three cups and nest it into another one. The instruction asks the robot to stack the green cup onto the blue one.
  \item \emph{Assembling rings on peg}: place two rings onto the same peg of a peg board.
  \item \emph{Covering block with cup}: place an upside-down cup over a red block.
  \item \emph{Placing starfruit on plate}: pick a starfruit and place it on a plate next to a distractor apple.
\end{itemize}
The ring task is the hardest one, because the gripper has to line up each ring with a narrow peg before it lets go. The objects are placed differently in each of the 10 evaluation layouts of a task (\cref{sec:supp_real_protocol}), with new positions, orientations, and arrangements, so a policy cannot succeed by repeating one fixed motion.

\subsection{Demonstrations and Training}
\label{sec:supp_real_data}

For each task, we record 50 demonstrations by teleoperating the arm; \cref{fig:supp_real_demos,fig:supp_real_demos2} show three of them per task. Every method, including $\pi_{0.5}$~\citep{intelligence2025pi_}, Diffusion Policy~\citep{chi2025diffusion}, DiT4DiT~\citep{ma2026dit4dit}, and Fast-WAM~\citep{yuan2026fast}, is trained on exactly these demonstrations. \method starts from its midtrained model, like all its post-training runs (\cref{sec:supp_posttrain}). {Every method is trained as one multi-task policy for the five tasks with its own training recipe (the released one for the baselines), and for each baseline we choose the number of executed actions per query among three values on 10 practice trials per task before the evaluation (\cref{tab:supp_real_settings}). Every trial has a time limit of 120\,s.}

\subsection{Evaluation Protocol}
\label{sec:supp_real_protocol}

Each method is trained with 4 random seeds, and each seed is tested from 10 initial object layouts. This gives 40 trials per task and 200 trials per method, and the success rate of a task is the fraction of its 40 trials that succeed. All trials run through the interface of \cref{sec:supp_real_ui}, which records every run. {All methods start from the same 10 layouts, which an operator sets up from a printed sheet before each trial.}
With 200 trials per method, the binomial (Wilson) 95\% intervals of the average success are [75.0, 85.8] for \method, [47.6, 61.3] for $\pi_{0.5}$, [41.7, 55.4] for Fast-WAM, [27.8, 40.8] for DiT4DiT, and [18.2, 29.8] for Diffusion Policy, so the gain over $\pi_{0.5}$ ($26.5\pm8.8$ points, a normal-approximation 95\% interval) is significant.
{A bootstrap that resamples training seeds and layouts together (10,000 resamples) gives a 95\% interval of [19.3, 33.6] points for the gain over $\pi_{0.5}$. \Cref{tab:supp_real_seeds} lists the average success of each training seed.} These per-seed averages vary little because every training seed follows the same training protocol and all trials run through the same experiment interface (\cref{sec:supp_real_ui}) on the same 10 layouts per task. {Besides the 1,000 scored trials behind Table~3 of the main paper, 21 runs were discarded for hardware faults or operator errors before the outcome was decided (\method 4, $\pi_{0.5}$ 5, Fast-WAM 3, DiT4DiT 6, and Diffusion Policy 3) and rerun from the same layout, and none remained pending. The operator labels each outcome right after the run by the success condition of the task (\cref{sec:supp_real_setup}), and the software emergency stop ended 7 trials, all counted as failures.}

\begin{table}[t]
  \caption{\textbf{Real-robot success per training seed} (\%, average over the five tasks, 50 trials per seed).}
  \label{tab:supp_real_seeds}
  \centering
  \footnotesize
  \begin{tabular}{@{}lccccc@{}}
    \toprule
    Method & Seed 1 & Seed 2 & Seed 3 & Seed 4 & Mean \\
    \midrule
    Diffusion Policy & 24.0 & 24.0 & 24.0 & 22.0 & 23.5 \\
    DiT4DiT & 30.0 & 38.0 & 34.0 & 34.0 & 34.0 \\
    $\pi_{0.5}$ & {54.0} & {54.0} & {56.0} & {54.0} & 54.5 \\
    Fast-WAM & 46.0 & 50.0 & 50.0 & 48.0 & 48.5 \\
    \oursrow \method & {80.0} & {84.0} & {82.0} & {78.0} & 81.0 \\
    \bottomrule
  \end{tabular}
\end{table}

\begin{table}[t]
  \caption{\textbf{Real-robot training and execution settings} of each method (DP: Diffusion Policy); all methods use the 50 demonstrations per task and the shared controller of \cref{sec:supp_real_exec}.}
  \label{tab:supp_real_settings}
  \centering
  \footnotesize
  \setlength{\tabcolsep}{3pt}
  \begin{tabular}{@{}llccc@{}}
    \toprule
    Method & Initialization & Obs.\ frames & Chunk & Executed \\
    \midrule
    DP & {scratch} & {2} & {16} & {8} \\
    DiT4DiT & {released} & {1} & {16} & {12} \\
    $\pi_{0.5}$ & {released base} & {1} & {50} & {25} \\
    Fast-WAM & {released} & {1} & 32 & {16} \\
    \oursrow \method & our midtraining & {1} & 16 & {12} \\
    \bottomrule
  \end{tabular}
\end{table}

\subsection{Experiment Interface}
\label{sec:supp_real_ui}

\begin{figure*}[p]
  \centering
  \includegraphics[width=0.94\textwidth]{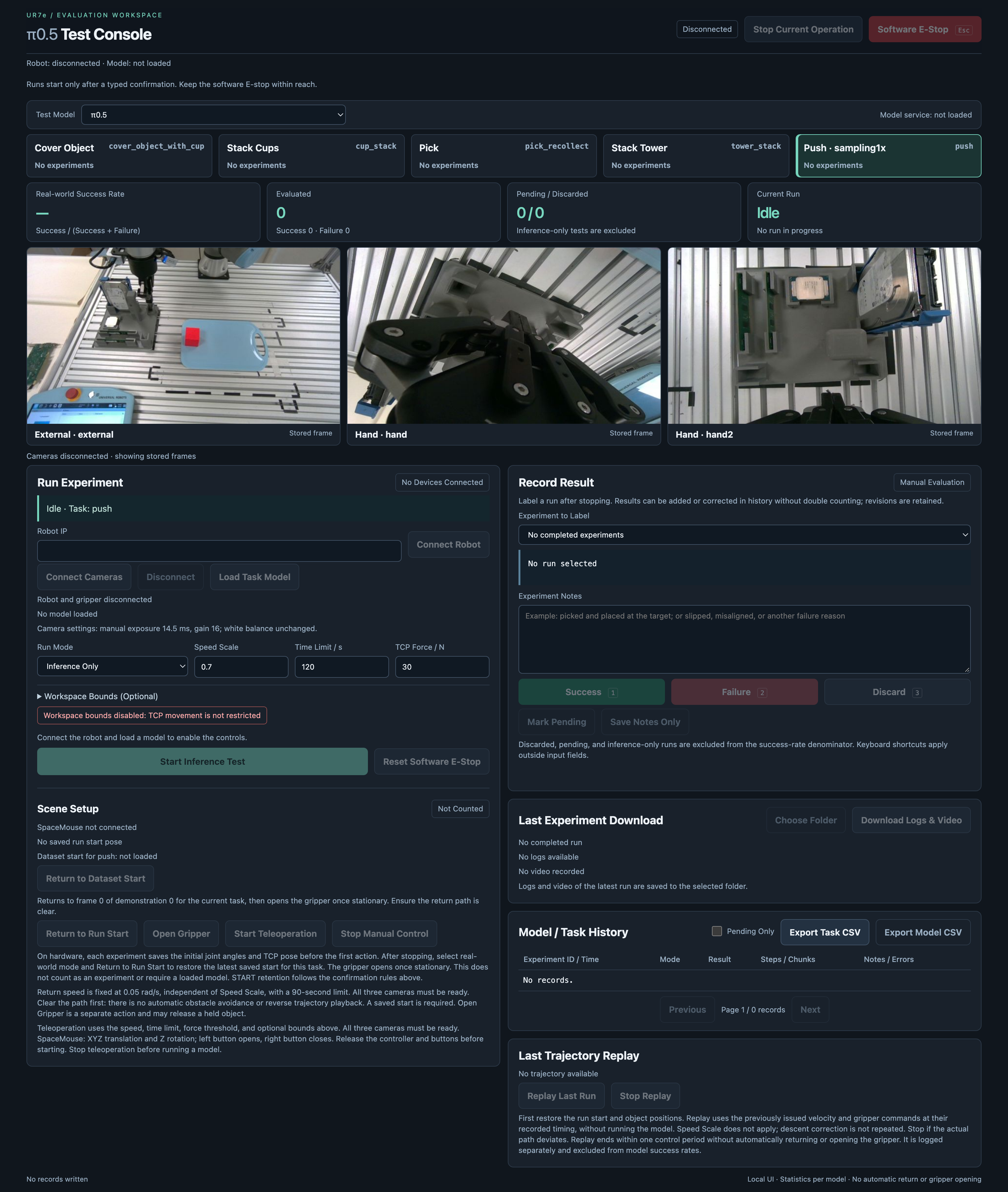}
  \caption{\textbf{Web interface for running and recording the real-world experiments}, shown with $\pi_{0.5}$ on the pushing task.
    Top: the policy and the five tasks with their trial counts (\emph{Stack Tower} is the ring task and \emph{Pick} is the starfruit task), the success rate and the numbers of evaluated, pending, and discarded trials, and the external and the two wrist cameras that the policies receive.
    Left: the run settings and controls and the scene setup. Right: the outcome labeling, the download of the logs and video of the latest run, the history of each policy and task with CSV export, and the trajectory replay.
    The screenshot shows an offline rendering of the interface with English labels, without a robot connection and with its panels rearranged to fit the page, so its controls are inactive, its statistics are empty, and its camera panels show stored frames of a $\pi_{0.5}$ validation run; the robot address and the camera serial numbers are removed for anonymous review.}
  \label{fig:supp_real_ui}
\end{figure*}

\begin{figure*}[p]
  \centering
  \begin{adjustbox}{max width=\textwidth}\begin{tikzpicture}[x=1in, y=1in,
      task/.style={text=clpnavy, inner sep=0pt, font=\small\bfseries, anchor=south west},
      head/.style={text=clpnavy, inner sep=0pt, font=\footnotesize, anchor=south}]
    \def\fw{1.343}\def\fh{0.7554}\def\g{0.04}
    \foreach \lab [count=\c from 0] in {Start,25\%,50\%,75\%,End}
      \node[head] at ({\c*(\fw+\g)+\fw/2},0) {\lab};
    \foreach \name/\title/\eps [count=\k from 0] in {push/{Pushing block to target}/{15,48,01},
        cups/{Stacking green cup on blue}/{00,23,45}, rings/{Assembling rings on peg}/{09,21,44}} {
      \pgfmathsetmacro{\ty}{-0.24-\k*2.71}
      \node[task] at (0,\ty+0.045) {\title};
      \foreach \e [count=\r from 0] in \eps {
        \foreach \i in {0,...,4} {
          \node[anchor=north west, inner sep=0] at ({\i*(\fw+\g)},{\ty-\r*(\fh+\g)})
            {\includegraphics[width=1.343in]{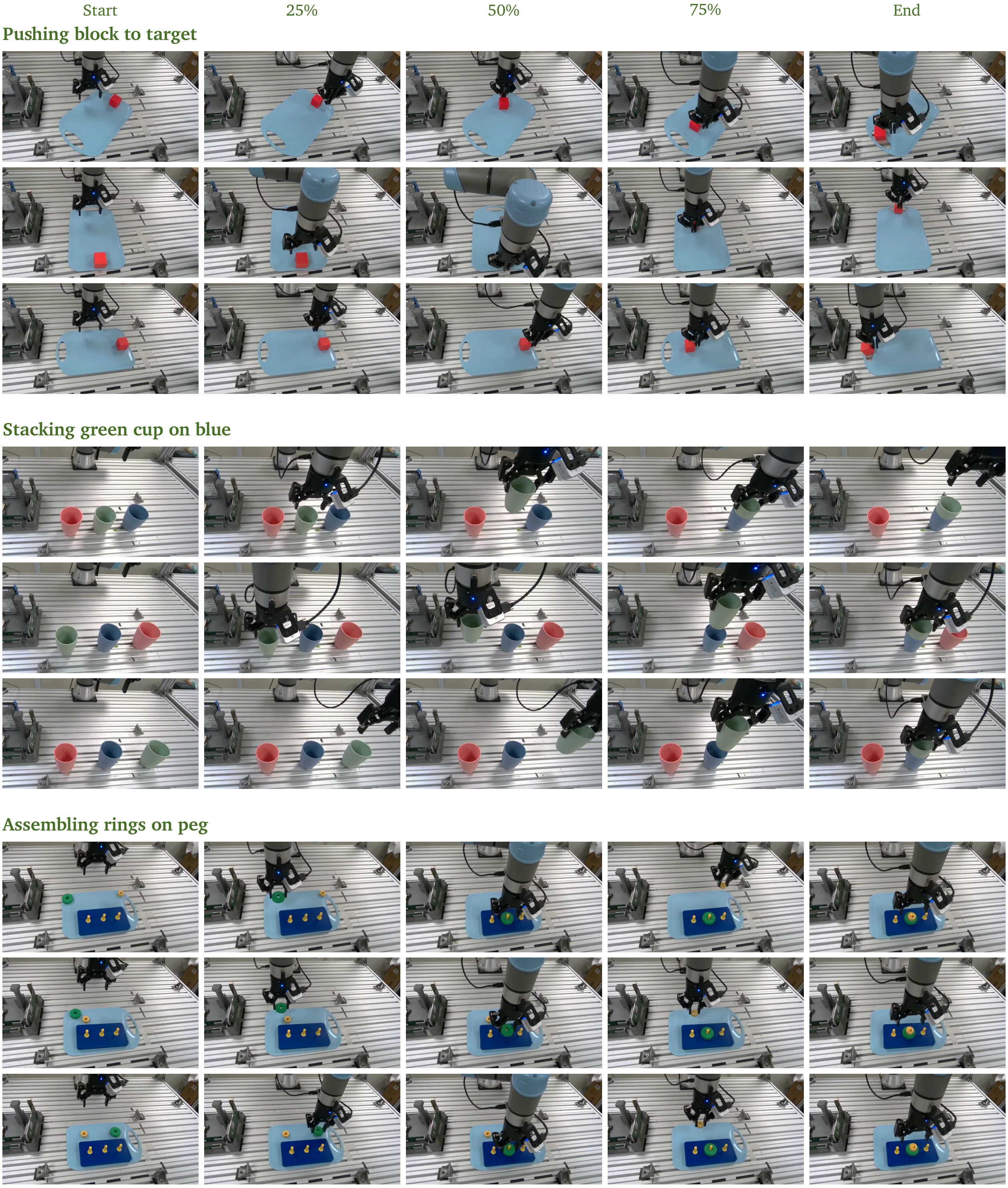}};
        }
      }
    }
  \end{tikzpicture}\end{adjustbox}
  \caption{\textbf{Real-world rollouts with varied layouts and initial states (1/2).} Three teleoperated rollouts per task (rows), seen from the external camera at the start, at 25\%, 50\%, and 75\% of the episode, and at its end (columns). Object positions, board orientations, and cup orders change from episode to episode. \Cref{fig:supp_real_demos2} shows the other two tasks.}
  \label{fig:supp_real_demos}
\end{figure*}

\begin{figure*}[p]
  \centering
  \begin{adjustbox}{max width=\textwidth}\begin{tikzpicture}[x=1in, y=1in,
      task/.style={text=clpnavy, inner sep=0pt, font=\small\bfseries, anchor=south west},
      head/.style={text=clpnavy, inner sep=0pt, font=\footnotesize, anchor=south}]
    \def\fw{1.343}\def\fh{0.7554}\def\g{0.04}
    \foreach \lab [count=\c from 0] in {Start,25\%,50\%,75\%,End}
      \node[head] at ({\c*(\fw+\g)+\fw/2},0) {\lab};
    \foreach \name/\title/\eps [count=\k from 0] in {cover/{Covering block with cup}/{01,47,06},
        fruit/{Placing starfruit on plate}/{03,46,22}} {
      \pgfmathsetmacro{\ty}{-0.24-\k*2.71}
      \node[task] at (0,\ty+0.045) {\title};
      \foreach \e [count=\r from 0] in \eps {
        \foreach \i in {0,...,4} {
          \node[anchor=north west, inner sep=0] at ({\i*(\fw+\g)},{\ty-\r*(\fh+\g)})
            {\includegraphics[width=1.343in]{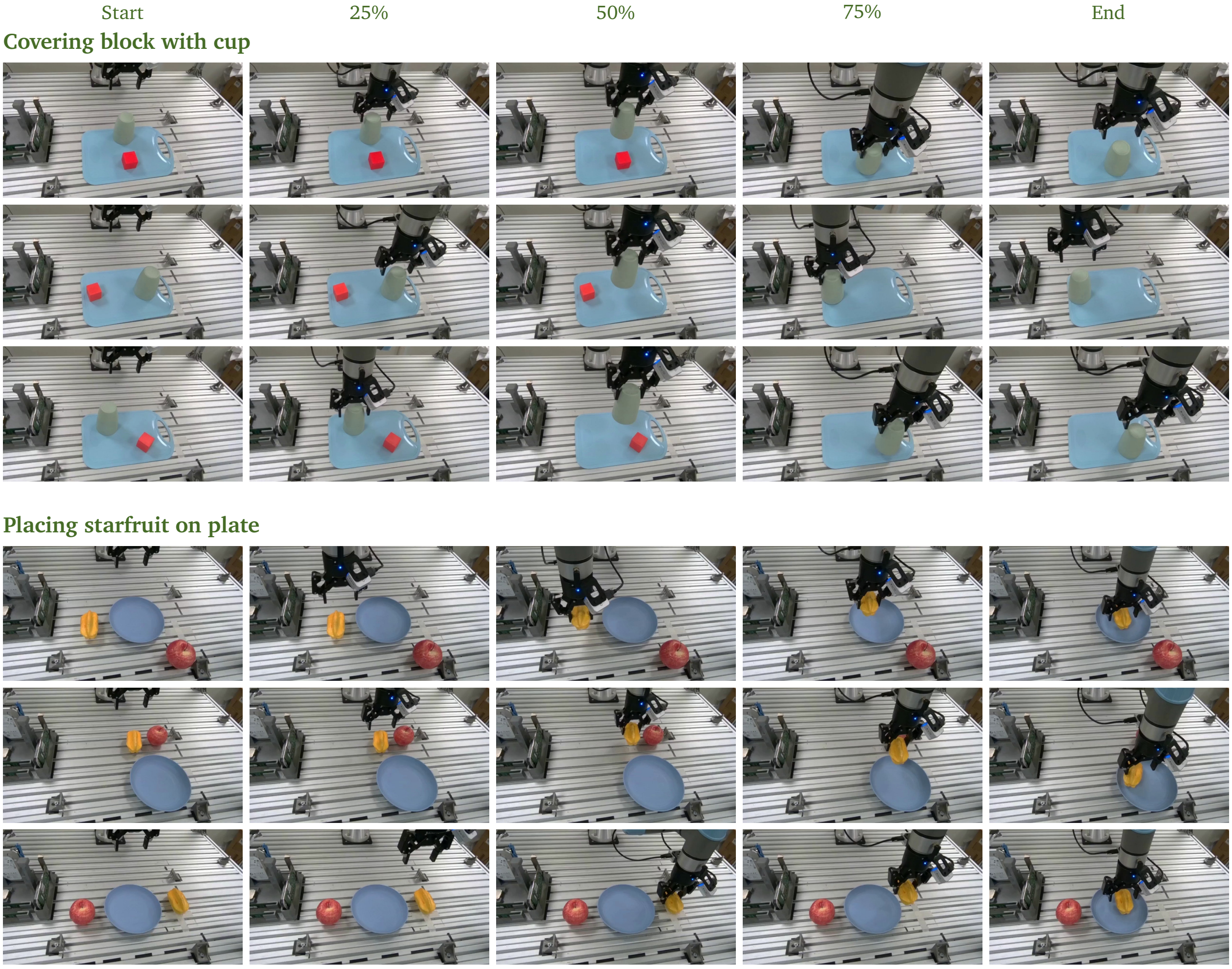}};
        }
      }
    }
  \end{tikzpicture}\end{adjustbox}
  \caption{\textbf{Real-world rollouts with varied layouts and initial states (2/2)}, continued from \cref{fig:supp_real_demos}: the covering and placing tasks.}
  \label{fig:supp_real_demos2}
\end{figure*}

To make the real-world experiments reproducible and traceable, we run the trials of all methods through one web interface (\cref{fig:supp_real_ui}).
It applies the same run settings to every policy, namely the speed scale, the time limit, the force limit of the end effector, and optional additional workspace bounds on top of the limits that the controller always checks (\cref{sec:supp_real_exec}), and it starts a run on the robot only after the operator types a confirmation, with a software emergency stop available at all times.
Before a trial, it can return the arm to the start pose of the task, either the first frame of a demonstration or the saved start of the previous run, whose joint angles and end-effector pose it records before the first action, and the operator can move the arm with a SpaceMouse; neither step counts as a trial.
After each run, the operator labels it as a success, a failure, or a discarded trial, or leaves it pending, and can add notes. Labels can be corrected later without double counting, and every revision is kept.
The interface computes the success rate of each policy and task from these labels alone, excluding discarded, pending, and inference-only runs, and it exports the history of each policy and task with the time, mode, result, executed steps and chunks, and notes of every run; the logs and video of the latest run can be downloaded as well.
A run can also be replayed from its recorded commands without the policy, and such replays never count as trials.
Every trial thus runs under the same settings and leaves a record that can be audited.

\subsection{Policy Execution}
\label{sec:supp_real_exec}

All methods run through the same controller (\cref{fig:supp_real_exec}); only the settings of each policy, such as how many past frames it sees and how many actions it predicts at once, differ. Every policy outputs a short sequence of future targets; {policies that predict changes relative to the current pose, such as \method, are first converted into absolute targets.} Each target is a pose of the gripper in the robot base frame, with a position in meters and an orientation as a rotation vector, plus a gripper opening between 0 (closed) and 1 (open). The controller runs at 15 steps per second ($\Delta t{=}1/15$\,s) and, at every step, does four things:
\begin{enumerate}
  \item \textbf{Pick the target for the current time.} Each prediction carries the time $t_{\text{obs}}$ at which its camera images were taken. The model needs time to compute it, so its first targets already lie in the past when it arrives. The controller therefore uses target $k=\lfloor (t-t_{\text{obs}})/\Delta t\rfloor$, the one meant for the current time $t$, and never sends a target whose scheduled time has already passed.
  \item \textbf{Turn the target into a velocity.} The controller compares the target with the current pose of the gripper. The position error is $\mathbf{e}_p=\mathbf{p}^\star-\mathbf{p}$, and the rotation error $\mathbf{e}_R=\operatorname{Log}(R^\star R^{-1})$ is the rotation from the current orientation to the target, computed on SO(3), since subtracting two rotation vectors can give a wrong answer. Dividing both errors by $\Delta t$ gives the velocity that would close the gap in one step. This velocity is capped at 0.05\,m/s for translation and 0.15\,rad/s for rotation, separately because the two have different units, and is then scaled by {0.7}.
  \item \textbf{Smooth the velocity.} The command moves only halfway from the last sent velocity toward the new one, $\mathbf{u}_k=\mathbf{u}_{k-1}+\alpha\,(\mathbf{u}^\star_k-\mathbf{u}_{k-1})$ with $\alpha{=}0.5$, which is an exponential moving average.
  \item \textbf{Check and send.} The smoothed velocity is checked against the workspace limits and sent to the arm as a \texttt{speedL} command with an acceleration of 0.5\,m/s$^2$ and a command time of $\Delta t/2$.
\end{enumerate}
The gripper is handled separately and is not smoothed. Its predicted opening $g$ becomes a position of the gripper, $\operatorname{round}\big(o+(1-g)(c-o)\big)$, between the calibrated open and closed positions $o$ and $c$ on its 0--255 scale, and this position is sent only when it changes. \Cref{tab:supp_real_exec} lists the settings shared by all methods and tasks.

\begin{table}[t]
  \caption{\textbf{Real-robot execution} shared by all methods and tasks. Policy defaults, such as the observation horizon and the action-chunk length, are not listed.}
  \label{tab:supp_real_exec}
  \tablestyle{4pt}{1.1}
  \begin{tabular}{ll}
    \toprule
    Setting & Value \\
    \midrule
    Control rate & 15\,Hz \\
    Action selection & by observation time \\
    Rotation error & on SO(3) \\
    Position and rotation gain & $1/\Delta t=15$\,s$^{-1}$ \\
    Speed limits before scaling & 0.05\,m/s and 0.15\,rad/s \\
    Speed scale & {0.7} \\
    Time limit per trial & {120}\,s \\
    End-effector force limit & {30}\,N \\
    Velocity smoothing & EMA, $\alpha=0.5$ \\
    Target rejection & 0.10\,m or 0.52\,rad \\
    Arm command & \texttt{speedL}, 0.5\,m/s$^2$, $\Delta t/2$ \\
    Gripper command & position in $[0,255]$, sent on change \\
    \bottomrule
  \end{tabular}
\end{table}

\subsection{Avoiding Shaking}
\label{sec:supp_real_shake}

A policy that predicts a sequence of future actions can make the arm shake even when each prediction is reasonable on its own. Three causes matter in practice. First, two consecutive predictions never agree exactly, so the target jumps whenever a new prediction replaces the old one. Second, the arm reacts strongly to small errors: because the error is divided by one control step, a position error of only 3.3\,mm already asks for the full speed of 0.05\,m/s. Third, the predicted gripper opening is a continuous position, and treating it as an open-or-close switch makes the gripper jump between its two extremes. The execution of \cref{sec:supp_real_exec} handles each cause, as the shaded steps of \cref{fig:supp_real_exec} mark:
\begin{itemize}
  \item \textbf{Targets aligned in time.} Using the target meant for the current time keeps the arm on the newest plan without replaying old targets, which would pull the arm back toward where it should have been earlier.
  \item \textbf{Smoothing across predictions.} The moving average keeps its value when a new prediction arrives, so a jump of the target becomes a short ramp of the velocity instead of a sudden reversal. A jump of the target velocity from 0 to 35\,mm/s reaches 95\% after five steps (0.33\,s), and the added delay is about one control step (0.07\,s).
  \item \textbf{Speed caps.} The caps limit how fast the arm can move toward any target, so a single wrong target cannot cause a fast motion of the arm.
  \item \textbf{Continuous gripper positions.} The gripper follows the predicted opening as a position, and the same position is not sent twice, so the gripper neither snaps between open and closed nor receives a stream of repeated commands.
\end{itemize}
Smoothing never delays safety. A stop command skips the moving average and halts the arm at once, and the controller also stops on a missing heartbeat, stale robot feedback, an expired prediction, or a target more than 0.10\,m or 0.52\,rad away from the current pose. The moving average starts from zero in every trial and is updated only after a command has been sent successfully, so a failed command leaves no stale velocity behind in the moving average.

\subsection{Real-World Controls}
\label{sec:supp_real_controls}

{To see how much of the gain comes from Stage~1, we also train the variant without Stage~1 (row~8 of Table~4 of the main paper, 0\%) and Cosmos3-Nano, both from our midtraining, on the same demonstrations and test them with the same protocol (\cref{tab:supp_real_controls}).} Stage~1 accounts for {17.0} of the 26.5 points by which \method exceeds $\pi_{0.5}$, and the largest drop without it is on the precise ring task.

\begin{table}[t]
  \caption{\textbf{Real-world controls}: success rates (\%) on the five UR7e tasks of Table~3 of the main paper, 40 trials per task. No Stage~1: our policy with random queries; Cosmos3-Nano: the base WAM with our midtraining.}
  \label{tab:supp_real_controls}
  \tablestyle{3pt}{1.1}
  \begin{tabular}{lccccc}
    \toprule
    Task & $\pi_{0.5}$ & Cosmos3-Nano & No Stage~1 & \textbf{Ours} \\
    \midrule
    Pushing block to target & 57.5 & {62.5} & {72.5} & 80.0 \\
    Stacking green cup on blue & 62.5 & {57.5} & {65.0} & 90.0 \\
    Assembling rings on peg & 15.0 & {12.5} & {35.0} & 62.5 \\
    Covering block with cup & 52.5 & {55.0} & {62.5} & 72.5 \\
    Placing starfruit on plate & 85.0 & {75.0} & {85.0} & 100.0 \\
    \midrule
    Average & 54.5 & {52.5} & {64.0} & 81.0 \\
    \bottomrule
  \end{tabular}
\end{table}

\section{Additional Related Work}
\label{sec:supp_related}

\subsection{Learnable Queries as an Interface}
\label{sec:supp_related_queries}

Learnable query tokens read a fixed-size summary out of a larger input, as object queries in DETR~\citep{carion2020detr} and latent arrays in Perceiver~\citep{jaegle2021perceiver,jaegle2022perceiverio}; the Perceiver Resampler and the Q-Former use them to bridge frozen vision encoders and language models~\citep{alayrac2022flamingo,li2023blip2}.
Prompt tuning adapts a frozen model by training only a few input embeddings~\citep{lester2021prompt}, whereas prefix tuning and deep visual prompt tuning train prompts at every layer~\citep{li2021prefix,jia2022vpt}.
Textual inversion~\citep{gal2023textual} learns new token embeddings through a frozen text-to-image model's denoising loss, and DreamLLM~\citep{dong2024dreamllm} aligns learnable dream queries with a frozen diffusion model in the same way; MetaQueries~\citep{pan2025metaqueries} and BLIP3-o~\citep{chen2025blip3o} connect a frozen multimodal language model to a diffusion decoder through learnable queries while fine-tuning the decoder.
Unlike these methods, the queries of \method become the sole conditioning interface between the reasoner and the generator of one pretrained video world model, and they are then reused as the interface for robotic control.

\subsection{Latent World-Action Models}
\label{sec:supp_related_latent}

Latent WAMs avoid pixel generation in the policy and instead couple it with future prediction in a compact latent space, and World Guidance (WoG)~\citep{su2026world} and Being-H0.7~\citep{luo2026beingh07} are the closest to \method.
WoG compresses future observations into conditions for action generation and trains its policy to predict these conditions alongside actions.
Similarly, Being-H0.7 aligns the latent states that its policy infers from the current context with embeddings of future observations.
Both methods train their policies to predict these latents through an auxiliary future-prediction objective, and WoG learns its condition space through the action loss. LaWAM~\citep{chen2026lawam} instead learns a latent world model in a frozen DINOv3 space, whose decoder predicts future features, and trains its policy to regress the latent actions of this model, as panel~(c) of \cref{fig:supp_future_align} shows.

\method couples its policy with future prediction in a different way. Its latent gateway is the conditioning interface from which the frozen generator of a pretrained video world model predicts future frames, so future prediction shapes the states that the policy later reads.
It is learned with the native denoising objective of the generator before policy training, so the policy is trained with action supervision alone and predicts no future in policy training or inference. For this reason, Table~1 of the main paper lists \method with the latent-based WAMs, and Sec.~4.2 of the main paper also compares it with the VLAs, two of which lead it in Google Robot visual matching on SimplerEnv.
Sec.~4.5 of the main paper compares the two objectives directly: queries aligned with future frames like WoG (row~\circled{6} of Table~4 of the main paper, \cref{fig:supp_future_align}) perform worse than our Stage-1 queries on LIBERO, LIBERO-Plus, and RoboTwin~2.0. {Row~\circled{14} follows InternVLA-A1.5~\citep{internvla2026a15} instead and adds the loss of the frozen generator on the query states to midtraining in place of Stage~1. It recovers about half of the gain of Stage~1 on LIBERO-Plus and RoboTwin~2.0 (\cref{sec:supp_s1_controls}).}

\end{document}